\pdfoutput=1
\documentclass[10pt]{article}

\usepackage{microtype}
\usepackage{graphicx}
\usepackage{subcaption}
\usepackage{booktabs}
\usepackage{multirow}
\usepackage[table]{xcolor}
\usepackage{enumitem}
\usepackage{stfloats}
\makeatletter
\let\orig@comdblflelt\@comdblflelt
\def\@comdblflelt#1{\setbox#1\vbox{\pdfrunninglinkoff\unvbox#1\pdfrunninglinkon}\orig@comdblflelt{#1}}
\let\orig@comflelt\@comflelt
\def\@comflelt#1{\setbox#1\vbox{\pdfrunninglinkoff\unvbox#1\pdfrunninglinkon}\orig@comflelt{#1}}
\makeatother
\usepackage{balance}
\usepackage{needspace}
\usepackage{placeins}
\usepackage{hyperref}

\usepackage{arxiv_preprint}

\usepackage{amsmath}
\usepackage{amssymb}
\usepackage{mathtools}
\usepackage{amsthm}
\usepackage[capitalize,noabbrev]{cleveref}

\hypersetup{
  pdftitle={Zero-Tracker: Enabling Zero-Shot Cross-Embodiment Whole-Body Tracking via Dual-Space Jacobian Transformers},
  pdfauthor={Yifei Huang, Yazhao Yang, Zhihui Cai, Xiaolong Wu, Weijia Li, Tianle Shi, Ji Jin, Zihao Liu, Jianzhuang Zhao, Songlin Dong, Xinyuan Chang, Yihong Gong, Dian Shen, Zhiheng Ma},
  pdfsubject={Robotics and Machine Learning Preprint},
  pdfkeywords={Cross-Embodiment Control, Humanoid Whole-Body Tracking, Jacobian Transformer, Adaptive Impedance Control, Reinforcement Learning}
}

\theoremstyle{plain}

\newtheorem{proposition}{Proposition}
\newtheorem{lemma}{Lemma}
\newtheorem{corollary}{Corollary}
\theoremstyle{definition}

\theoremstyle{remark}

\crefname{definition}{Definition}{Definitions}
\crefname{proposition}{Proposition}{Propositions}
\crefname{lemma}{Lemma}{Lemmas}
\crefname{corollary}{Corollary}{Corollaries}
\crefname{appendix}{Appendix}{Appendices}

\newcommand{\zt}{Zero-Tracker}
\newcommand{\kinnet}{KinNet}
\newcommand{\dynnet}{DynNet}
\newcommand{\R}{\mathbb{R}}
\newcommand{\Ztwo}{\mathbb{Z}_2}
\newcommand{\T}{^\top}

\setlist{leftmargin=*, itemsep=1.5pt, topsep=2pt, parsep=0pt}

\shorttitle{Zero-Tracker: Enabling Zero-Shot Cross-Embodiment Humanoid Whole-Body Tracking}

\papertitle{Zero-Tracker: Enabling Zero-Shot Cross-Embodiment Humanoid \\ Whole-Body Tracking via Dual-Space Jacobian Transformers}

\paperauthors{%
  Yifei Huang\textsuperscript{1,7,$*$}\hspace{0.85em}%
  Yazhao Yang\textsuperscript{2,$*$}\hspace{0.85em}%
  Zhihui Cai\textsuperscript{2}\hspace{0.85em}%
  Xiaolong Wu\textsuperscript{5}\hspace{0.85em}%
  Weijia Li\textsuperscript{3}\hspace{0.85em}%
  Tianle Shi\textsuperscript{4}\hspace{0.85em}%
  Ji Jin\textsuperscript{5}\\[2pt]%
  Zihao Liu\textsuperscript{6,7}\hspace{0.85em}%
  Jianzhuang Zhao\textsuperscript{6}\hspace{0.85em}%
  Songlin Dong\textsuperscript{5}\hspace{0.85em}%
  Xinyuan Chang\textsuperscript{7}\hspace{0.85em}%
  Yihong Gong\textsuperscript{8}\hspace{0.85em}%
  Dian Shen\textsuperscript{1,$\dagger$}\hspace{0.85em}%
  Zhiheng Ma\textsuperscript{5,7,$\dagger$}%
}
\paperaffiliations{%
  \textsuperscript{1}Southeast University\hspace{1.0em}%
  \textsuperscript{2}Southern University of Science and Technology\hspace{1.0em}%
  \textsuperscript{3}The Hong Kong Polytechnic University\\[1.5pt]%
  \textsuperscript{4}Shenzhen University\hspace{1.0em}%
  \textsuperscript{5}Shenzhen University of Advanced Technology\hspace{1.0em}%
  \textsuperscript{6}Northwestern Polytechnical University\\[1.5pt]%
  \textsuperscript{7}Primotion\hspace{1.0em}%
  \textsuperscript{8}Xi'an Jiaotong University\\[3pt]%
  {\footnotesize \textsuperscript{$*$}Equal contribution\hspace{1.2em}\textsuperscript{$\dagger$}Corresponding authors\hspace{1.2em}Project Page: \href{https://zero-tracker.github.io/}{https://zero-tracker.github.io/}}%
}

\begin{document}

\makepreprintheader{%
Existing cross-embodiment humanoid trackers predict black-box joint setpoints, which fail on unseen morphologies due to mismatched kinematics and unadapted PD gains. Inspired by shadow puppetry, we present \zt{}, a zero-shot cross-embodiment humanoid whole-body tracker built on dual-space motion--wrench impedance admittance. Embedding analytical differential kinematics into a 100\% shared Jacobian Transformer, \zt{} projects human references onto each robot's reachable manifold and coordinates nine anatomical anchors via Jacobian routing and Gramian preconditioning. This yields low-chatter, impact-compliant control on standard position-controlled motors with zero target rollouts, gradient updates, or PD retuning. Across 33 simulated commercial humanoids (16 brands, 27 zero-exposure platforms), \zt{} reaches 76.2\% zero-shot SEED-200 success and lifts agile LAFAN-60 success nearly threefold from 10.7\% to 30.4\% over joint-setpoint baselines (25\%--38\% relative over same-protocol Transformers) while halving MPJPE. With 0\% Unitree G1 training exposure, it transfers zero-shot onto a physical 29-DoF Unitree G1 running onboard at 50\,Hz, succeeding in 10/10 untethered walking, turning, and dance trials.%
}

\begin{figure}[t]
  \centering
  \includegraphics[width=\columnwidth]{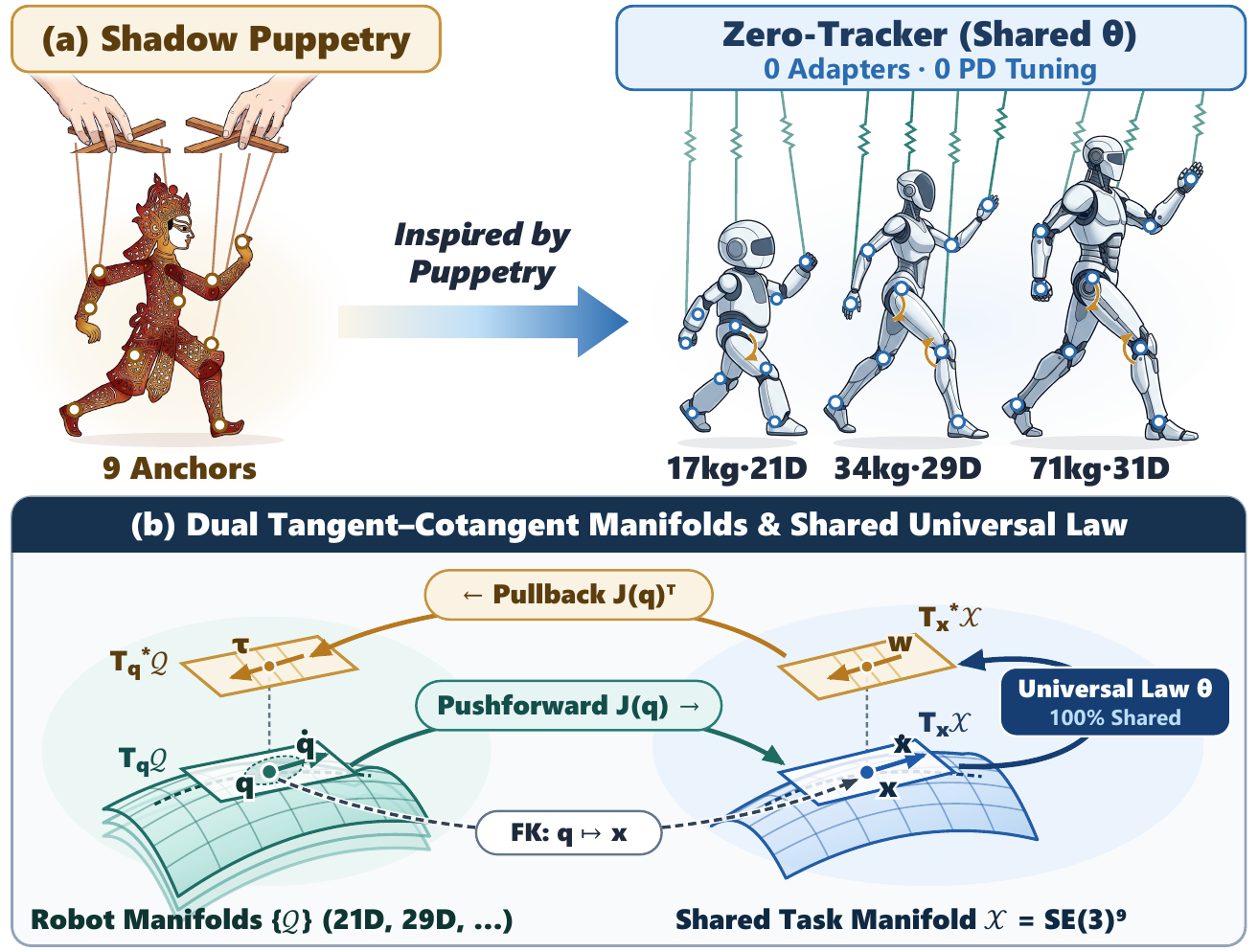}
  \caption{\textbf{Zero-shot cross-embodiment principle.} \textbf{(a)} Inspired by shadow puppetry, one shared policy drives 9 universal anchors via compliant strings across diverse humanoids. \textbf{(b)} Dual manifold transport: robot manifolds $\{\mathcal{Q}\}$ map to $\mathcal{X}$ via $\mathrm{FK}$ and pushforward $J(q)$, where shared $\theta$ learns a universal $T_x\mathcal{X}\!\to\!T_x^*\mathcal{X}$ law pulled back via $J(q)\T$.}
  \label{fig:concept}
\end{figure}

\section{Introduction}
\label{sec:intro}

\begin{figure*}[t]
  \centering
  \includegraphics[width=\textwidth]{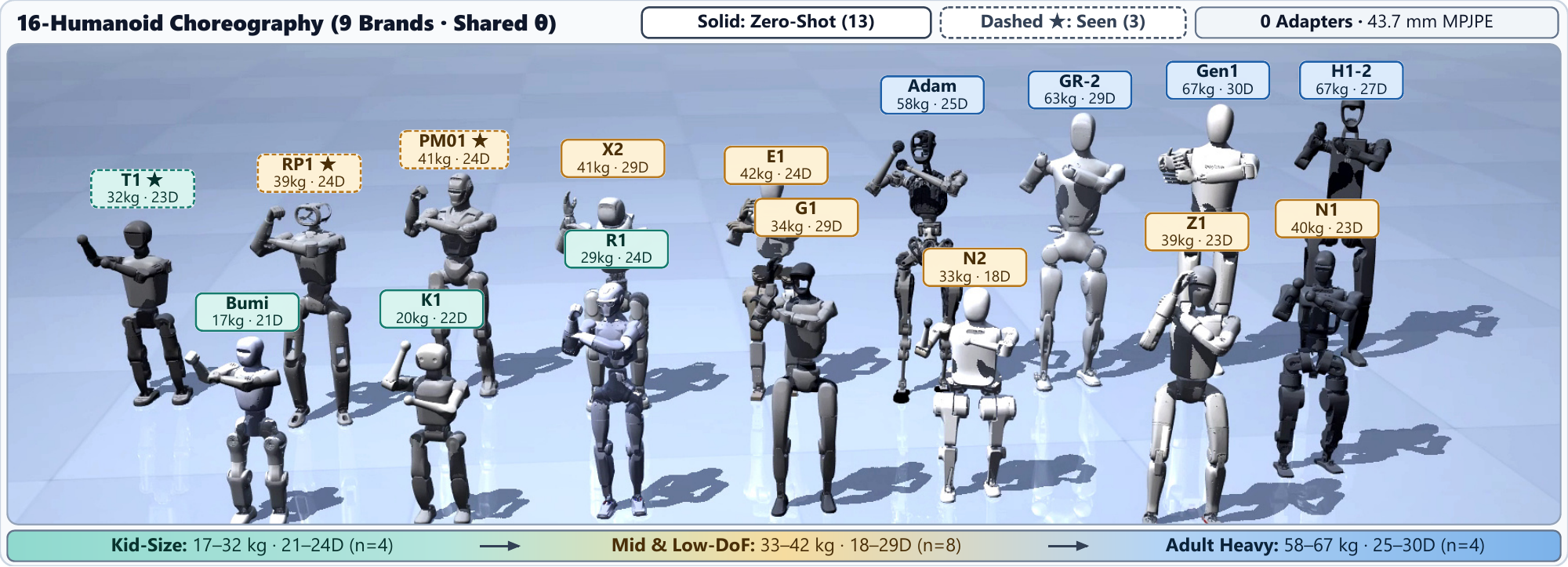}
  \caption{\textbf{Simultaneous zero-shot choreography across 16 commercial humanoids from 9 brands.} One shared policy $\theta$ drives 13 zero-shot unseen and 3 seen ($\star$) embodiments spanning 17.3--67.0\,kg and 18--30\,DoFs at 43.7\,mm MPJPE with zero trainable adapters or PD tuning.}
  \label{fig:family_banner}
\end{figure*}

Coupling large-scale human motion capture corpora \citep{mahmood2019amass,harvey2020lafan} with reinforcement learning \citep{peng2018deepmimic,luo2023phc,liao2026supermimic} has endowed humanoid robots with expressive whole-body motor skills spanning agile locomotion, dance, and dynamic recovery \citep{cheng2024exbody,fu2024humanplus,he2024omnih2o}. As diverse commercial platforms proliferate, whole-body control is shifting from single-robot specialists toward cross-embodiment generalists consolidating multi-robot experience into a unified skill space \citep{ai2025scaling}. Early morphology-agnostic controllers explored graph message passing in NerveNet \citep{wang2018nervenet} and SMP \citep{huang2020smp}, and topology-masked attention in Body Transformer \citep{sferrazza2024body}. To capture long-range coordination across variable DoFs, Amorpheus \citep{kurin2021amorpheus}, MetaMorph \citep{gupta2022metamorph}, HyperDistill \citep{xiong2024hyperdistill}, and URMA \citep{bohlinger2024urma} adopted global Transformers or hypernetworks over joint tokens. Recent humanoid frameworks scale cross-embodiment locomotion via embodiment randomization, static masks, and mass-scaled PD \citep{bohlinger2025extreme,lin2025hzero,xue2026xhugwbc,peng2026eagle}, and extend whole-body tracking via per-robot I/O heads \citep{zhang2026xwbc,padmanabhan2026venom}, canonical slot conditioning \citep{yang2026morphmimic,li2026mimicall}, latent distillation \citep{do2026crossbfm}, or per-robot fine-tuning \citep{lan2026trace,yang2026any2any}.

Despite these advances, existing controllers still degrade sharply in zero-shot transfer—deploying directly onto an unseen robot's URDF/MJCF with zero target rollouts, gradient updates, or gain tuning. Performance is bottlenecked by predicting black-box joint-position offsets for unadapted PD servos, inducing three failure modes:

\textbf{1) Unreachable Reference Motions.} Human references often exceed an unseen robot's limb reach, joint limits, or reduced DoF count such as 18--19\,DoF humanoids, pulling the torso off balance when tracked directly.

\textbf{2) Geometry-Blind Joint Coordination.} Standard Transformers ignore how posture-dependent lever arms—the kinematic Jacobians—relate joint motions and body forces, memorizing seen joint layouts while static tree masks miss how limbs dynamically share loads across postures.

\textbf{3) Unadapted Servo Stiffness \& Coupling.} Black-box joint offsets cannot decouple Cartesian compliance from nominal motor stiffness: off-the-shelf gains chatter on light limbs, sag under heavy bodies, and stiffly resist impacts, while step-wise target jumps inject velocity jitter.

Inspired by shadow puppetry—where one puppeteer coordinates diverse figures through shared anatomical strings—we propose \textbf{\zt{}}, co-designing a \emph{motion--wrench dual-space admittance paradigm} with a \emph{kinematics-embedded Jacobian Transformer} in \cref{fig:concept,fig:arch}. Prior policies stayed confined to joint-offset prediction because commanding task wrenches without feasible projection or posture-aware routing destabilizes agile tracking. \zt{} embeds analytical kinematics $(\mathrm{FK}, \tilde{J}, \tilde{J}\T, G)$ into shared neural layers and inverse-stiffness admittance ports for zero-shot transfer across three stages: \textbf{\kinnet{}} projects 9-anchor references onto each robot's reachable manifold and tangent space; \textbf{\dynnet{}} bridges anchor tokens and variable-DoF joint tokens via $\tilde{J}/\tilde{J}\T$ transport and Gramian attention without fixed slots; and \textbf{Adaptive Impedance Admittance} layers $K_{p,0}$-invariant stance support and anchor wrench--impedance atop passive posture regulation around $(q_{\text{kin}}, \dot{q}_{\text{kin}})$ without per-robot PD retuning. Our contributions are:
\begin{itemize}
  \item We present \zt{}, to our knowledge the \emph{first zero-shot cross-embodiment humanoid whole-body tracker} that transfers directly to unseen commercial humanoids—in simulation and on physical hardware—with zero target rollouts, gradient updates, fixed joint slots, per-robot heads, or PD retuning, by co-designing a puppetry-inspired motion--wrench dual-space admittance paradigm.
  \item We embed differential kinematics $(\mathrm{FK}, \tilde{J}, \tilde{J}\T, G)$ into \kinnet{} projection, \dynnet{} virtual-work attention, and dissipative wrench--impedance actuation, establishing $B_{N_j}$ equivariance and dissipative power bounds.
  \item Across 33 simulated humanoids—27 unseen across 16 brands and 20 zero-brand-overlap robots—\zt{} reaches $76.2\%$ SEED-200 and $30.4\%$ LAFAN-60 zero-shot SR, nearly $3\times$ URMA at $10.7\%$ and $25\%\text{--}38\%$ relative above same-protocol Transformers, and transfers zero-shot to a physical 29-DoF Unitree G1 (0\% G1 exposure) running onboard at 50\,Hz across 10/10 untethered trials.
\end{itemize}

\section{Related Work}
\label{sec:related}

\noindent\textbf{Morphology-Agnostic Policy Architectures.}
Graph policies \citep{wang2018nervenet,huang2020smp} and topology-masked Transformers \citep{sferrazza2024body,patel2025getzero} bias attention via tree masks that remain static across postures $q$. Generalist Transformers \citep{doshi2024crossformer,wang2024hpt} align embodiments via per-modality tokenizers/heads, whereas unconstrained joint Transformers and hypernetworks \citep{kurin2021amorpheus,gupta2022metamorph,xiong2024hyperdistill,bohlinger2024urma} omit explicit $\tilde{J}(q)$ and $\tilde{J}(q)\T$ transport, forcing attention to infer posture-varying lever arms from features alone. \zt{} embeds online $\tilde{J}(q)\T$ / $\tilde{J}(q)$ routing and Gramian attention \citep{ying2021graphormer} in one shared backbone.

\noindent\textbf{Cross-Embodiment Humanoid Control.}
Beyond single-robot trackers with offline shape-fitted retargeting \citep{luo2023phc,cheng2024exbody,fu2024humanplus,he2024omnih2o}, many cross-embodiment policies rely on procedural randomization over hundreds of synthetic skeletons \citep{feng2022genloco,ai2025scaling,bohlinger2025extreme,lin2025hzero}. Locomotion policies such as XHugWBC \citep{xue2026xhugwbc} and EAGLE \citep{peng2026eagle} use binary masks, mass-scaled PD, or distillation for velocity commands. Among whole-body trackers, X-WBC \citep{zhang2026xwbc} and VENOM \citep{padmanabhan2026venom} require per-robot I/O heads, MorphMimic \citep{yang2026morphmimic} and MimicAll \citep{li2026mimicall} condition canonical slots via FiLM \citep{perez2018film}, and CrossBFM \citep{do2026crossbfm}, TRACE \citep{lan2026trace}, and Any2Any \citep{yang2026any2any} rely on per-robot distillation or RL/LoRA fine-tuning. Instead of black-box joint setpoints, \zt{} transfers zero-shot from six embodiments via preconditioned projection and wrench--impedance admittance.

\noindent\textbf{Action Spaces, Virtual-Force \& Impedance Control.}
Action-space structure strongly governs RL compliance and transfer \citep{peng2017action,martin2019vices,bogdanovic2020learning}. Classical robotics established operational-space control \citep{khatib1987unified}, bipedal Virtual Model Control \citep{pratt2001vmc}, passivity-based humanoid force control \citep{hyon2007passivity}, variable-stiffness stability \citep{ferraguti2013tank,kronander2016stability}, and damped IK \citep{nakamura1986inverse,buss2004ik}, yet classical VMC and WBIC \citep{kim2019wbic} rely on single-robot state machines, QP solvers, or per-robot gain tuning that cannot track agile mocap zero-shot across morphologies. Rather than wrapping a manual solver around RL, \zt{} co-designs puppet-string task wrench--impedance admittance with internal $(\tilde{J}, \tilde{J}\T, G)$ Transformer layers trained end-to-end across embodiments.

\section{Methodology}
\label{sec:method}

\begin{figure*}[t]
  \centering
  \includegraphics[width=\textwidth]{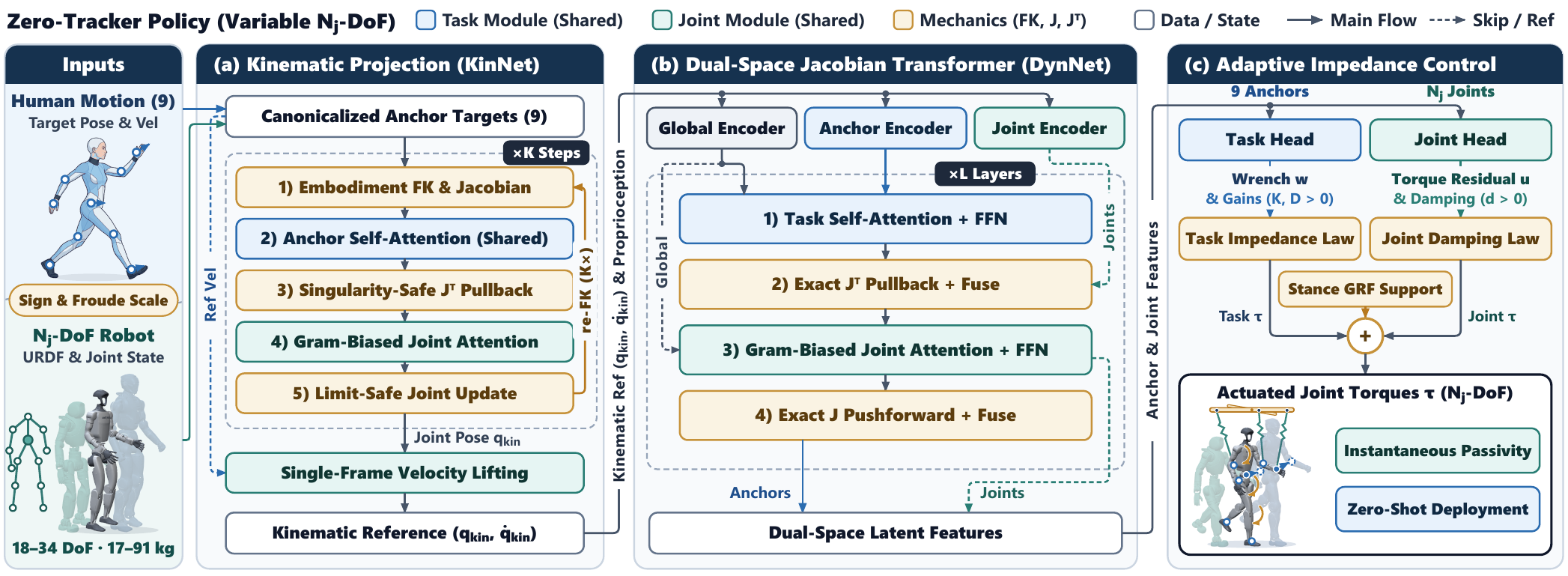}
  \caption{\textbf{Overview of the \zt{} architecture.} Inspired by shadow puppetry, one shared policy acts as a universal task-space puppeteer coupled to any $N_j$-DoF humanoid linkage via motion--wrench duality: \textbf{(a) \kinnet{}} projects infeasible 9-anchor references in $K$ preconditioned steps and lifts reference twists onto a feasible joint trajectory $(q_{\text{kin}}, \dot{q}_{\text{kin}})$; \textbf{(b) \dynnet{}} bridges shared anchor tokens and variable-DoF joint tokens over $L$ layers via $\tilde{J}(q)\T$ wrench pullback, kinematic-Gramian $G(q)$ attention, and $\tilde{J}(q)$ twist pushforward; \textbf{(c) Adaptive Impedance} synthesizes joint torques from compliant anchor strings, stance weight support, and joint damping.}
  \label{fig:arch}
\end{figure*}

We present \zt{} for tracking whole-body motions across arbitrary humanoids in native joint spaces with shared weights $\theta$ in \cref{fig:arch}. Rather than mapping observations into an unstructured latent space that entangles balance with one robot's joint layout, we embed differential kinematics directly into a dual-space Transformer and its control interface to learn a morphology-invariant law (\cref{sec:formulation,sec:kinnet,sec:dynnet,sec:impedance}).

\subsection{Problem Setup and Physical Canonicalization}
\label{sec:formulation}

Consider a humanoid embodiment $\mathcal{E}$ with $N_j$ actuated joints, limits $\mathcal{Q} = [q_{\min}, q_{\max}] \subset \R^{N_j}$, positions $q \in \mathcal{Q}$, and velocities $\dot{q} \in \R^{N_j}$. Relative to the floating pelvis root, every humanoid shares nine articulated anchors—torso, wrists, ankles, elbows, and knees resolving swivel \citep{tolani2000real}—evolving on $\mathcal{X} = \mathrm{SE}(3)^9$ in the yaw-aligned, gravity-leveled pelvis frame. Online URDF forward kinematics $\mathrm{FK}_{\mathcal{E}}(q)$ maps $q$ to poses $x(q) = \{(p_a, R_a)\}_{a=1}^9 \in \mathcal{X}$, geometric Jacobian $J(q) \in \R^{54 \times N_j}$, and work-conjugate residuals $e_a = \bigl(L_a^{-1}(p_a^{\text{ref}} - p_a),\, \mathrm{Log}(R_a\T R_a^{\text{ref}})\bigr) \in \R^6$. At 50\,Hz, the policy observes $o$ and targets $(x^{\text{ref}}, \dot{x}^{\text{ref}})$.

Standard cross-embodiment trackers map $(o, x^{\text{ref}})$ directly to black-box joint setpoints $q^*$ for unadapted PD servos. On unseen morphologies, this entangles motion intent with robot-specific link geometry and inertia: unreachable references pull the torso off balance, altered lever arms invalidate memorized joint couplings, and unadapted servo stiffness rings on light limbs or sags under heavy bodies.

Instead of feeding morphology tags to a black-box network, \zt{} decouples task coordination in $\mathcal{X}$ from joint actuation in $\mathcal{Q}$ using online kinematics. Normalizing translational blocks $J_a(q)$ by characteristic limb length $L_a$—leg length $L_{\text{leg}}$ for lower-body and torso anchors, arm length $L_{\text{arm}}$ for upper-limb anchors—defines the dimensionless Jacobian $\tilde{J}(q)$ and \emph{kinematic Gramian}:
\[
  \tilde{J}_a(q) = \mathrm{diag}(L_a^{-1} I_3, I_3)\,J_a(q), \quad G(q) = \tfrac{1}{6}\tilde{J}(q)\T \tilde{J}(q).
\]
Requiring zero per-robot weights, slot padding, or PD retuning, \zt{} uses only URDF kinematics, mass specs, and nine anchor link names shared across baselines: open-hemisphere axis canonicalization $s_j \in \{\pm 1\}$ on URDF axes $\boldsymbol{a}_j$—retaining continuous $s_j\boldsymbol{a}_j \in \mathbb{S}^2$ in joint tokens—enforces $B_{N_j}$ sign equivariance \citep{ordonez2025morphsym}, and Froude scaling \citep{alexander1983dynamic} normalizes lengths by $L_a$ and speeds by $\sqrt{g_0 H}$.

\subsection{\kinnet{}: Preconditioned Kinematic Projection}
\label{sec:kinnet}

Even after Froude scaling, human references often exceed an unseen robot's workspace or reduced-DoF submanifold, such as 18--19\,DoF humanoids. Rather than chasing unreachable targets directly, \kinnet{} projects $x^{\text{ref}}$ onto the feasible joint manifold $\mathcal{Q}$ over $K$ differentiable refinement steps starting from the nominal standing pose $q^{(0)} = q_{\text{nom}}$:
\begin{align}
  &\Delta \boldsymbol{x}^{(k)} = \mathcal{F}_{\theta}^{\text{anc}}\bigl(\boldsymbol{e}_x^{(k)}, \boldsymbol{\rho}^{(k)}\bigr), \label{eq:kin_anc} \\
  &\Delta \boldsymbol{q}_{\text{raw}}^{(k)} = \tilde{J}(q^{(k)})\T \Delta \boldsymbol{x}^{(k)}, \label{eq:kin_jt} \\
  &q^{(k+1)} = \Pi_{\mathcal{Q}}\Bigl(q^{(k)} + \mathcal{F}_{\theta}^{\text{jnt}}\bigl(\Delta \boldsymbol{q}_{\text{raw}}^{(k)}, \boldsymbol{m}^{(k)};\, G(q^{(k)})\bigr)\Bigr), \label{eq:kin_update}
\end{align}
for $k = 0,\dots,K-1$, outputting $q_{\text{kin}} = q^{(K)} \in \mathcal{Q}$. At step $k$, shared anchor attention $\mathcal{F}_{\theta}^{\text{anc}}$ refines the 9-anchor pose residual $\boldsymbol{e}_x^{(k)}$ using limb-reach ratios $\boldsymbol{\rho}^{(k)}$, $\tilde{J}(q^{(k)})\T$ pulls the step back to joints, and Gram-biased joint attention $\mathcal{F}_{\theta}^{\text{jnt}}$ conditions the update on joint-limit distances $\boldsymbol{m}^{(k)}$ before box clipping $\Pi_{\mathcal{Q}}$ onto $[q_{\min}, q_{\max}]$.

Crucially, \cref{eq:kin_jt,eq:kin_update} avoid Jacobian pseudoinverses, whose singular values diverge near outstretched limbs or missing DoFs. Transpose pullback $\tilde{J}(q^{(k)})\T$ stays bounded at singularities, while conditioning $\mathcal{F}_{\theta}^{\text{jnt}}$ on $G(q^{(k)})$ and $\boldsymbol{m}^{(k)}$ acts as a matrix-free preconditioner across $K$ \texttt{re-FK} steps.

To obtain a clean reference velocity $\dot{q}_{\text{kin}}$ without backward finite-differencing—which amplifies step-to-step projection jitter by $1/\Delta t$—\kinnet{} performs \emph{single-frame tangent velocity lifting}, mapping final step-$K$ joint features $\boldsymbol{h}_J^{(K)}$ and pulled-back reference anchor twists $\boldsymbol{V}_{\text{ref}}$ directly onto the tangent space at $q_{\text{kin}}$ without matrix inversion:
\[
  \dot{q}_{\text{kin}} = \mathcal{F}_{\theta}^{\text{vel}}\bigl(\boldsymbol{h}_J^{(K)},\; \tilde{J}(q_{\text{kin}})\T \boldsymbol{V}_{\text{ref}}\bigr).
\]

\subsection{\dynnet{}: Dual-Space Jacobian Transformer}
\label{sec:dynnet}

Given $(q_{\text{kin}}, \dot{q}_{\text{kin}})$ and proprioception $o$, three shared encoders produce $D$-dimensional token streams: one global centroidal token $\boldsymbol{z}^{(0)}$, nine anchor tokens $\boldsymbol{A}^{(0)}$, and $N_j$ joint tokens $\boldsymbol{Q}^{(0)}$. Because every joint is tokenized symmetrically from its local tracking state and Jacobian column features, \dynnet{} needs no fixed joint slots and accepts arbitrary $N_j$.

Across $L$ layers ($\ell = 0,\dots,L-1$), each \dynnet{} block runs a four-stage cycle—task planning, $\tilde{J}\T$ pullback, Gram-biased joint negotiation, and $\tilde{J}$ pushforward:
\begin{align}
  &\tilde{\boldsymbol{z}}^{(\ell)}, \tilde{\boldsymbol{A}}^{(\ell)}, \boldsymbol{W}^{(\ell)} = \mathcal{F}_{\theta}^{\text{task}}\bigl(\boldsymbol{z}^{(\ell)}, \boldsymbol{A}^{(\ell)}\bigr), \label{eq:dyn_task} \\
  &\tilde{\boldsymbol{Q}}^{(\ell)} = \boldsymbol{Q}^{(\ell)} + \mathcal{F}_{\theta}^{\text{pull}}\bigl(\tilde{J}(q)\T \boldsymbol{W}^{(\ell)}\bigr), \label{eq:pullback} \\
  &\boldsymbol{z}^{(\ell+1)}, \boldsymbol{Q}^{(\ell+1)}, \boldsymbol{M}^{(\ell)} = \mathcal{F}_{\theta}^{\text{dyn}}\bigl(\tilde{\boldsymbol{z}}^{(\ell)}, \tilde{\boldsymbol{Q}}^{(\ell)};\, G(q)\bigr), \label{eq:dyn_jnt} \\
  &\boldsymbol{A}^{(\ell+1)} = \tilde{\boldsymbol{A}}^{(\ell)} + \mathcal{F}_{\theta}^{\text{push}}\bigl(\tilde{J}(q)\boldsymbol{M}^{(\ell)}\bigr). \label{eq:pushforward}
\end{align}
Specifically, task attention $\mathcal{F}_{\theta}^{\text{task}}$ emits $K_c$ virtual wrench channels $\boldsymbol{W}^{(\ell)}$ over the nine anchors and pulls them back into joint space via $\tilde{J}(q)\T$. Joint attention $\mathcal{F}_{\theta}^{\text{dyn}}$ then negotiates inter-joint coordination via \emph{Gram-biased self-attention}:
\begin{equation}
  S^{(h)}_{uv} = \frac{\boldsymbol{q}_{h,u}\T \boldsymbol{k}_{h,v}}{\sqrt{d_h}} + \alpha_h\, \tilde{G}_{uv}(q),
  \label{eq:gram_attn}
\end{equation}
where $\tilde{G}(q) = \mathrm{blkdiag}(0, G(q))$ weights joint pairs by their posture-dependent kinematic inner product with learnable scalar $\alpha_h$, emitting $K_c$ virtual velocity channels $\boldsymbol{M}^{(\ell)}$ pushed forward via $\tilde{J}(q)$ to update the anchors.

\begin{table*}[t]
  \caption{\textbf{Seen vs.\ zero-shot comparison across 33 commercial humanoids under a matched training budget with 0\% Unitree G1 exposure.} \zt{} outperforms all baselines across both seen and unseen humanoids while halving zero-shot LAFAN MPJPE.}
  \label{tab:main_33}
  \centering
  \footnotesize
  \setlength{\tabcolsep}{0pt}
  \begin{tabular*}{\textwidth}{@{\extracolsep{\fill}}llcccccc@{}}
    \toprule
    & & \multicolumn{2}{c}{\textbf{SEED-200}} & \multicolumn{4}{c}{\textbf{LAFAN-60 (Agile Motions)}} \\
    \cmidrule(lr){3-4} \cmidrule(l){5-8}
    \textbf{Split} & \textbf{Method} & \textbf{SEED SR} & \textbf{Survival} & \textbf{LAFAN SR} & \textbf{Strict SR} & \textbf{LAFAN MPJPE} & \textbf{Torque Chatter} \\
     & & (\%) $\uparrow$ & (\%) $\uparrow$ & (\%) $\uparrow$ & (\%) $\uparrow$ & (mm) $\downarrow$ & ($>12$\,Hz \%) $\downarrow$ \\
    \midrule
    \multirow{5}{*}{\shortstack[l]{\textbf{Seen}\\($n=6$)}}
      & \textbf{\zt{} (Ours)} & \textbf{95.2} & \textbf{96.0} & \textbf{59.2} & \textbf{45.6} & \textbf{49.2} & 4.8 \\
      & URMA~\citep{bohlinger2024urma} & 90.4 & 92.3 & 46.7 & 0.6 & 128.3 & 5.9 \\
      & MorphMimic~\citep{yang2026morphmimic} & 94.0 & 95.1 & 54.4 & 6.9 & 97.4 & \textbf{3.6} \\
      & Amorpheus~\citep{kurin2021amorpheus} & 71.7 & 73.5 & 21.4 & 19.7 & 97.9 & 8.3 \\
      & Body Transformer~\citep{sferrazza2024body} & 71.5 & 73.3 & 20.6 & 18.3 & 92.4 & 7.1 \\
    \midrule
    \multirow{5}{*}{\shortstack[l]{\textbf{Unseen}\\($n=27$)}}
      & \textbf{\zt{} (Ours)} & \textbf{76.2} & \textbf{77.4} & \textbf{30.4} & \textbf{24.8} & \textbf{73.0} & 4.0 \\
      & URMA & 50.0 & 52.1 & 10.7 & 0.0 & 155.8 & 5.4 \\
      & MorphMimic & 36.0 & 37.3 & 7.8 & 0.6 & 162.6 & \textbf{3.5} \\
      & Amorpheus & 28.1 & 29.8 & 1.9 & 1.6 & 130.8 & 7.0 \\
      & Body Transformer & 25.5 & 27.1 & 2.4 & 1.9 & 127.5 & 7.0 \\
    \bottomrule
  \end{tabular*}
\end{table*}

By virtual work, $\tilde{J}(q)\T$ and $\tilde{J}(q)$ absorb embodiment lever arms so attention learns universal inter-limb coordination, while $G(q)$ tracks posture-varying joint coupling.

\subsection{Adaptive Impedance Admittance}
\label{sec:impedance}

Finally, shared heads $(\mathcal{H}_{\theta}^{\text{task}}, \mathcal{H}_{\theta}^{\text{joint}})$ map final anchor and joint tokens into a three-channel torque law $\tau \in \R^{N_j}$:
\begin{equation}
\begin{aligned}
  \tau &= \tau_{\text{nom}} + \tau_{\text{grav}}(q) + \sum_{a=1}^{9} J_a(q)\T \bigl(w_a + K_a e_a + D_a \dot{e}_a\bigr) \\
       &\quad + A\tilde{u} - A\tilde{D}_q(\dot{q} - \dot{q}_{\text{kin}}).
\end{aligned}
  \label{eq:impedance_law}
\end{equation}
Here \emph{passive posture regulation} $\tau_{\text{nom}} = K_{p,0}(q_{\text{kin}} - q) + K_{d,0}(\dot{q}_{\text{kin}} - \dot{q})$ regularizes null-space motion around $(q_{\text{kin}}, \dot{q}_{\text{kin}})$; \emph{stance weight support} $\tau_{\text{grav}}(q)$ pulls nominal ground-reaction forces and torso pitch--roll moments through stance feet and hips; and \emph{puppet-string task impedance} combines closed-loop anchor wrenches $w_a$ and positive-diagonal online gains $K_a, D_a \succ 0$ with joint residuals $\tilde{u}$, positive-diagonal attenuation $A = K_{p,0}K_{p,\text{eff}}^{-1} \in [0.65, 1.0]$, and total joint damping $\hat{D}_q = K_{d,0} + A\tilde{D}_q \succ 0$.

To execute \eqref{eq:impedance_law} via 50\,Hz zero-order hold on standard position-PD motors without per-robot gain tuning, we map active task--gravity torques $\tau_{\text{task+grav}} = \tau_{\text{grav}}(q) + \sum_a J_a(q)\T(w_a + K_a e_a + D_a\dot{e}_a)$ and joint residuals $\tau_{\text{res}} = \tilde{u} - \tilde{D}_q(\dot{q}-\dot{q}_{\text{kin}})$ into inverse-stiffness offsets using off-the-shelf MJCF gains $(K_{p,0}, K_{d,0})$ and floor-clamped $K_{p,\text{eff}} \in [K_{p,0},\, 1.55\,K_{p,0}]$ in Appendix~\ref{app:impl}:
\begin{equation}
  q_{\text{cmd}} = q_{\text{kin}} + K_{p,0}^{-1}K_{d,0}\dot{q}_{\text{kin}} + K_{p,0}^{-1}\tau_{\text{task+grav}} + K_{p,\text{eff}}^{-1}\tau_{\text{res}}.
  \label{eq:admittance_cmd}
\end{equation}
On unsaturated channels at each update instant within servo bandwidth, $K_{p,0} K_{p,0}^{-1} = I$ realizes \eqref{eq:impedance_law} with $K_{p,0}$-independent task wrench--impedance alongside $\tau_{\text{nom}}$.

\needspace{7\baselineskip}
\begin{proposition}[Local Quasi-Static Dissipative Power Bound]
\label{prop:passivity}
Along the continuous-time stance-anchored subsystem with inertia $M(q) \succ 0$, gravity residual $\Delta g(q) = g_{\mathrm{st}}(q) - \tau_{\mathrm{grav}}(q)$, and kinetic-plus-elastic storage $\mathcal{H}$ under fixed references, frozen positive-diagonal gains $K_{p,0}, K_a, D_a, \hat{D}_q \succ 0$, unsaturated actuation, and local small-angle linearization ($\mathcal{J}_l(e_{R,a}) \approx I_3$),
\begin{equation}
\begin{aligned}
  \frac{\mathrm{d}\mathcal{H}}{\mathrm{d}t}
  &\le -\frac{1}{2}\sum_{a=1}^{9} \|\dot{x}_a\|_{D_a}^2 - \frac{1}{2}\|\dot{q}\|_{\hat{D}_q}^2 \\
  &\quad + \frac{1}{2}\sum_{a=1}^{9} \|w_a\|_{D_a^{-1}}^2 + \frac{1}{2}\|A\tilde{u} - \Delta g(q)\|_{\hat{D}_q^{-1}}^2.
\end{aligned}
  \label{eq:passivity}
\end{equation}
\end{proposition}

Appendix~\ref{app:proofs} collects all derivations—$B_{N_j}$ equivariance, Froude similarity, \kinnet{} preconditioning motivation, virtual-work duality, and \cref{prop:passivity}. As a structural motivation rather than a flight-phase proof, \eqref{eq:passivity} shows skew-symmetry cancels $M(q)$ and Coriolis power while task and joint damping oppose velocity growth across $M(q) \succ 0$. Softening stiffness upon impact ($\dot{K}_a < 0$) releases elastic energy \citep{ferraguti2013tank,kronander2016stability}; on post-EMA LAFAN-60 rollouts, damping dissipation exceeds stiffness-recovery power by $2.91\times$, yielding net cycle dissipation on $98.3\%$ of clips.

\section{Experiments}
\label{sec:experiments}

\subsection{Experimental Setup \& Baselines}
\label{sec:exp_setup}

\begin{figure*}[t]
  \centering
  \includegraphics[width=\textwidth]{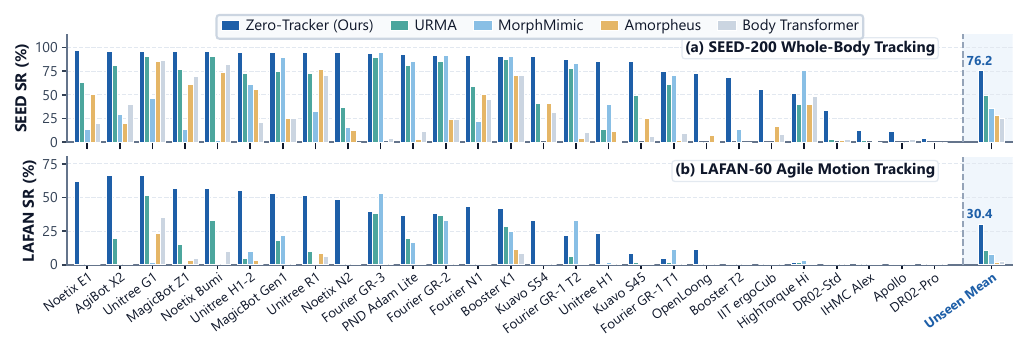}
  \caption{\textbf{Per-embodiment zero-shot tracking success rates across all 27 unseen commercial humanoids and the unseen mean.} \zt{} consistently outperforms all four baselines across diverse manufacturers, 18--34\,DoF counts, and statures on both \textbf{(a)} SEED-200 whole-body clips and \textbf{(b)} LAFAN-60 agile motions, where baseline trackers frequently collapse to $0\%$.}
  \label{fig:per_robot_bars}
\end{figure*}

\noindent\textbf{Training Protocol.}
All 50\,Hz policies train via SuperMimic-style differentiable MBRL \citep{liao2026supermimic} in MuJoCo \citep{todorov2012mujoco} on 500 SEED/AMASS clips with zero LAFAN1 exposure, backpropagating through per-robot learned dynamics and GAE critics discarded at test time in Appendix~\ref{app:impl}. Policies train on \emph{6 non-G1 basis humanoids}—PM01, A3, H2, T1, Atom01, and RP1—spanning 31.6--71.3\,kg and 23--31\,DoFs for 4,200 iterations in \cref{tab:main_33} and 2,250 iterations in \cref{tab:action_backbone}.

\noindent\textbf{33-Robot Evaluation Suite \& Metrics.}
We evaluate across 6 Seen and 27 Unseen humanoids from 16 brands on 200 sequence-disjoint SEED-200 clips and all 60 obstacle-free Ubisoft LAFAN1 \citep{harvey2020lafan} sequences across subjects 1--5: \emph{SEED/LAFAN SR} alongside tight $0.25$\,m X-WBC and TRACE SRs, rollout \emph{Survival}, \emph{Strict SR} \citep{li2026mimicall}, heading-aligned \emph{LAFAN MPJPE} against Froude-scaled human 9-anchor references up to termination, and motor-PD $>12$\,Hz \emph{Torque Chatter}.

\noindent\textbf{Baselines.}
Under the identical 4,200-iteration MBRL trainer, Froude scaling, MJCF $(K_{p,0}, K_{d,0})$ gains, and EMA filtering without \kinnet{}, $\tilde{J}/\tilde{J}\T$, Gram bias, or wrench admittance, we train URMA \citep{bohlinger2024urma} at 1.26M params, MorphMimic \citep{yang2026morphmimic} at 5.53M, and Amorpheus \citep{kurin2021amorpheus} and Body Transformer \citep{sferrazza2024body} at 5.12M. Reaching $94.0\% / 54.4\%$ on Seen robots confirms shared MBRL optimizes baselines strongly; rescaling PD by $M L_{\text{leg}}$ \citep{xue2026xhugwbc} shifts URMA Core-11 SEED SR only from $55.3\%$ to $55.6\%$ vs.\ $83.0\%$.

\subsection{33-Robot Zero-Shot Evaluation}
\label{sec:main_results}

\begin{figure*}[t]
  \centering
  \includegraphics[width=\textwidth]{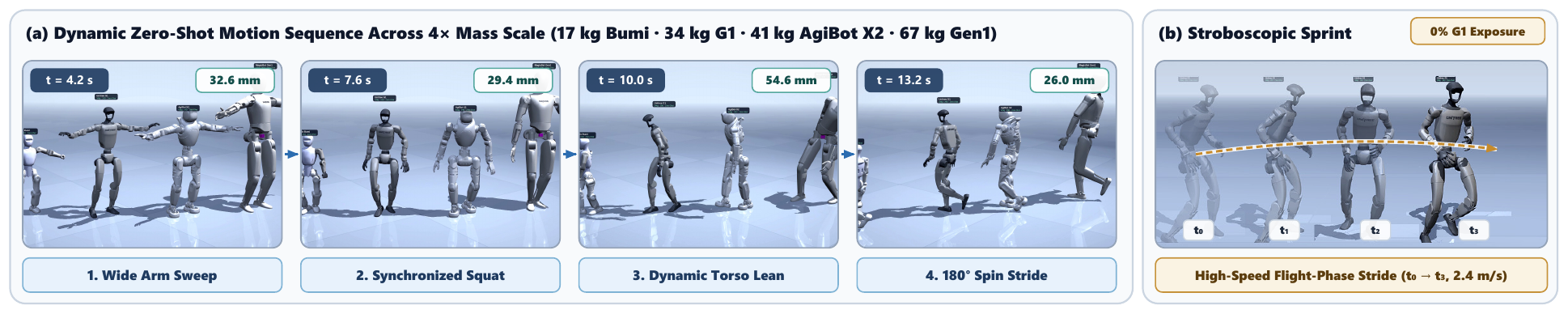}
  \caption{\textbf{Temporal multi-embodiment dance progression and high-speed sprint under a single shared policy.} \textbf{(a)} Four-frame zero-shot filmstrip across a $4\times$ mass span from 17\,kg Noetix Bumi to 67\,kg MagicBot Gen1, showing synchronized arm sweeps, squats, torso leans, and $180^\circ$ spins. \textbf{(b)} Stroboscopic $2.4\,\text{m/s}$ flight-phase sprint on held-out Unitree G1 with $0\%$ training exposure.}
  \label{fig:teaser}
\end{figure*}

\noindent\textbf{Consistent Zero-Shot Gains Across Topologies \& Brands.}
\cref{tab:main_33,fig:per_robot_bars,fig:family_banner,fig:teaser} summarize seen vs.\ zero-shot performance across all 33 humanoids, reaching a 33-robot mean of 79.7\% SEED and 35.7\% LAFAN vs.\ 57.3\% and 17.2\% for URMA, with full per-robot, multi-protocol, and mass-scaled PD tables in Appendix~\ref{app:per_robot}. Across all 27 Unseen humanoids, \zt{} reaches 76.2\% SEED and 30.4\% LAFAN SR—exceeding URMA by +26.2\% and +19.7\%, halving human-reference MPJPE from 155.8 to 73.0\,mm, and lifting tight $0.25$\,m X-WBC LAFAN SR $12\times$ from 1.9\% to 23.3\%. Across the 20 unseen robots from 11 brands with zero training-brand overlap, \zt{} retains 71.5\% / 25.8\% vs.\ 46.5\% / 8.7\% for URMA and $\le 0.8\%$ LAFAN for Amorpheus and BoT. It reaches 96.5\% / 66.7\% with 20.5\,mm SEED MPJPE on held-out G1, 85.0\% / 23.3\% on 19-DoF H1, 94.5\% / 48.3\% on 18-DoF N2, and 73.0\% / 11.7\% on 86.1\,kg OpenLoong vs.\ $\le 1.7\%$ LAFAN baselines.

\noindent\textbf{Dual-Space Transport Enables Unseen Transfer.}
Contrasting Seen vs.\ Unseen in \cref{tab:main_33} exposes a trap in multi-robot evaluation: \emph{high seen metrics mask embodiment memorization}. Conditioning canonical slots via FiLM~\citep{perez2018film}, MorphMimic nearly ties \zt{} on seen robots at $94.0\% / 54.4\%$ vs.\ $95.2\% / 59.2\%$, yet plunges $-58.0\%$ to $36.0\% / 7.8\%$ on 27 unseen humanoids vs.\ $76.2\% / 30.4\%$. Meanwhile, URMA reaches $50.0\%$ SEED SR via stiff-standing shortcuts, scoring $0.0\%$ Strict SR with $155.8$\,mm MPJPE. Slot and FiLM networks memorize a lookup table over morphology tags; structuring latent spaces around $\tilde{J}, \tilde{J}\T, G$ and Froude scaling transfers zero-shot.

\begin{table}[t]
  \caption{\textbf{Matched 5.12M, 2,250-iteration action-space ladder and same-protocol 27-unseen backbone ablations.} \textnormal{Feas-16} denotes the 16 regular $\eta_{\mathrm{Fr}}\!>\!0.55$ unseen platforms; \textnormal{Strict}, \textnormal{MPJPE}, and \textnormal{HF} chatter are evaluated on the 23 non-slice unseen humanoids, and \textnormal{Push} reports $1.2 / 1.6\,\text{m/s}$ impulse survival.}
  \label{tab:action_backbone}
  \vskip 0.04in
  \centering
  \scriptsize
  \setlength{\tabcolsep}{3.0pt}
  {\renewcommand{\arraystretch}{1.12}%
  \resizebox{\columnwidth}{!}{%
  \begin{tabular}{@{}lccccc@{}}
    \toprule
    \textbf{Ablation Variant} & \textbf{All-27} & \textbf{Feas-16} & \textbf{Strict} & \textbf{Push SR} & \textbf{Err / HF} \\
     & S/L \% $\uparrow$ & S/L \% $\uparrow$ & S/L \% $\uparrow$ & $1.2/1.6$ \% $\uparrow$ & mm / \% $\downarrow$ \\
    \midrule
    \multicolumn{6}{@{}l}{\textit{4-Rung Action-Space Ladder (Same 5.12M Backbone)}} \\
    1. Joint Fixed PD & 48.1/4.3 & 62.8/5.0 & 28.1/0.3 & 40.2/22.1 & 131.2/6.5 \\
    2. Joint $\tau_j + \tau_{\text{grav}}$ & 65.6/13.8 & 81.7/18.4 & 56.4/9.4 & 66.5/51.1 & 87.8/4.4 \\
    3. VICES $+\,\tau_{\text{grav}}$ & 69.8/27.8 & 85.8/37.4 & 60.4/20.9 & 66.3/59.8 & 93.1/9.1 \\
    \textbf{4. \zt{}} & \textbf{76.3/30.3} & \textbf{93.4/45.0} & \textbf{64.5/22.1} & \textbf{88.5/77.6} & \textbf{77.0/3.4} \\
    \midrule
    \multicolumn{6}{@{}l}{\textit{Same-Protocol Backbone \& Stage Ablations}} \\
    MetaMorph (Same) & 72.3/23.9 & 90.8/36.1 & 63.4/19.4 & 81.0/68.9 & 78.5/5.9 \\
    BoT (Same) & 71.2/24.1 & 89.6/35.8 & 60.6/17.5 & 80.3/69.9 & 77.7/6.9 \\
    w/o Cross Dyn-Attn & 70.0/21.9 & 88.8/32.6 & 61.4/16.4 & 74.5/61.2 & 78.9/4.6 \\
    w/o \kinnet{} & 70.2/24.6 & 89.4/36.8 & 47.1/10.7 & 78.7/69.6 & 101.1/5.9 \\
    \bottomrule
  \end{tabular}%
  }}
\end{table}

\begin{figure*}[t]
  \centering
  \includegraphics[width=\textwidth]{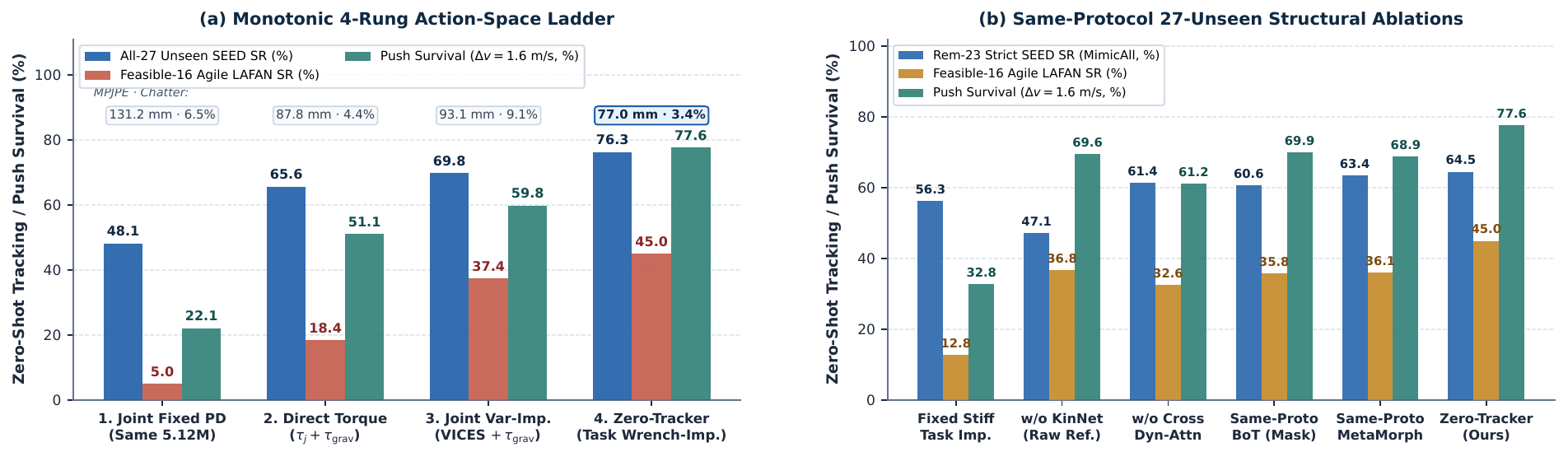}
  \caption{\textbf{Full 27-unseen action-space decomposition and same-protocol structural ablations ($2{,}250$ MBRL iterations, 5.12M params).} \textbf{(a)} All tracking success rates and $1.6\,\text{m/s}$ push survival improve monotonically across the 4-rung action-space ladder on the identical 5.12M dual-space backbone, with \zt{} achieving the lowest error and chatter. \textbf{(b)} Holding \kinnet{} and task-space wrench--impedance fixed, removing $\tilde{J}/\tilde{J}\T$, Gram bias, cross-space Dyn-Attention, or \kinnet{} degrades both unseen agile tracking and $1.6\,\text{m/s}$ push survival ($p \le 2.0\times 10^{-4}$ across paired embodiments).}
  \label{fig:app_action_ablations}
\end{figure*}

\noindent\textbf{Co-Design of Dual-Space Action \& Backbone.}
\cref{tab:action_backbone,fig:app_action_ablations} and Appendix~\ref{app:attn_ablation} show why \emph{both} our puppetry action law and kinematics-embedded backbone are essential across all 27 unseen humanoids under an identical 5.12M-parameter, 2,250-iteration budget, with all agile LAFAN gains significant under paired Wilcoxon tests at $p \le 2.0\times 10^{-4}$. First, holding the 5.12M \kinnet{}$+$\dynnet{} backbone fixed, all tracking success rates and $1.6\,\text{m/s}$ push survival improve monotonically up the 4-rung action-space ladder: Joint Fixed PD collapses to $4.3\%$ All-27 LAFAN and $40.2\% / 22.1\%$ push survival, direct joint torque $\tau_j + \tau_{\text{grav}}$ stalls at $18.4\%$ Feas-16 LAFAN and $51.1\%$ strong-push survival, and diagonal joint VICES~\citep{martin2019vices} cannot represent off-diagonal Cartesian coupling $J\T K_a J$—trailing \zt{} by $7.6$\,pp SEED/LAFAN on Feas-16 and $22.2 / 17.8$\,pp push survival while inflating chatter $2.7\times$ to $9.1\%$ and error by $16.1$\,mm. Within Stage~3, closed-loop wrench pullback $J\T w_a$ drives agile survival and compliant yielding while online $K_a, D_a$ and tangent-lifted joint damping cut chatter by $30\%$ and post-push error by $5.3$\,mm without the $32.8\%$ push collapse of fixed stiff springs, and ablating $K_{p,0}^{-1}$ admittance drops 4-robot agile SR by $23.8$\,pp on 8\,s diagnostic windows. Second, even after gifting \kinnet{}, wrench--impedance, $\tau_{\text{grav}}$, and 13D $\tilde{J}$ features to MetaMorph or BoT, omitting explicit $\tilde{J}/\tilde{J}\T$ transport, $G(q)$ bias, or Cross Dyn-Attention drops Feas-16 LAFAN SR by $8.9\text{--}12.4$\,pp, cuts $1.6\,\text{m/s}$ push survival by $7.7\text{--}16.4$\,pp, and nearly doubles chatter. Removing \kinnet{} halves strict LAFAN SR from $22.1\%$ to $10.7\%$ and adds $24.1$\,mm error; 3-step \kinnet{} cuts projection error by $25.8\%$ over 3-step DLS IK—$35.6\%$ on 19-DoF H1—at $2.89\times$ the speed of 10-step DLS, while \texttt{re-FK} cuts error by $8.8$\,mm and halves chatter and Kin-Attention cuts chatter $1.8\times$ and doubles H1 agility from $15.0\%$ to $31.7\%$. Conversely, analytical DLS-IK with VMC or SRBD-MPC WBIC and open-loop \kinnet{} under nominal PD $\tau_{\text{nom}}$ alone score $\le 0.5\%$ SEED and $0.0\%$ LAFAN on All-27, confirming learned closed-loop wrench--impedance is indispensable.

\subsection{Real-World Zero-Shot Deployment on Physical Unitree G1}
\label{sec:real_sim2real}

\begin{figure*}[t]
  \centering
  \includegraphics[width=\textwidth]{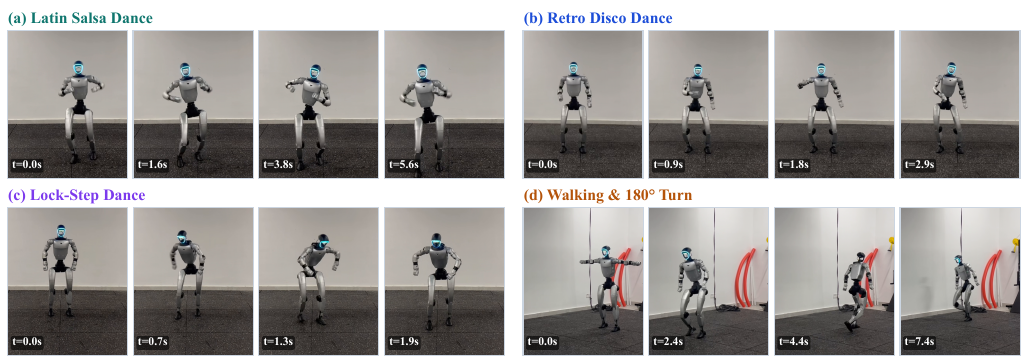}
  \caption{\textbf{Zero-shot real-world deployment on a physical 29-DoF Unitree G1 (0\% G1 training exposure).} Running closed-loop at 50\,Hz on Unitree G1's onboard compute unit with stock motor PD gains and zero target fine-tuning, \zt{} succeeds across \textbf{10/10} untethered trials on rubber matting—including \textbf{(a)} Latin Salsa dance, \textbf{(b)} Retro Disco dance, \textbf{(c)} Lock-Step dance, and \textbf{(d)} untethered walking with $180^\circ$ turning (overhead gantry cable hangs slack/unused).}
  \label{fig:real_sim2real}
\end{figure*}

To verify physical Sim-to-Real transfer without target-embodiment exposure, we deploy a single \zt{} checkpoint—trained solely on the same 6 non-G1 basis robots ($0\%$ Unitree G1 training exposure) with $22$\,ms actuation-delay and rubber-mat contact-friction randomization—directly onto a physical 29-DoF Unitree G1 (\cref{fig:real_sim2real}; protocol in Appendix~\ref{app:sim2real}). The frozen policy runs closed-loop at $50$\,Hz directly on Unitree G1's onboard compute unit, commanding admittance-compensated joint targets to the robot's stock motor PD controllers with zero target-robot fine-tuning or gain retuning. Across $10/10$ ($100\%$) untethered real-world trials on rubber matting spanning neutral walking, slow walking, walking with $180^\circ$ turns, Latin Salsa, Retro Disco, and Lock-Step dances, the robot completes every sequence cleanly without falling or gantry support.

\section{Cross-Embodiment Analysis \& Insights}
\label{sec:analysis}

\begin{figure*}[t]
  \centering
  \includegraphics[width=0.99\textwidth]{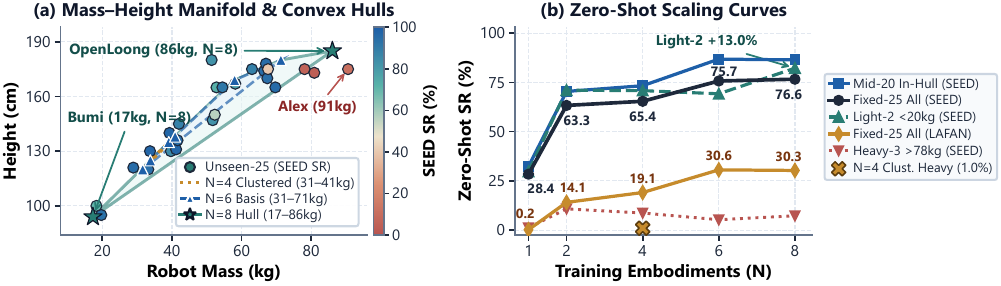}
  \caption{\textbf{Morphological Coverage Scaling on Fixed-25 strictly unseen humanoids under a matched training budget.} \textbf{(a)} Mass--Height manifold of all 33 commercial humanoids showing convex hulls for $N=4$ Clustered, $N=6$ Basis, and $N=8$ Expanded Hull adding Noetix Bumi at 17.3\,kg and OpenLoong at 86.1\,kg. \textbf{(b)} Zero-shot coverage scaling across $N \in \{1,2,4,6,8\}$: $N=8$ boosts Light-2 below 20\,kg by $+13.0\%$ SEED, whereas $N=4$ Clustered sharpens in-hull interpolation yet collapses to $1.0\%$ on extrapolated Heavy-3 above 78\,kg vs.\ $8.7\%$ for $N=4$ Stratified.}
  \label{fig:scaling}
\end{figure*}

\subsection{Morphological Coverage Scaling}
\label{sec:scaling_insight}

To isolate how training embodiment count vs.\ convex-hull coverage governs zero-shot transfer \citep{ai2025scaling}, we train six \zt{} policies under a matched rollout budget of $2{,}250$ iterations with $B=12{,}288$ environments across $N \in \{1, 2, 4\text{ Clustered}, 4\text{ Stratified}, 6, 8\}$ on the Fixed-25 unseen humanoids excluding Bumi and OpenLoong (\cref{fig:scaling}).

\noindent\textbf{1) Two Spanning Extremes Surpass Multi-Robot Baselines.}
Single-robot training at $N=1$ on 40.9\,kg PM01 fails on agile motions at $28.4\%$ SEED and $0.2\%$ LAFAN, whereas \emph{two diagonal Mass--Height endpoints} at $N=2$ spanning 31.6--71.3\,kg jump $+34.9$\,pp to $63.3\%$ SEED and $14.1\%$ LAFAN on Fixed-25—exceeding 6-robot Fixed-25 URMA at $50.3\% / 10.2\%$ and MorphMimic at $38.8\% / 8.5\%$.

\noindent\textbf{2) Hull Vertices Govern Extrapolation Over Clustering.}
Clustering 4 medium humanoids within 31--41\,kg slightly refines Mid-20 in-hull interpolation from $73.3\%$ to $77.3\%$ and Fixed-25 SEED from $65.4\%$ to $68.1\%$, yet collapses extrapolated Heavy-3 above 78\,kg to $1.0\%$ vs.\ $10.8\%$ for $N=2$ Extremes and $8.7\%$ for $N=4$ Stratified while worsening MPJPE by $5.6$\,mm. Mid-20 saturates at $N=6$ with $86.8\%$ SEED and $35.9\%$ LAFAN; expanding hull vertices to $N=8$ across 17.3--86.1\,kg unlocks exterior morphologies, lifting Light-2 by $+13.0\%$ SEED and $+7.5\%$ LAFAN, HighTorque Hi by $+25.5\%$, and IHMC Alex $2.9\times$ from $4.0\%$ to $11.5\%$.

\begin{figure*}[t]
  \centering
  \includegraphics[width=0.92\textwidth]{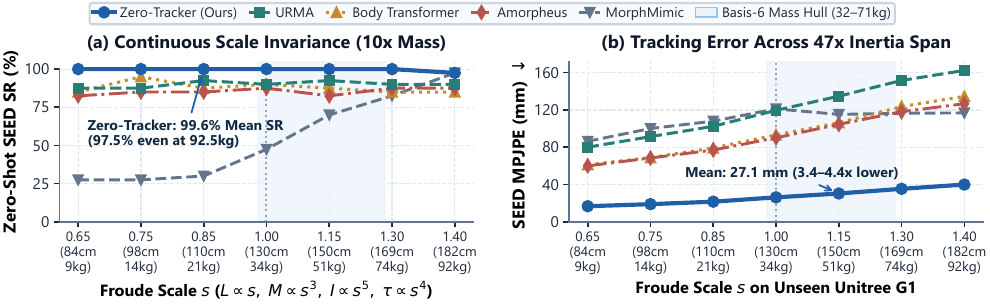}
  \caption{\textbf{Zero-shot continuous Froude scale generalization on held-out Unitree G1 ($s \in [0.65, 1.40]$, $9.3\text{--}92.5$\,kg).} \textbf{(a)} SEED-200 success rate: \zt{} holds $99.6\%$ mean SR ($97.5\%$ at $92.5$\,kg), whereas MorphMimic degrades below $50\%$ at $s \le 1.0$ and collapses to $27.5\%$ at $s \le 0.75$ due to out-of-distribution dimensional FiLM conditioning. \textbf{(b)} SEED MPJPE: \zt{} maintains $27.1$\,mm mean error across $10\times$ mass and $47\times$ inertia.}
  \label{fig:froude_scale}
\end{figure*}

\noindent\textbf{3) Actuator Torque Margins Bound Heavy-Robot Transfer.}
Rather than randomizing hundreds of synthetic skeletons \citep{feng2022genloco,bohlinger2025extreme}, \emph{6--8 real convex-hull vertices} span commercial morphologies. To separate intrinsic scale invariance from motor limits on ${>}78$\,kg robots, exact Froude scaling across $s \in [0.65, 1.40]$ spanning $9.3\text{--}92.5$\,kg—a $10\times$ mass and $47\times$ inertia range—on held-out G1 (\cref{fig:froude_scale}) retains $99.6\%$ mean SEED SR, including $97.5\%$ at $92.5$\,kg, and $27.1$\,mm MPJPE vs.\ $54.6\%$ and $109.2$\,mm for MorphMimic. Restoring Froude-matched $\tau_{\max}$ with $\eta_{\mathrm{Fr}}\!=\!1$ on 8\,s diagnostic windows of real ${>}78$\,kg platforms jumps SEED SR from $14.0\%$ to $79.0\%$ on $90.6$\,kg Alex at $\eta_{\mathrm{Fr}}\!=\!0.40$ and from $3.0\%$ to $54.0\%$—reaching $65.0\%$ at $2\times\tau_{\max}$—on $78.1$\,kg DR02-Pro at $\eta_{\mathrm{Fr}}\!=\!0.54$, confirming sub-Froude motor sizing drives most heavy drops while $80.9$\,kg Apollo at $13.0\% \to 12.0\%$ reflects a joint-limit outlier. On sub-Froude $86.1$\,kg OpenLoong, single-GPU warmstarting reaches $91.5\%$ SEED SR $2\times$ faster in $12$\,min and peaks at $94.0\%$ / $40.0\%$, $+10.0\%$ over scratch, with counterfactual torque, adaptation, and Sim-to-Real sweeps in Appendix~\ref{app:deep_diagnostics}.

\subsection{Coordination Invariance \& Compliant Yielding}
\label{sec:compliant_yielding}

\begin{figure*}[t]
  \centering
  \includegraphics[width=\textwidth]{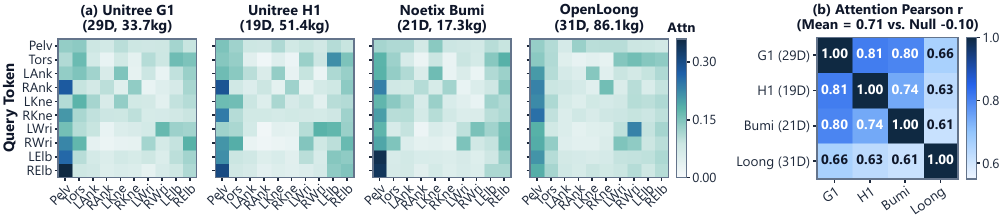}
  \caption{\textbf{Cross-embodiment task-space coordination invariance across heterogeneous humanoid topologies.} \textbf{(a)} Final-layer $10\times 10$ task-space self-attention maps over the pelvis root and 9 articulated anchors during a synchronized 50\,Hz LAFAN walking sequence across four humanoids spanning 19--31\,DoFs and 17.3--86.1\,kg. \textbf{(b)} Mean-centered attention correlation via flattened Pearson $r$, reaching $+0.71$ mean across all 6 pairs and $+0.81$ on G1--H1 vs.\ $+0.58$ cross-motion, $+0.40$ random-init, and $-0.10$ permuted-anchor null.}
  \label{fig:attn_invariance}
\end{figure*}

We next examine how shared weights $\theta$ coordinate heterogeneous bodies and absorb impacts, with time-series trajectories in Appendix~\ref{app:mech_interp}.

\noindent\textbf{1) Jacobian Routing Induces Consistent Task Coordination.}
To test whether $\theta$ learns a consistent coordination pattern on $\mathcal{X}$, we roll out the frozen policy on a synchronized 50\,Hz LAFAN walking clip across four humanoids spanning 19--31\,DoFs and $17.3\text{--}86.1$\,kg: 29-DoF Unitree G1 at 33.7\,kg, 19-DoF Unitree H1 at 51.4\,kg, 21-DoF Noetix Bumi at 17.3\,kg, and 31-DoF OpenLoong at 86.1\,kg. Because raw cosine similarity on non-negative row-stochastic softmax matrices is inflated by their uniform $\frac{1}{10}$ mean, we evaluate \emph{mean-centered Pearson correlation $r$} across flattened $10\times 10$ attention maps over the pelvis and 9 anchors (\cref{fig:attn_invariance}a,b). Correlation averages $r = +0.71$ across all 6 pairs, reaching $+0.81$ on G1--H1 and $+0.80$ on G1--Bumi, exceeding cross-motion at $+0.58$, random-init at $+0.40$, and permuted-anchor null at $-0.10$: $\tilde{J}(q)\T$ and $\tilde{J}(q)$ absorb lever arms to coordinate diverse bodies in $\mathcal{X}$.

\begin{figure*}[t]
  \centering
  \includegraphics[width=\textwidth]{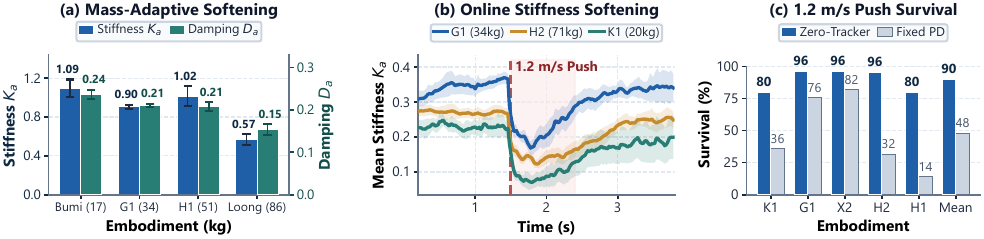}
  \caption{\textbf{Multi-scale adaptive impedance and compliant push recovery diagnostics.} \textbf{(a)} Dimensionless stance ankle stiffness $K_a$ and damping $D_a$ across 17.3--86.1\,kg embodiments soften at higher mass. \textbf{(b)} Online task stiffness $K_a(t)$ averaged over 16 rollouts per robot upon a $1.2\,\text{m/s}$ push impulse at $t=1.5\,\text{s}$. \textbf{(c)} Resulting $1.2\,\text{m/s}$ push recovery survival evaluated across all 200 SEED-200 clips per robot ($89.5\%$ mean vs.\ $47.8\%$ for Fixed PD).}
  \label{fig:app_impedance}
\end{figure*}

\noindent\textbf{2) Task Impedance Softens Automatically With Mass.}
Conditioned on dimensionless torque-margin descriptors $\tau_{\max}/(Mg_0 L_{\text{leg}})$ without manual gain tables, \zt{} automatically softens task impedance on heavier, lower-margin embodiments (\cref{fig:app_impedance}a): across $17.3\text{--}86.1$\,kg, stance ankle stiffness $K_a$ drops from $1.09$ on Bumi to $0.57$ on OpenLoong, with $0.90$ on G1 and $1.02$ on H1, damping $D_a$ drops from $0.24$ to $0.15$, and 9-anchor mean stiffness softens monotonically from $0.67$ to $0.34$ to mitigate impact rebound.

\noindent\textbf{3) Wrench--Impedance Yielding Absorbs External Impacts.}
Replacing rigid joint servos with closed-loop task wrench pullback $J\T w_a$, which supplies $41.5\%$ of RMS torque, provides primary agile actuation and natural compliance—lifting $1.2\,\text{m/s}$ push survival across all 200 SEED-200 clips from $47.8\%$ under Fixed PD to $89.5\%$ (\cref{fig:app_impedance}b,c), including $96.0\%$ vs.\ $31.5\%$ on 71\,kg H2 and $80.0\%$ vs.\ $14.0\%$ on 19-DoF H1. Meanwhile, explicit $K_a, D_a$ contributes $8.9\%$ of RMS torque to cut steady-state chatter by $30\%$ from $4.8\%$ to $3.4\%$ and tighten post-push recovery by $5.3$\,mm over spring-free $J\T w_a$, yet keeping those springs stiff at $K_a=1.20$ collapses $1.6\,\text{m/s}$ push survival to $32.8\%$. \zt{} resolves this trade-off by \emph{actively softening} $K_a, D_a, d_q$ upon impact—dropping mean $K_a$ from $0.349$ to $0.210$ on G1, $0.231$ to $0.091$ on K1, and $0.270$ to $0.145$ on H2—so steady-state precision springs yield compliantly during momentum absorption before restoring stiffness.

\section{Conclusion}
\label{sec:conclusion}

We introduced \zt{}, an end-to-end zero-shot cross-embodiment humanoid tracker co-designing puppetry-inspired motion--wrench impedance admittance with a kinematics-embedded dual-space Transformer. Integrating \kinnet{} preconditioned projection and single-frame tangent velocity lifting, \dynnet{} Jacobian pushforward--pullback transport with kinematic-Gramian attention, and dissipative wrench--impedance admittance eliminates per-robot adapters, fixed joint slots, and per-robot PD retuning across 33 simulated commercial humanoids spanning 17--91\,kg and 18--34\,DoFs, and transfers zero-shot onto a physical 29-DoF Unitree G1 running onboard at 50\,Hz across 10/10 untethered trials. Our analyses further characterize morphological convex-hull coverage across in-hull vs.\ extrapolated embodiments, consistent cross-embodiment task coordination, and compliant impact yielding. Structuring neural policies and action interfaces around motion--wrench manifold duality offers a principled blueprint for zero-shot motor transfer across heterogeneous embodiments.

\noindent\textbf{Limitations.}
While Froude similarity holds up to $92.5$\,kg at $97.5\%$ SR, heavy ${>}78$\,kg platforms with sub-Froude motor torque ratios or outlier joint limits such as Apollo require adaptation such as our 12-minute single-GPU warmstart. Although we validate zero-shot onboard transfer on one physical 29-DoF humanoid (Unitree G1, 10/10 untethered trials) alongside short-horizon 8\,s diagnostic sweeps in Appendix~\ref{app:sim2real} across a $4\times$ nominal stiffness span via $K_{p,0}^{-1}$ admittance, $\pm 30\%$ unmodeled URDF mass/inertia shifts, $\pm 20\%$ motor gain mismatch, $0.4\times\text{--}1.3\times$ ground friction, $3\times$ sensor noise, and $20\text{--}30$\,ms loop delays, broader multi-robot real-hardware deployment under diverse actuators, cross-simulator verification, online inertial identification, and vision-language planning remain important future work.

\section*{Impact Statement}
This work studies cross-embodiment whole-body tracking for humanoid robots, addressing the isolated embodiment silos caused by binding learned policies to black-box joint-setpoint layouts and unadapted PD servos. Enabling a single shared policy to transfer motor skills zero-shot across heterogeneous degrees of freedom, link geometries, and mass scales with low-chatter, compliant impedance admittance execution facilitates unified skill reuse across diversifying humanoid platforms. Its broader societal considerations parallel those of general-purpose robotics, including potential workforce impacts and physical operational risks such as large task-space wrenches under severe URDF/sensor miscalibration or saturation; real-world deployment should therefore enforce hardware torque, deflection, and velocity limits, emergency stops, and human oversight.

\section*{AI Disclosure Statement}
Large language models were used strictly as assistive tools for manuscript language polishing, \LaTeX{} formatting, and plotting/evaluation script utilities. All research hypotheses, mathematical formulations, algorithm implementations, simulation experiments, and scientific claims were conceived, executed, and verified by the authors, who take full responsibility for the entire content of this paper.

\FloatBarrier
\bibliographystyle{abbrvnat}
\bibliography{references}

\newpage
\appendix
\onecolumn
\counterwithin{figure}{section}
\counterwithin{table}{section}
\counterwithin{equation}{section}
\counterwithin{theorem}{section}
\counterwithin{proposition}{section}
\counterwithin{lemma}{section}
\counterwithin{corollary}{section}
\makeatletter\setlength{\@fptop}{0pt}\setlength{\@fpsep}{14pt}\setlength{\@fpbot}{0pt plus 1fil}\makeatother
\section{Mathematical Proofs \& Derivations}
\label{app:proofs}

This appendix provides the mathematical formulations and structural derivations supporting \cref{sec:method,sec:experiments,sec:analysis}: (i) end-to-end hyperoctahedral permutation and sign equivariance alongside Euler--Lagrange Froude dynamic similarity in \cref{app:proof_equiv}, (ii) singularity-safe transpose pullback boundedness, Neumann preconditioning motivation, and single-frame tangent velocity noise suppression in \kinnet{} in \cref{app:proof_kinnet}, (iii) virtual-work adjointness and expressivity separation over static skeletal masks in \dynnet{} in \cref{app:proof_dynnet}, (iv) the quasi-static dissipative power identity (\cref{prop:passivity}), time-varying stiffness modulation power balance, null-space damping, and compliant impact absorption in \cref{app:proof_passivity}, and (v) a stylized convex-hull interpolation--extrapolation motivation underlying morphological coverage scaling in \cref{app:proof_hull}.

\subsection{Hyperoctahedral Group Equivariance \& Euler--Lagrange Froude Invariance}
\label{app:proof_equiv}

Let $B_{N_j} = \mathcal{S}_{N_j} \ltimes \Ztwo^{N_j}$ denote the hyperoctahedral group of $N_j \times N_j$ signed permutation matrices $Q_{P,s} = P S$, where $P \in \{0,1\}^{N_j \times N_j}$ ($P\T P = I_{N_j}$) re-indexes the $N_j$ actuated joints of a URDF asset and $S = \mathrm{diag}(s)$ with $s \in \Ztwo^{N_j} = \{-1,+1\}^{N_j}$ flips arbitrary joint-axis orientation signs. Concretely, for each URDF joint axis $\boldsymbol{a}_j \in \mathbb{S}^2$ expressed in the standing pelvis frame, our input interface assigns $s_j = +1$ if $\langle \boldsymbol{a}_j, (1,\, 1.001,\, 1.002)\rangle > 0$ and $s_j = -1$ if $< 0$ (with lexicographic tie-breaking on the measure-zero orthogonal plane so $s(-\boldsymbol{a}) = -s(\boldsymbol{a})$ holds everywhere), deterministically breaking coordinate-axis ties ($\pm\hat{\boldsymbol{e}}_x, \pm\hat{\boldsymbol{e}}_y, \pm\hat{\boldsymbol{e}}_z$) while passing the continuous canonicalized unit vector $s_j \boldsymbol{a}_j \in \mathbb{S}^2$ into each joint token so canted joint axes (e.g., inclined hip yaw/roll) are observed continuously without discrete axis quantization.

\begin{proposition}[End-to-End $B_{N_j}$ Permutation and Sign Equivariance]
\label{prop:equivariance}
Consider an embodiment $\mathcal{E}$ whose joint coordinates, nominal standing pose, and box limits undergo an arbitrary signed permutation $\widehat{q} = P S q$, $\dot{\widehat{q}} = P S \dot{q}$, and $\widehat{q}_{\mathrm{nom}} = P S q_{\mathrm{nom}}$ with $P \in \mathcal{S}_{N_j}$ and $S = \mathrm{diag}(s) \in \Ztwo^{N_j}$. Composing input-interface axis-sign canonicalization $\widehat{S} = P S P\T$ and output sign restoration (shared identically across all baselines) with the intrinsic $\mathcal{S}_{N_j}$-equivariant \kinnet{}, \dynnet{}, and impedance layers yields exact end-to-end $B_{N_j}$-equivariance:
\begin{equation}
  \pi_\theta\bigl(P S q,\, P S \dot{q};\, \tilde{J}(q) S P\T\bigr) = P S\, \pi_\theta\bigl(q,\, \dot{q};\, \tilde{J}(q)\bigr).
  \label{eq:hyperoct_equiv}
\end{equation}
\end{proposition}

\begin{proof}
Because $P$ is a permutation matrix and $S = \mathrm{diag}(s)$ is diagonal with $S^2 = I_{N_j}$, conjugation $\widehat{S} = P S P\T = \mathrm{diag}(P s)$ is diagonal and involutive ($\widehat{S}\T = \widehat{S} = \widehat{S}^{-1}$). Applying input sign canonicalization yields $\tilde{q} = \widehat{S} \widehat{q} = (P S P\T)(P S q) = P q$ and $\dot{\tilde{q}} = \widehat{S} \dot{\widehat{q}} = P \dot{q}$, reducing any $Q_{P,s} \in B_{N_j}$ strictly to a pure joint permutation $P$. Since physical link poses are coordinate-independent, $\widehat{\mathrm{FK}}_{\mathcal{E}}(\widehat{q}) = \mathrm{FK}_{\mathcal{E}}(q)$, so anchor pose residuals $\widehat{\boldsymbol{e}}_x = \boldsymbol{e}_x$ are invariant, whereas differentiating with respect to $\tilde{q} = P q$ permutes dimensionless Jacobian columns via $\tilde{J}(\tilde{q}) = \tilde{J}(q) P\T \in \R^{54 \times N_j}$ and conjugates the normalized kinematic Gramian:
\begin{equation}
  G(\tilde{q}) = \frac{1}{6} \tilde{J}(\tilde{q})\T \tilde{J}(\tilde{q}) = \frac{1}{6} P \tilde{J}(q)\T \tilde{J}(q) P\T = P\, G(q)\, P\T.
\end{equation}
We proceed by induction. For \kinnet{} in \cref{eq:kin_anc,eq:kin_jt,eq:kin_update}, $\tilde{q}^{(0)} = P q_{\mathrm{nom}}$. Assuming $\tilde{q}^{(k)} = P q^{(k)}$, anchor residuals and reachability norms are $P$-invariant, so $\Delta\widehat{\boldsymbol{x}}^{(k)} = \Delta\boldsymbol{x}^{(k)}$ and the transpose pullback transforms equivariantly as $\Delta\tilde{\boldsymbol{q}}_{\mathrm{raw}}^{(k)} = \tilde{J}(\tilde{q}^{(k)})\T \Delta\boldsymbol{x}^{(k)} = P \tilde{J}(q^{(k)})\T \Delta\boldsymbol{x}^{(k)} = P \Delta\boldsymbol{q}_{\mathrm{raw}}^{(k)}$. Because per-joint projections are shared across tokens and limit margins permute as $\widehat{\boldsymbol{m}}^{(k)} = P\boldsymbol{m}^{(k)}$, queries, keys, and values in head $h$ satisfy $(\widehat{\boldsymbol{Q}}_h, \widehat{\boldsymbol{K}}_h, \widehat{\boldsymbol{V}}_h) = (P\boldsymbol{Q}_h, P\boldsymbol{K}_h, P\boldsymbol{V}_h)$, giving attention logits
\begin{equation}
  \widehat{S}^{(h)} = \frac{(P\boldsymbol{Q}_h)(P\boldsymbol{K}_h)\T}{\sqrt{d_h}} + \alpha_h \bigl(P G(q^{(k)}) P\T\bigr) = P S^{(h)} P\T.
\end{equation}
Since row-wise softmax satisfies $\mathrm{softmax}(P S^{(h)} P\T)(P\boldsymbol{V}_h) = P\,\mathrm{softmax}(S^{(h)})\boldsymbol{V}_h$ and coordinatewise box clipping $\Pi_{\mathcal{Q}}$ commutes with $P$, we obtain $\tilde{q}^{(k+1)} = P q^{(k+1)}$, hence $\tilde{q}_{\text{kin}} = P q_{\text{kin}}$ and $\dot{\tilde{q}}_{\text{kin}} = \mathcal{F}_{\theta}^{\text{vel}}(P\boldsymbol{h}_J^{(K)}, P \tilde{J}(q_{\text{kin}})\T \boldsymbol{V}_{\text{ref}}) = P \dot{q}_{\text{kin}}$.

Similarly, at the input of \dynnet{}, the centroidal token $\widehat{\boldsymbol{z}}^{(0)} = \boldsymbol{z}^{(0)}$ and anchor tokens $\widehat{\boldsymbol{A}}^{(0)} = \boldsymbol{A}^{(0)}$ are invariant while joint tokens satisfy $\widehat{\boldsymbol{Q}}^{(0)} = P\boldsymbol{Q}^{(0)}$. Inductively at layer $\ell$, task self-attention \eqref{eq:dyn_task} preserves $(\widehat{\tilde{\boldsymbol{z}}}^{(\ell)}, \widehat{\tilde{\boldsymbol{A}}}^{(\ell)}) = (\tilde{\boldsymbol{z}}^{(\ell)}, \tilde{\boldsymbol{A}}^{(\ell)})$ and virtual wrenches $\widehat{\boldsymbol{W}}^{(\ell)} = \boldsymbol{W}^{(\ell)}$; the pullback in \eqref{eq:pullback} gives $\tilde{J}(\tilde{q})\T \boldsymbol{W}^{(\ell)} = P \tilde{J}(q)\T \boldsymbol{W}^{(\ell)}$ so $\widehat{\tilde{\boldsymbol{Q}}}^{(\ell)} = P \tilde{\boldsymbol{Q}}^{(\ell)}$; Gram-biased attention in \cref{eq:dyn_jnt,eq:gram_attn} over $[\tilde{\boldsymbol{z}}^{(\ell)}; P\tilde{\boldsymbol{Q}}^{(\ell)}]$ with block-conjugated bias $\mathrm{blkdiag}(0, P G(q) P\T)$ outputs $(\boldsymbol{z}^{(\ell+1)}, P\boldsymbol{Q}^{(\ell+1)}, P\boldsymbol{M}^{(\ell)})$; and the pushforward in \eqref{eq:pushforward} cancels $P$ via orthogonality $P\T P = I_{N_j}$:
\begin{equation}
  \tilde{J}(\tilde{q})\,\widehat{\boldsymbol{M}}^{(\ell)} = \bigl(\tilde{J}(q) P\T\bigr)\bigl(P \boldsymbol{M}^{(\ell)}\bigr) = \tilde{J}(q)\,\boldsymbol{M}^{(\ell)},
\end{equation}
keeping $\widehat{\boldsymbol{A}}^{(\ell+1)} = \boldsymbol{A}^{(\ell+1)}$ strictly invariant. At the physical impedance head \eqref{eq:impedance_law}, task wrenches $(w_a, K_a, D_a)$ are invariant so $\sum_a J_a(\tilde{q})\T f_a = P \sum_a J_a(q)\T f_a$, joint outputs satisfy $(\widehat{u}, \widehat{D}_q) = (P u, P D_q P\T)$, and stance GRF support transforms as $\tau_{\text{grav}}(\tilde{q}) = P \tau_{\text{grav}}(q)$, yielding $\tilde{\tau} = P \tau$. Restoring output signs via $\widehat{\tau} = \widehat{S} \tilde{\tau} = (P S P\T)(P \tau) = P S (P\T P)\tau = P S \tau$ establishes \eqref{eq:hyperoct_equiv}.
\end{proof}

\begin{proposition}[Dimensionless Euler--Lagrange Froude Similarity \& Saturation Threshold]
\label{prop:froude_el}
Let $\mathcal{E}_1$ be a reference humanoid with revolute configuration $q \in \mathcal{Q} \subset \R^{N_j}$, nominal root height $H_1$, mass matrix $M_1(q)$, Coriolis matrix $C_1(q,\dot{q})$, and gravity vector $g_1(q)$, and let $\mathcal{E}_s$ be a uniformly geometrically scaled homologue of factor $s > 0$ at constant material density ($L_s = s L_1$, $H_s = s H_1$, link masses $m_{s,i} = s^3 m_{1,i}$, link inertias $I_{s,i} = s^5 I_{1,i}$). Under Froude time rescaling $t_s = s^{1/2} t_1$, any trajectory $q_s(t_s) = q_1(s^{-1/2} t_s)$ satisfies exact homogeneous dynamics scaling
\begin{equation}
  M_s(q)\ddot{q}_s(t_s) + C_s\bigl(q,\dot{q}_s(t_s)\bigr)\dot{q}_s(t_s) + g_s(q) = s^4 \Bigl(M_1(q)\ddot{q}_1(t_1) + C_1\bigl(q,\dot{q}_1(t_1)\bigr)\dot{q}_1(t_1) + g_1(q)\Bigr).
  \label{eq:froude_el_homog}
\end{equation}
Consequently, under continuous-time Euler--Lagrange dynamics with unsaturated reference actuation ($\|\tau_{1,j}\|_\infty \le \tau_{\max,1,j}$) and scaled contact parameters, Froude-normalized observations are scale-invariant across all $s > 0$, and scaling control torques by $\tau_s = s^4 \tau_1$ yields identical closed-loop joint trajectories $q_s(s^{1/2} t_1) = q_1(t_1)$ if and only if the actuator torque limits $\tau_{\max,s} \in \R_+^{N_j}$ satisfy the dimensionless Froude actuation condition
\begin{equation}
  \eta_{\mathrm{Fr}}(\mathcal{E}_s) \triangleq \min_{1 \le j \le N_j} \frac{\tau_{\max,s,j}}{s^4\, \|\tau_{1,j}\|_\infty} \ge 1.
  \label{eq:froude_margin}
\end{equation}
\end{proposition}

\begin{proof}
Because revolute joint angles $q \in \R^{N_j}$ are dimensionless, link CoM linear Jacobians scale as $J_{s,v,i}(q) = s\, J_{1,v,i}(q)$ while angular Jacobians are scale-invariant, $J_{s,\omega,i}(q) = J_{1,\omega,i}(q)$. Expanding the rigid-body kinetic energy $T_s(q,\dot{q}_s) = \frac{1}{2}\dot{q}_s\T M_s(q)\dot{q}_s$ gives
\begin{equation}
  M_s(q) = \sum_{i} \Bigl((s^3 m_{1,i})(s J_{1,v,i}(q))\T(s J_{1,v,i}(q)) + J_{1,\omega,i}(q)\T (s^5 I_{1,i}) J_{1,\omega,i}(q)\Bigr) = s^5 M_1(q).
\end{equation}
Since Christoffel symbols $\Gamma_{s,ijk}(q) = \frac{1}{2}(\partial_{q_k} M_{s,ij} + \partial_{q_j} M_{s,ik} - \partial_{q_i} M_{s,jk}) = s^5 \Gamma_{1,ijk}(q)$ are linear in $\dot{q}_s$, differentiating $q_s(t_s) = q_1(s^{-1/2} t_s)$ with respect to $t_s = s^{1/2} t_1$ yields $\dot{q}_s(t_s) = s^{-1/2}\dot{q}_1(t_1)$ and $\ddot{q}_s(t_s) = s^{-1}\ddot{q}_1(t_1)$, hence $M_s(q)\ddot{q}_s = s^5 s^{-1} M_1(q)\ddot{q}_1 = s^4 M_1(q)\ddot{q}_1$ and $C_s(q,\dot{q}_s)\dot{q}_s = s^5 s^{-1/2} s^{-1/2} C_1(q,\dot{q}_1)\dot{q}_1 = s^4 C_1(q,\dot{q}_1)\dot{q}_1$. Likewise, gravitational potential $U_{\text{grav},s}(q) = \sum_i (s^3 m_{1,i}) g_0 (s z_{1,i}(q)) = s^4 U_{\text{grav},1}(q)$ gives $g_s(q) = \nabla_q U_{\text{grav},s}(q) = s^4 g_1(q)$, proving \eqref{eq:froude_el_homog}. Under Froude normalization ($p_a / H_s$, $v_a / \sqrt{g_0 H_s} \propto s^{-1/2} v_a$, $\dot{q}_s / \sqrt{g_0 / H_s} \propto s^{1/2}\dot{q}_s$), normalized inputs coincide identically at $t_s = s^{1/2}t_1$, while required joint torques, rotational stiffnesses $k_p \sim \tau/\Delta q \propto s^4$, and joint dampings $k_d \sim \tau/\dot{q}_s \propto s^{4.5}$ scale consistently. Under actuator saturation $\tau_{\text{exec},s,j} = \mathrm{clip}(\tau_{s,j}, -\tau_{\max,s,j}, \tau_{\max,s,j})$, $\tau_{\text{exec},s}(t_s) = s^4 \tau_1(t_1)$ holds along the entire trajectory if and only if \eqref{eq:froude_margin} holds, explaining both the $99.6\%$ zero-shot SR across $s \in [0.65, 1.40]$ ($9.3\text{--}92.5$\,kg) in \cref{fig:froude_scale} and torque-limited degradation on real ${>}78$\,kg platforms with sub-Froude motor sizing ($\tau_{\max,s} \propto s^\beta$, $\beta < 4$, where the declining dimensionless margin descriptor $\tau_{\max}/(Mg_0 L_{\text{leg}})$ also conditions Stage~3 to soften dimensionless $(K_a, D_a)$ on heavier commercial embodiments in \cref{app:mech_interp}).
\end{proof}

\subsection{Singularity-Free Preconditioning \& Tangent Velocity Lifting in \kinnet{}}
\label{app:proof_kinnet}

Consider the dimensionless box-constrained multi-anchor kinematic projection problem on $\mathcal{Q} = [q_{\min}, q_{\max}] \subset \R^{N_j}$:
\begin{equation}
  \min_{q \in [q_{\min}, q_{\max}]}\; E(q) = \frac{1}{2}\bigl\|\boldsymbol{e}_x(q)\bigr\|_2^2,
  \label{eq:kin_opt_obj}
\end{equation}
with dimensionless anchor residual $\boldsymbol{e}_x(q) \in \R^{54}$ (position blocks scaled by $L_a^{-1}$ and $\mathrm{SO}(3)$ rotation errors $e_{R,a} = \mathrm{Log}(R_a\T R_a^{\text{ref}})$), where the isotropic identity $\mathcal{J}_l(e_{R,a})^{-\top} e_{R,a} = e_{R,a}$ simplifies the exact first-order gradient to $\nabla_q E(q) = -\tilde{J}(q)\T \boldsymbol{e}_x(q)$ and $H_{\text{GN}}(q) = \tilde{J}(q)\T \tilde{J}(q) = 6\,G(q) \succeq 0$ forms the small-angle Gauss--Newton curvature approximation.

\noindent\textbf{Analytical Motivation A.3 (Singularity-Safe Transpose Pullback \& Neumann Preconditioning Analogy).}
\label{prop:kinnet_dls}
Let $\tilde{J}(q) = U(q)\Sigma(q)V(q)\T$ have nonzero singular values $\sigma_1(q) \ge \dots \ge \sigma_r(q) > 0$ with $r = \mathrm{rank}(\tilde{J}(q)) \le \min(54, N_j)$. Comparing Moore--Penrose pseudoinverse IK against \kinnet{} highlights two structural properties:
\begin{enumerate}
  \item \textbf{Singularity safety vs.\ pseudoinverse blow-up:} For any residual $\boldsymbol{e}_x$ with $\langle u_r(q), \boldsymbol{e}_x\rangle \neq 0$ along an approaching kinematic singularity $\sigma_r(q) \to 0^+$, the Moore--Penrose step $\tilde{J}(q)^+ \boldsymbol{e}_x = \sum_{i=1}^r \frac{\langle u_i(q), \boldsymbol{e}_x\rangle}{\sigma_i(q)} v_i(q)$ diverges as $\|\tilde{J}(q)^+ \boldsymbol{e}_x\|_2 \ge |\langle u_r(q), \boldsymbol{e}_x\rangle|/\sigma_r(q) \to +\infty$. By contrast, on compact revolute chains $\mathcal{Q} = [q_{\min}, q_{\max}]$, $\sigma_1(\tilde{J}(q)) \le \sup_{q \in \mathcal{Q}}\|\tilde{J}(q)\|_2 < \infty$ is uniformly bounded even when $\sigma_r(q) \to 0^+$ or $N_j < 54$, and box clipping $\Pi_{\mathcal{Q}}$ guarantees $q^{(k+1)} \in \mathcal{Q}$ unconditionally. Under an idealized origin-preserving Lipschitz block ($\mathcal{F}_{\theta}^{\mathrm{anc}}(0, \boldsymbol{\rho}) = 0$, $\mathcal{F}_{\theta}^{\mathrm{jnt}}(0, \boldsymbol{m}; G) = 0$; in practice approximated up to learned biases and LayerNorm/softmax nonlinearities), each step further obeys
  \begin{equation}
    \|q^{(k+1)} - q^{(k)}\|_2 \le L_{\mathrm{jnt}}\, L_{\mathrm{anc}}\, \sigma_1\bigl(\tilde{J}(q^{(k)})\bigr)\, \|\boldsymbol{e}_x^{(k)}\|_2 < \infty.
    \label{eq:kin_lipschitz_bound}
  \end{equation}
  \item \textbf{Neumann expansion motivation from Damped Least Squares (DLS):} Since $6\,G(q) = \tilde{J}(q)\T\tilde{J}(q)$ has largest eigenvalue $\sigma_1(q)^2$, for any damping $\lambda > 0$ and step size $0 < \beta < 2/(\sigma_1(q)^2 + \lambda)$, eigenvalues of $A_\beta(q) = \beta(6G(q) + \lambda I_{N_j})$ lie in $[\beta\lambda,\, \beta(\sigma_1(q)^2 + \lambda)] \subset (0,2)$, so the Levenberg--Marquardt DLS step $\Delta q_{\mathrm{DLS}} = (6\,G(q) + \lambda I_{N_j})^{-1} \tilde{J}(q)\T \boldsymbol{e}_x$ \citep{nakamura1986inverse,buss2004ik} admits the convergent matrix-free series
  \begin{equation}
    \bigl(6\,G(q) + \lambda I_{N_j}\bigr)^{-1} \tilde{J}(q)\T = \beta \sum_{m=0}^{\infty} \Bigl(I_{N_j} - \beta\bigl(6\,G(q) + \lambda I_{N_j}\bigr)\Bigr)^m \tilde{J}(q)\T,
    \label{eq:neumann_dls}
  \end{equation}
  with spectral contraction factor $\rho(I - A_\beta(q)) = \max(|1 - \beta\lambda|,\, |1 - \beta(\sigma_1(q)^2 + \lambda)|) < 1$. Because softmax self-attention with additive bias $G(q^{(k)})$ is nonlinear rather than an exact matrix polynomial, \eqref{eq:neumann_dls} serves as an analytical motivation rather than an equivalence proof: conditioning $\mathcal{F}_{\theta}^{\mathrm{jnt}}$ on $G(q^{(k)})$ and limit margins $\boldsymbol{m}^{(k)}$ exposes second-order inter-joint Hessian coupling across $K$ steps without $O(N_j^3)$ matrix inversion, validated empirically against $K=3$ and $K=10$ DLS IK in \cref{tab:ik_and_micro}.
\end{enumerate}

\begin{lemma}[Noise Suppression of Single-Frame Tangent Velocity Lifting vs.\ Finite-Differencing]
\label{lem:vel_jitter}
Let $q^*(t) \in C^2([0,T]; \mathcal{Q})$ denote the underlying smooth joint trajectory and suppose $K$-step iterative projection at control interval $\Delta t > 0$ produces $q_{\mathrm{kin},t} = q^*(t) + \epsilon_t$, where $\{\epsilon_t\}$ is zero-mean wide-sense stationary truncation jitter with variance $\mathbb{E}[\|\epsilon_t\|_2^2] = \sigma_\epsilon^2$ and lag-1 correlation $\rho_1 = \mathbb{E}[\langle \epsilon_t, \epsilon_{t-\Delta t}\rangle]/\sigma_\epsilon^2 < 1$. Then:
\begin{enumerate}
  \item Backward finite-differencing $\hat{\dot{q}}_{\mathrm{FD},t} = (q_{\mathrm{kin},t} - q_{\mathrm{kin},t-\Delta t})/\Delta t$ suffers $O(1/\Delta t^2)$ mean-squared error amplification
  \begin{equation}
    \mathbb{E}\bigl[\|\hat{\dot{q}}_{\mathrm{FD},t} - \dot{q}^*(t)\|_2^2\bigr] = \frac{2(1 - \rho_1)\,\sigma_\epsilon^2}{\Delta t^2} + O(\Delta t^2),
    \label{eq:fd_jitter_var}
  \end{equation}
  with jitter power spectral density $S_{\mathrm{FD}}(\omega) = \frac{4\sin^2(\omega\Delta t/2)}{\Delta t^2} S_\epsilon(\omega)$ peaking at $4/\Delta t^2$ at the Nyquist frequency $\omega = \pi/\Delta t$.
  \item Under $L_{\mathrm{vel}}$-Lipschitz $\mathcal{F}_{\theta}^{\mathrm{vel}}$ and $L_J$-Lipschitz $q \mapsto \tilde{J}(q)\T$ on compact $\mathcal{Q}$, single-frame tangent velocity lifting $\dot{q}_{\mathrm{kin},t} = \mathcal{F}_{\theta}^{\mathrm{vel}}(\boldsymbol{h}_J^{(K)}(q_{\mathrm{kin},t}), \tilde{J}(q_{\mathrm{kin},t})\T \boldsymbol{V}_{\mathrm{ref},t})$ satisfies, relative to the jitter-free lift $\dot{q}_{\mathrm{clean},t}$ at $q^*(t)$,
  \begin{equation}
    \mathbb{E}\bigl[\|\dot{q}_{\mathrm{kin},t} - \dot{q}_{\mathrm{clean},t}\|_2^2\bigr] \le C_{\mathrm{lift}}\, \sigma_\epsilon^2 = O(\sigma_\epsilon^2),
    \label{eq:lift_jitter_bound}
  \end{equation}
  with $C_{\mathrm{lift}} = 2 L_{\mathrm{vel}}^2 (L_h^2 + L_J^2 \|\boldsymbol{V}_{\mathrm{ref},t}\|_F^2)$, independent of $1/\Delta t$.
\end{enumerate}
\end{lemma}

\begin{proof}
By Taylor's theorem, $(q^*(t) - q^*(t-\Delta t))/\Delta t - \dot{q}^*(t) = -\frac{\Delta t}{2}\ddot{q}^*(\xi_t)$ for $\xi_t \in [t-\Delta t, t]$. Since $\mathbb{E}[\epsilon_t - \epsilon_{t-\Delta t}] = 0$, expanding $\hat{\dot{q}}_{\text{FD},t} - \dot{q}^*(t) = \frac{\epsilon_t - \epsilon_{t-\Delta t}}{\Delta t} - \frac{\Delta t}{2}\ddot{q}^*(\xi_t)$ gives $\mathbb{E}[\|\epsilon_t - \epsilon_{t-\Delta t}\|_2^2]/\Delta t^2 = (2\sigma_\epsilon^2 - 2\rho_1\sigma_\epsilon^2)/\Delta t^2$, proving \eqref{eq:fd_jitter_var}; the discrete-time transfer function $(1 - e^{-\mathrm{i}\omega\Delta t})/\Delta t$ has squared magnitude $|1 - e^{-\mathrm{i}\omega\Delta t}|^2 / \Delta t^2 = 4\sin^2(\omega\Delta t/2)/\Delta t^2$. For claim (2), using $L_h$-Lipschitz dependence of $\boldsymbol{h}_J^{(K)}$ on $q_{\text{kin},t}$ and $\|\tilde{J}(q_{\text{kin},t})\T - \tilde{J}(q^*(t))\T\|_2 \le L_J \|\epsilon_t\|_2$, squaring and taking expectations yields \eqref{eq:lift_jitter_bound}, explaining why single-frame tangent-lifted $\dot{q}_{\text{kin}}$ halves $>12$\,Hz SEED torque chatter ($8.0\% \to 4.4\%$) in \cref{tab:ablations}.
\end{proof}

\subsection{Virtual-Work Adjointness \& Posture-Dependent Inductive Bias in \dynnet{}}
\label{app:proof_dynnet}

Let $T_q\mathcal{Q} \cong \R^{N_j}$ and $T_x\mathcal{X} \cong \R^{54}$ denote the joint and dimensionless task tangent velocity spaces with dual cotangent wrench spaces $T_q^*\mathcal{Q}$ and $T_x^*\mathcal{X}$.

\begin{proposition}[Adjoint Power Conservation \& Posture-Dependent Structural Bias]
\label{prop:dynnet_gram}
Along any embodiment $\mathcal{E}$ with dimensionless Jacobian $\tilde{J}(q) \in \R^{54 \times N_j}$ and Gramian $G(q) = \frac{1}{6}\tilde{J}(q)\T \tilde{J}(q)$:
\begin{enumerate}
  \item \textbf{Multi-channel virtual-work duality:} Across all $K_c$ latent wrench channels $\boldsymbol{W} \in \R^{54 \times K_c}$ and motion channels $\boldsymbol{M} \in \R^{N_j \times K_c}$, the pullback \eqref{eq:pullback} and pushforward \eqref{eq:pushforward} satisfy exact Frobenius adjointness $\langle \boldsymbol{W}, \tilde{J}(q)\boldsymbol{M}\rangle_F = \langle \tilde{J}(q)\T \boldsymbol{W}, \boldsymbol{M}\rangle_F$.
  \item \textbf{Automatic branch sparsity:} Let $\mathcal{A}(j) \subseteq \{1,\dots,9\}$ denote the set of anchors kinematically downstream of joint $j$. Whenever $\mathcal{A}(j) \cap \mathcal{A}(k) = \emptyset$, $G_{jk}(q) \equiv 0$ for all $q \in \mathcal{Q}$.
  \item \textbf{Posture-varying coupling vs.\ static binary skeletal masks:} On any kinematic chain containing a 3-DoF spherical/Euler joint group (e.g., shoulder or hip yaw--roll--pitch), there exist postures $q^{(1)}, q^{(2)} \in \mathcal{Q}$ on the identical URDF tree such that $|G_{jk}(q^{(1)})| > 0$ (collinear axes, gimbal-coupled) while $G_{jk}(q^{(2)}) = 0$ (orthogonal decoupled axes), whereas every static topology mask $A_{\mathrm{skel}} \in \{0,1\}^{N_j \times N_j}$ \citep{sferrazza2024body,xue2026xhugwbc} assigns a posture-invariant constant $A_{\mathrm{skel}}(q^{(1)}) = A_{\mathrm{skel}}(q^{(2)})$.
\end{enumerate}
\end{proposition}

\begin{proof}
Claim (1) follows from $\langle \boldsymbol{W}, \tilde{J}(q)\boldsymbol{M}\rangle_F = \mathrm{tr}(\boldsymbol{W}\T \tilde{J}(q)\boldsymbol{M}) = \mathrm{tr}((\tilde{J}(q)\T\boldsymbol{W})\T \boldsymbol{M}) = \langle \tilde{J}(q)\T\boldsymbol{W}, \boldsymbol{M}\rangle_F$, generalizing single-channel virtual power $\langle f, \tilde{J}(q)\dot{q}\rangle = \langle \tilde{J}(q)\T f, \dot{q}\rangle$ \citep{murray1994mathematical}. For claim (2), block $a$ of column $\tilde{J}_{:,j}(q)$ vanishes identically whenever $a \notin \mathcal{A}(j)$; thus $\mathcal{A}(j) \cap \mathcal{A}(k) = \emptyset \implies \tilde{J}_{a,j}(q)\T \tilde{J}_{a,k}(q) = 0$ for every $a \in \{1,\dots,9\}$, yielding $G_{jk}(q) = \frac{1}{6}\sum_{a=1}^9 \tilde{J}_{a,j}(q)\T \tilde{J}_{a,k}(q) \equiv 0$. For claim (3), consider consecutive yaw ($j$), roll ($r$), and pitch ($k$) revolute joints intersecting at a common joint center $p_0$ with downstream anchor of characteristic scale $L_a$ along the roll axis $p_a - p_0 = \ell \hat{e}_x$: under dimensionless Jacobian scaling $\tilde{J}_a = \mathrm{diag}(L_a^{-1} I_3, I_3)J_a$, at roll angle $q_r = \pi/2$ ($q^{(1)}$), $\hat{\omega}_k(q^{(1)}) = \pm \hat{\omega}_j(q^{(1)})$ become collinear (gimbal lock), giving $G_{jk}(q^{(1)}) = \pm \frac{1}{6}(1 + (\ell/L_a)^2) \neq 0$; at $q_r = 0$ ($q^{(2)}$), $\hat{\omega}_j = \hat{e}_z \perp \hat{\omega}_k = \hat{e}_y$ and $(\hat{e}_z \times (\ell/L_a)\hat{e}_x) \cdot (\hat{e}_y \times (\ell/L_a)\hat{e}_x) = 0$, giving $G_{jk}(q^{(2)}) = 0$. Since $A_{\text{skel}}$ depends only on the static parent--child graph, it is posture-invariant and cannot distinguish $q^{(1)}$ from $q^{(2)}$.
\end{proof}

\subsection{Derivation of \cref{prop:passivity}, Null-Space Damping \& Impact Momentum Absorption}
\label{app:proof_passivity}

\begin{proof}[Derivation of \cref{prop:passivity}]
Consider the underactuated floating-base Euler--Lagrange dynamics $M_{\text{fb}}(\xi)\ddot{\xi} + C_{\text{fb}}(\xi,\dot{\xi})\dot{\xi} + g_{\text{fb}}(\xi) = S_a\T\tau + J_c(\xi)\T\lambda_c$ \citep{featherstone2008rigid,hyon2007passivity} with generalized coordinates $\xi = (x_b, q)$ and unilateral foot contacts $\lambda_c$. To analyze structural damping during stance regulation (not claiming hybrid flight-phase closed-loop stability), restrict to a non-slipping stance phase ($J_c\dot{\xi} = 0$) where stance-foot GRF pullback $\tau_{\text{grav}}(q) = -\sum_{f\in\{\text{L,R}\}} J_{p,f}(q)\T f_{\text{nom},f}$ ($f_{\text{nom},f,z} = \gamma_g w_{\text{stance},f} M g_0$) supports nominal weight while pelvis/torso pitch--roll stabilization moments route through stance ankles and hips since root-frame $J_{\text{pelvis}}(q) \equiv 0$. On the stance-anchored actuated subsystem $M(q)\ddot{q} + C(q,\dot{q})\dot{q} + g_{\text{st}}(q) = \tau$ with residual uncompensated gravity $\Delta g(q) \triangleq g_{\text{st}}(q) - \tau_{\text{grav}}(q)$, differentiating kinetic energy $T(q,\dot{q}) = \frac{1}{2}\dot{q}\T M(q)\dot{q}$ yields
\begin{equation}
  \dot{T} = \dot{q}\T M(q)\ddot{q} + \frac{1}{2}\dot{q}\T \dot{M}(q)\dot{q}
  = \dot{q}\T\bigl(\tau - C(q,\dot{q})\dot{q} - g_{\text{st}}(q)\bigr) + \frac{1}{2}\dot{q}\T \dot{M}(q)\dot{q}
  = \bigl(\tau - g_{\text{st}}(q)\bigr)\T \dot{q},
\end{equation}
where $\frac{1}{2}\dot{q}\T(\dot{M}(q) - 2C(q,\dot{q}))\dot{q} = 0$ by skew-symmetry of $\dot{M}(q) - 2C(q,\dot{q})$ \citep{murray1994mathematical}. Substituting the admittance-realized control law \eqref{eq:impedance_law} on unsaturated channels (with positive-diagonal $A = K_{p,0}K_{p,\text{eff}}^{-1} \in [0.65, 1.0]$ and positive-diagonal $\tilde{D}_q$, absorbing translational $L_a^{-1}$ scaling into physical-unit work-conjugate $K_a, D_a$) gives
\begin{equation}
  \dot{T} = \sum_{a=1}^{9} \bigl(w_a + K_a e_a + D_a \dot{e}_a\bigr)\T J_a(q)\dot{q} + K_{p,0}(q_{\text{kin}} - q)\T \dot{q} + \bigl(A\tilde{u} - \Delta g(q) - \hat{D}_q(\dot{q} - \dot{q}_{\text{kin}})\bigr)\T \dot{q},
\end{equation}
with positive-diagonal total joint damping $\hat{D}_q = K_{d,0} + A\tilde{D}_q \succ 0$. Under local quasi-static regulation ($\dot{x}_a^{\text{ref}} = 0$, $\dot{q}_{\text{kin}} = 0$, $q_{\text{kin}}$ locally constant) and locally frozen gains $K_{p,0}, K_a \succ 0$ within local $\mathrm{SO}(3)$ exponential coordinates ($\mathcal{J}_l(e_{R,a}) \approx I_3$), $\dot{x}_a = J_a(q)\dot{q}$ and $\dot{e}_a = -\dot{x}_a = -J_a(q)\dot{q}$. Differentiating combined posture-plus-task elastic storage $V(q, \{e_a\}) = \frac{1}{2}\|q - q_{\text{kin}}\|_{K_{p,0}}^2 + \frac{1}{2}\sum_{a=1}^9 \|e_a\|_{K_a}^2 \ge 0$ gives $\dot{V} = (q - q_{\text{kin}})\T K_{p,0}\dot{q} - \sum_{a=1}^9 e_a\T K_a J_a(q)\dot{q}$, so $\frac{\mathrm{d}\mathcal{H}}{\mathrm{d}t} = \dot{T} + \dot{V}$ cancels both conservative spring powers to yield exact local power balance:
\begin{equation}
  \frac{\mathrm{d}\mathcal{H}}{\mathrm{d}t} = \sum_{a=1}^{9} w_a\T \dot{x}_a + \bigl(A\tilde{u} - \Delta g(q)\bigr)\T \dot{q} - \sum_{a=1}^{9} \|\dot{x}_a\|_{D_a}^2 - \|\dot{q}\|_{\hat{D}_q}^2.
  \label{eq:exact_power_balance}
\end{equation}
Applying Young's inequality $p\T v \le \frac{1}{2}\|p\|_2^2 + \frac{1}{2}\|v\|_2^2$ to $(D_a^{-1/2}w_a)\T(D_a^{1/2}\dot{x}_a)$ and $(\hat{D}_q^{-1/2}(A\tilde{u} - \Delta g))\T(\hat{D}_q^{1/2}\dot{q})$ in \eqref{eq:exact_power_balance} yields the local quasi-static dissipative power bound \cref{eq:passivity} for any unseen $M(q) \succ 0$ (reducing to $\frac{\mathrm{d}\mathcal{H}}{\mathrm{d}t} \le 0$ when $w_a = 0, A\tilde{u} = \Delta g$, while state-dependent $(w_a, \tilde{u})$ act as active tracking inputs during agile motion). Beyond quasi-static regulation, time-varying $K_a(t)$ \citep{ferraguti2013tank,kronander2016stability} injects stiffness-modulation power $P_{\dot{K}} = \frac{1}{2}\sum_{a=1}^9 e_a\T \dot{K}_a(t) e_a$. Measured directly along closed-loop post-EMA LAFAN-60 trajectories across five benchmark humanoids, active feedforward/feedback torque above nominal posture regulation decomposes into $41.5\%$ task wrench pullback $J\T w_a$, $31.9\%$ joint residual and learned damping $\tilde{u} - \tilde{D}_q(\dot{q}-\dot{q}_{\text{kin}})$, $17.7\%$ stance support $\tau_{\text{grav}}$, and $8.9\%$ explicit task spring-damper $J\T(K_a e_a + D_a \dot{e}_a)$ (mean $K_a = 0.35, D_a = 0.08 > 0$). Empirically, cycle-averaged $\overline{P}_{\dot{K}} = 0.000$, and even on $\dot{K}_a > 0$ recovery spikes ($0.11$), task damping dissipation $P_{\text{diss}} = \sum_a \dot{e}_a\T D_a \dot{e}_a$ ($0.32$) is $2.91\times$ larger—yielding $\int (P_{\dot{K}} - P_{\text{diss}})\,\mathrm{d}t < 0$ on $98.3\%$ of agile episodes alongside asymmetric \emph{fast-soften, slow-recover} push profiles ($\dot{K}_a \in [-2.61, -1.78]\,\mathrm{s}^{-1}$ vs.\ $[+0.27, +0.58]\,\mathrm{s}^{-1}$ in \cref{fig:app_impedance}b).
\end{proof}

\begin{corollary}[Strict Null-Space Dissipation on Redundant Morphologies]
\label{cor:iss_passivity}
Under \cref{prop:passivity} with $\hat{D}_q \succeq \underline{d}_q I_{N_j} \succ 0$ on kinematically redundant humanoids ($N_j > \mathrm{rank}(J(q))$), every nonzero internal null-space velocity $\dot{q}_{\mathrm{null}} \in \ker J(q) \setminus \{0\}$ produces zero task-space dissipation $\sum_{a=1}^9 \|\dot{x}_a\|_{D_a}^2 = 0$ yet strictly positive joint dissipation $\frac{1}{2}\|\dot{q}_{\mathrm{null}}\|_{\hat{D}_q}^2 \ge \frac{1}{2}\underline{d}_q \|\dot{q}_{\mathrm{null}}\|_2^2 > 0$ in \cref{eq:passivity}, damping internal self-motion on high-DoF limbs.
\end{corollary}

\begin{proposition}[Peak Contact Wrench \& ZMP Tipping Reduction Under Compliant Yielding]
\label{prop:impact_yielding}
Consider linearized horizontal CoM disturbance dynamics $M_{\mathrm{eff}}\ddot{e} + D_{\mathrm{eff}}\dot{e} + K_{\mathrm{eff}} e = 0$ ($M_{\mathrm{eff}}, K_{\mathrm{eff}}, D_{\mathrm{eff}} > 0$) subjected to an impulsive push momentum $J_{\mathrm{imp}} = M_{\mathrm{eff}} v_0$ at $t = t_0^+$ ($e(t_0^+) = 0$, $\dot{e}(t_0^+) = v_0$). For all $t \ge t_0^+$, the restoring wrench $F(t) = K_{\mathrm{eff}} e(t) + D_{\mathrm{eff}} \dot{e}(t)$ and peak excursion satisfy
\begin{equation}
  \sup_{t \ge t_0^+} |F(t)| \le v_0 \sqrt{M_{\mathrm{eff}} K_{\mathrm{eff}} + D_{\mathrm{eff}}^2}, \qquad \sup_{t \ge t_0^+} |e(t)| \le v_0 \sqrt{\frac{M_{\mathrm{eff}}}{K_{\mathrm{eff}}}}.
  \label{eq:zmp_impact_bound}
\end{equation}
Consequently, keeping the ankle overturning moment $h_{\mathrm{CoM}}|F(t)| \le M_{\mathrm{eff}} g_0 r_{\mathrm{foot}}$ inside the support polygon of half-length $r_{\mathrm{foot}}$ is satisfied by lowering $(K_{\mathrm{eff}}, D_{\mathrm{eff}})$ under large impulses $v_0$ or heavy inertias $M_{\mathrm{eff}}$.
\end{proposition}

\begin{proof}
Along $t \ge t_0^+$, total mechanical energy $E(t) = \frac{1}{2}M_{\mathrm{eff}}\dot{e}(t)^2 + \frac{1}{2}K_{\mathrm{eff}}e(t)^2$ satisfies $\dot{E}(t) = -D_{\mathrm{eff}}\dot{e}(t)^2 \le 0$, so $K_{\mathrm{eff}} e(t)^2 + M_{\mathrm{eff}}\dot{e}(t)^2 = 2E(t) \le 2E(t_0^+) = M_{\mathrm{eff}} v_0^2$, which immediately implies $|e(t)| \le v_0\sqrt{M_{\mathrm{eff}}/K_{\mathrm{eff}}}$. Applying Cauchy--Schwarz to $F(t) = \sqrt{K_{\mathrm{eff}}}\,(\sqrt{K_{\mathrm{eff}}}e(t)) + \frac{D_{\mathrm{eff}}}{\sqrt{M_{\mathrm{eff}}}}(\sqrt{M_{\mathrm{eff}}}\dot{e}(t))$ yields
\begin{equation}
  |F(t)| \le \sqrt{K_{\mathrm{eff}} + \frac{D_{\mathrm{eff}}^2}{M_{\mathrm{eff}}}}\,\sqrt{K_{\mathrm{eff}} e(t)^2 + M_{\mathrm{eff}}\dot{e}(t)^2} \le \sqrt{K_{\mathrm{eff}} + \frac{D_{\mathrm{eff}}^2}{M_{\mathrm{eff}}}}\,\sqrt{M_{\mathrm{eff}}}\,v_0 = v_0\sqrt{M_{\mathrm{eff}} K_{\mathrm{eff}} + D_{\mathrm{eff}}^2},
\end{equation}
proving \eqref{eq:zmp_impact_bound}. Hence online gain softening ($K_a, D_a \downarrow$ upon impact in \cref{fig:app_impedance}b) and mass-adaptive baseline softening in \cref{fig:app_impedance}a attenuate peak ZMP tipping moments by trading excessive reaction force for bounded compliant stroke $|e(t)|$.
\end{proof}

\subsection{Stylized Convex-Hull Interpolation--Extrapolation Motivation}
\label{app:proof_hull}

\noindent\textbf{Analytical Motivation A.6 (Stylized Convex-Hull Interpolation vs.\ Extrapolation Decomposition).}
\label{prop:convex_hull}
To build geometric intuition for the empirical scaling patterns in \cref{fig:scaling,tab:scaling} (rather than asserting a verifiable bound on closed-loop RL risk), let $\phi: \mathcal{E} \mapsto \R^{10}$ map each humanoid to its 10-dimensional dimensionless morphology descriptor (limb ratios, torque-to-weight margins $\tau_{\max}/(Mg_0 L_{\mathrm{leg}})$, and DoF topology). Under a stylized surrogate risk $\mathcal{R}_\theta(z) \ge 0$ that is $L_{\mathcal{R}}$-Lipschitz and $\gamma$-approximately convex on $\mathcal{C}_N = \mathrm{conv}\{\phi(\mathcal{E}_i)\}_{i=1}^N$, projecting $\phi(\mathcal{E}_{\mathrm{test}})$ onto $\hat{z} = \sum_{i=1}^N \lambda_i \phi(\mathcal{E}_i) \in \mathcal{C}_N$ decomposes test error into an interior interpolation floor plus an exterior Euclidean distance penalty:
\begin{equation}
  \mathcal{R}_\theta\bigl(\phi(\mathcal{E}_{\mathrm{test}})\bigr) \le \sum_{i=1}^{N} \lambda_i \mathcal{R}_\theta\bigl(\phi(\mathcal{E}_i)\bigr) + \gamma + L_{\mathcal{R}}\,\mathrm{dist}_2\bigl(\phi(\mathcal{E}_{\mathrm{test}}),\, \mathcal{C}_N\bigr).
  \label{eq:hull_risk_bound}
\end{equation}
Qualitatively, interior morphologies $\phi(\mathcal{E}_{\mathrm{test}}) \in \mathcal{C}_N$ incur $\mathrm{dist}_2 = 0$, motivating why spanning extreme hull vertices ($N=2, 6, 8$) substantially improves exterior Heavy/Light transfer whereas tight interior clustering ($N=4$ Clustered) sharpens Mid-20 interpolation at the expense of Heavy-3 extrapolation (\cref{fig:scaling,tab:scaling}).

\needspace{7\baselineskip}
\section{Implementation Details \& Hyperparameters}
\label{app:impl}

\noindent\textbf{Dataset Provenance, Asymmetric Differentiable MBRL Pipeline \& Admittance Execution.}
All policies execute at 50\,Hz ($\Delta t = 20$\,ms) over high-rate MuJoCo physics stepping using 6 non-G1 basis robots (EngineAI PM01, AgiBot A3, Unitree H2, Booster T1, Roboparty Atom01, and RP1; 0\% Unitree G1 exposure). Training uses \emph{exclusively} \emph{SEED-Train} ($500$ curated human whole-body locomotion, turning, squatting, and upper-body mocap clips from AMASS \citep{mahmood2019amass} retargeted via SMPL-X kinematic fitting at $30$\,Hz, $0.95$\,h total, with \emph{zero} LAFAN1 training exposure). Zero-shot evaluation spans two strictly disjoint benchmarks: (i) \emph{SEED-200} ($200$ held-out clips, $0.39$\,h, $0$ file overlap with SEED-Train) and (ii) \emph{LAFAN-60} (all $60$ obstacle-free whole-body sequences across all $5$ subjects of Ubisoft LAFAN1 \citep{harvey2020lafan}, $4.60$\,h, excluding only the $17$ prop-obstacle sequences and $100\%$ corpus-disjoint from training). Following SuperMimic \citep{liao2026supermimic}, \zt{}, all four baselines, and all ablations train under the \emph{exact same asymmetric multi-embodiment differentiable MBRL framework} on 8$\times$RTX 4090 GPUs: (1) for models with \kinnet{}, a $25$\,s self-supervised kinematic warmup ($4{,}000$ updates across the $6$ basis URDFs only, $B=2{,}048$/GPU, zero external IK labels or unseen URDFs) minimizes analytical $\mathrm{FK}_{\mathcal{E}}(q_{\text{kin}}) \ominus x^{\text{ref}}$; (2) during closed-loop RL—\emph{identically $4{,}200$ iterations for \zt{} and all four baselines in \cref{tab:main_33}}, and \emph{identically $2{,}250$ iterations for all Stage-2A ablations in \cref{tab:action_backbone}} (with \kinnet{} co-tuned at $0.15\times$ lr after iter $2{,}000$ in full $4{,}200$-iter runs)—each basis-robot GPU worker maintains a training-only per-embodiment differentiable world model ($[2048]^3$ MLP, fit window $H_{\text{wm}}=14$ on a $720$-step MuJoCo replay ring with $1$ environment collection step per iteration) and GAE value critic ($[1024,512,256]$), backpropagating exact first-order analytical gradients through $H=16$ ($0.32$\,s, $B_{\pi}=1{,}280$) imagined rollouts $\mathcal{J}(\theta) = \mathbb{E}[\sum_{k=0}^{H-1}\gamma^k c_k r_k + \gamma^H c_{H-1}V_\phi(s_H)]$ and averaging $\nabla_\theta\mathcal{J}$ across basis robots via \texttt{all\_reduce}. Reaching $94.0\%$ SEED / $54.4\%$ LAFAN on Seen basis robots for MorphMimic ($5.53$M params) and $90.4\%$ SEED for URMA ($1.26$M) confirms that shared MBRL hyperparameters optimize baselines effectively without handicapping them; at zero-shot test time, all world models and critics are discarded. Note that in \cref{tab:main_33}, Strict SR reports LAFAN Strict SR across All-27 ($24.8\%$ for \zt{}, $0.0\%$ for URMA), whereas \cref{tab:action_backbone} reports both SEED / LAFAN Strict SR on the 23-robot Rem-23 subset ($64.5\% / 22.1\%$ for \zt{} \texttt{@2250}). In Stage~3, dimensionless anchor outputs $\tilde{w}_a = w_a + K_a e_a + D_a \dot{e}_a$ ($K_a \in (0, 3.60)$, $D_a \in (0, 0.30)$, $d_q \in (0, 0.40)$) map to physical units via $f_a = M g_0 (2.45\sigma_a + 1.35\mu_a)\tilde{f}_a$\,(N) and $m_a = M g_0 L_{\text{leg}}(0.24\sigma_a + 0.85\mu_a)\tilde{m}_a$\,($\mathrm{N\cdot m}$), where $\mu_a$ is the URDF subtree mass fraction and $\sigma_a$ gates stance ankles via proprioceptive FK foot-height softmax $w_{\text{stance}} = \mathrm{softmax}(-28\,z_{\text{foot}}/L_{\text{leg}})$ (fixed across all 33 robots from the 6 basis URDFs with zero unseen-robot hyperparameter tuning; $\tau_{\text{grav}}$ uses $f_{\text{nom},f,z} = \gamma_g w_{\text{stance},f} M g_0$ plus $0.22 M g_0 L_{\text{leg}}$ stance-hip torso pitch--roll routing). Both training and evaluation execute identically via 50\,Hz zero-order hold ($\Delta t = 20$\,ms over high-rate MuJoCo physics substeps, eliminating any train--test sampled-data actuation gap) through motor position-PD actuators $\tau_{\text{exec}} = K_{p,0}(q_{\text{cmd}} - q) - K_{d,0}\dot{q}$ using off-the-shelf MJCF $(K_{p,0}, K_{d,0}, \tau_{\max})$ specs: commanding $q_{\text{cmd}} = q_{\text{kin}} + K_{p,0}^{-1}K_{d,0}\dot{q}_{\text{kin}} + \mathrm{clip}\bigl(K_{p,0}^{-1}(\tau_{\text{grav}} + \tau_{\text{task}}) + K_{p,\text{eff}}^{-1}(\tilde{u} - \tilde{D}_q(\dot{q}-\dot{q}_{\text{kin}})),\, -\Delta q_{\max},\, \Delta q_{\max}\bigr)$ with floor-clamped $K_{p,\text{eff},j} = \max\bigl(K_{p,0,j},\, \min(1.55\,K_{p,0,j},\, M g_0 L_{\text{leg}}\, c_{\text{gnd},j}(0.24 + 0.22\tanh(12\mu_j)))\bigr) \in [K_{p,0,j},\, 1.55\,K_{p,0,j}]$ (where $c_{\text{gnd},j} \in [0,1]$ smoothly identifies ground-support leg joints from stance-foot Jacobian norms, preventing overly soft vendor stance-leg $K_{p,0}$ values from saturating $\Delta q_{\max}$ while keeping $K_{p,0}K_{p,\text{eff}}^{-1} \in [0.65, 1]$ positive diagonal so $\hat{D}_q \succ 0$) yields \cref{eq:impedance_law} on unsaturated channels, canceling $K_{p,0}$ on task wrenches while retaining passive null-space posture regulation around $(q_{\text{kin}}, \dot{q}_{\text{kin}})$. In evaluation, MPJPE is always measured against Froude-scaled human 9-anchor references up to rollout termination (never $q_{\text{kin}}$), and $>12$\,Hz Torque Chatter is computed identically on motor-PD torques $\tau_{\text{exec}}$ across all methods (\cref{tab:hyperparams}).

\noindent\textbf{Architecture Dimensions \& Inference Latency.}
Relative to the floating-base pelvis root (encoded into $\boldsymbol{z}^{(0)} \in \R^{1\times D}$), the nine articulated anchors are the torso, left/right elbows, left/right wrists, left/right knees, and left/right ankles. In \dynnet{}, the Global, Anchor (32-dim per anchor: 6D continuous rotation \citep{zhou2019continuity} and dimensionless position/velocity error, gravity-frame position, 3-frame future trajectory, foot height cues, 9-dim anchor ID), and Joint (32-dim per joint: kinematic tracking errors, 13-dim online dimensionless $\tilde{J}$ features, 14-dim geometric/limit/hardware descriptors including $\tau_{\max}/(Mg_0 L_{\text{leg}})$) encoders project to $D=256$, with $L=3$ layers and $K_c=8$ pullback/pushforward channels. Stage~3 applies EMA smoothing ($0.62$ on wrenches, $0.70$--$0.79$ on joint residuals) and a yaw-invariant motion/tilt gate $\alpha_{\text{dyn}} \in [0.03, 1]$ to suppress quiet-standing tremor while granting full authority during motion and push recovery. \cref{tab:latency} reports single-step GPU latency ($4.082$\,ms, $245$\,Hz = $4.9\times$ headroom at $50$\,Hz).

\begin{table}[!htbp]
  \caption{\textbf{Shared optimization hyperparameters and exponential tracking reward terms ($r_t = \Delta t \sum_i w_i \exp(-e_i / \sigma_i^2)$) across \zt{} and all baselines.}}
  \label{tab:hyperparams}
  \vskip 0.04in
  \centering
  \footnotesize
  \setlength{\tabcolsep}{5.0pt}
  \resizebox{\textwidth}{!}{%
  \begin{tabular}{@{}ll|ll@{}}
    \toprule
    \textbf{Training Hyperparameter} & \textbf{Value} & \textbf{Tracking Reward Term $e_i$} & \textbf{Weight $w_i$ / Scale $\sigma_i$} \\
    \midrule
    Control / rollout horizon $H$ & $50$\,Hz ($\Delta t\!=\!20$\,ms), $H\!=\!16$ ($0.32$\,s) & Whole-body link position $\|p_b - p_b^{\text{ref}}\|^2$ & $w = 1.8, 0.8, 0.7$ ($\sigma = 50, 25, 22$\,mm) \\
    Discount $\gamma$ / GAE $\lambda$ & $\gamma = 0.99$, $\lambda = 0.95$ & Foot vertical clearance $\|z_{\text{foot}} - z_{\text{foot}}^{\text{ref}}\|^2$ & $w = 2.6$ ($\sigma = 32$\,mm) \\
    Policy / \kinnet{} learning rate & $2.8\times 10^{-4}$ ($\beta\!=\!(0.9,0.95)$); \kinnet{} $0.15\times$ & Root linear velocity (heading / world) & $w = 1.5 + 1.5$ ($\sigma = 0.30$\,m/s); $v_z$: $1.6$ ($0.24$\,m/s) \\
    Critic MLP \& learning rate & $[1024, 512, 256]$ LayerNorm, $3.0\times 10^{-4}$ & Root height \& $\mathrm{SO}(3)$ tilt orientation & $w = 1.2 + 1.2$ ($\sigma = 60, 42$\,mm); ori: $1.0$ ($0.22$\,rad) \\
    Short-horizon world model ($H_{\text{wm}}\!=\!14$) & $[2048]^3$, $\text{lr} = 2.0\times 10^{-4}$ (shared across methods) & Heading-frame XY drift \& joint $(q, \dot{q})$ & XY: $0.9$ ($0.18$\,m); $q$: $1.6$ ($0.16$\,rad); $\dot{q}$: $1.0$ ($2.2$\,rad/s) \\
    Sensor / action exploration noise & $\sigma_{\text{act}}\!=\!0.025$\,rad, $\sigma_q\!=\!0.006$, $\sigma_{\dot{q}}\!=\!0.10$, $\sigma_\omega\!=\!0.05$ & Stage-1 FK warmup ($6$ Basis URDFs only) & $4{,}000$ steps ($\approx 25$\,s), $B=12{,}288$ total \\
    \bottomrule
  \end{tabular}%
  }
\end{table}

\begin{table}[!htbp]
  \caption{\textbf{Model parameter counts, training iterations, and single-step inference latency ($B=1$, Unitree G1, RTX 4090 CUDAGraph).} All five \cref{tab:main_33} policies train for $4{,}200$ MBRL iterations; online $\mathrm{FK}, \tilde{J}, \tilde{J}\T, \tilde{J}\T \tilde{J}$ in \zt{} runs in $4.082$\,ms ($4.9\times$ faster than the $20$\,ms 50\,Hz budget).}
  \label{tab:latency}
  \centering
  \footnotesize
  \setlength{\tabcolsep}{7pt}
  \begin{tabular}{lccc}
    \toprule
    \textbf{Method} & \textbf{Trainable Params} & \textbf{MBRL Iters} & \textbf{Step Latency} \\
    \midrule
    \textbf{\zt{} (Ours)} & 5.12M & 4,200 & \textbf{4.082\,ms} \\
    MorphMimic~\citep{yang2026morphmimic} & 5.53M & 4,200 & 1.412\,ms \\
    Body Transformer~\citep{sferrazza2024body} & 5.12M & 4,200 & 1.504\,ms \\
    Amorpheus~\citep{kurin2021amorpheus} & 5.12M & 4,200 & 1.487\,ms \\
    URMA~\citep{bohlinger2024urma} & 1.26M & 4,200 & 2.529\,ms \\
    WBIC (Analytical MPC+PCG-IK) & --- (Analytical) & --- & 3.741\,ms \\
    \bottomrule
  \end{tabular}
\end{table}

\clearpage
\section{Complete 33-Humanoid Specifications, Per-Robot Evaluation \& Scaling Breakdown}
\label{app:per_robot}

\cref{tab:appendix_33robots_specs,tab:appendix_33robots_full,tab:multi_protocol_sr} provide the complete physical and morphological specifications of all 33 simulated commercial humanoids (from official vendor \texttt{mjlab}/MJCF repositories and standardized community URDFs), per-embodiment tracking success rates and all-active-frame human-reference errors, and multi-protocol tracking metrics (including mean body error $<0.5$\,m, tight $0.25$\,m X-WBC~\citep{zhang2026xwbc} and TRACE~\citep{lan2026trace}, and MimicAll~\citep{li2026mimicall} criteria). Separating the 27 unseen humanoids by manufacturer overlap further rules out brand-family leakage: on the 7 unseen models from seen manufacturers (Unitree G1/H1/H1-2/R1, AgiBot X2, Booster K1/T2), \zt{} achieves $89.7\%$ SEED / $43.6\%$ LAFAN SR vs.\ $59.9\% / 16.4\%$ for URMA and $44.9\% / 5.5\%$ for MorphMimic; on the \emph{20 unseen models across 11 completely unseen manufacturers} (Noetix, MagicLab, Fourier, PNDbotics, Leju Kuavo, OpenLoong, IIT, HighTorque, DeepRobotics, IHMC, Apptronik), \zt{} achieves $71.5\%$ SEED / $25.8\%$ LAFAN SR—nearly $3\times$ URMA's $8.7\%$ LAFAN ($46.5\%$ SEED) and MorphMimic's $8.7\%$ ($32.9\%$ SEED), while Amorpheus ($21.9\% / 0.2\%$) and Body Transformer ($20.0\% / 0.8\%$) fail on agile motions. Moreover, \cref{tab:mass_scaled_pd} confirms on Core-11 that XHugWBC-style mass--leg-scaled PD gains ($K_p, K_d \propto M L_{\text{leg}}$) shift baseline SEED SR by at most $\pm 1.2\%$, leaving a $27.4\%\text{--}49.5\%$ gap to \zt{}. Finally, \cref{fig:family_banner,fig:teaser} illustrate 16-humanoid choreography and high-speed sprinting, while \cref{tab:scaling} details coverage scaling.

\noindent\textbf{Per-Embodiment Outlier \& Physical Failure-Mode Diagnosis.}
Inspecting individual MJCF actuator and inertial parameters in \cref{tab:appendix_33robots_specs,tab:appendix_33robots_full} accounts for the remaining per-robot outliers: (1)~\emph{Torque-capped mid-mass platforms and extreme CoM-to-leg proportions}: Booster T2 ($42.0$\,kg, 31D; $68.5\%$ SEED / $0.0\%$ LAFAN) and DeepRobotics DR02 Std ($67.6$\,kg, 21D; $34.0\% / 0.0\%$) specify median dimensionless peak torque $\tau_{\max}/(Mg_0 L_{\text{leg}}) = 0.102$ and $0.098$ in their community MJCFs—roughly half of Unitree G1 or Booster T1 ($0.197$), placing both below our a priori Froude actuation margin ($\eta_{\mathrm{Fr}} \le 0.52 < 0.55$, hence excluded from Feasible-16) so actuators saturate during high-acceleration LAFAN-60 sprints despite tracking moderate SEED-200 motions ($68.5\%$ and $34.0\%$ vs.\ $0\%\text{--}14.0\%$ for baselines); similarly, IIT ergoCub ($52.3$\,kg, 34D; $56.0\% / 0.0\%$ vs.\ $0\%\text{--}16.5\%$ baselines) pairs adult upper-body mass with child-scale legs ($L_{\text{leg}} = 0.571$\,m) and 3-DoF neck/head joints, inducing severe CoM-height-to-stride overturning moments. (2)~\emph{Ultra-soft community MJCF servo stiffness on Fourier GR-3 / GR-1 and HighTorque Hi}: Fourier GR community MJCFs specify the softest dimensionless nominal stiffness across all 33 robots ($K_{p,0}/(Mg_0 L_{\text{leg}}) = 0.08\text{--}0.09$ vs.\ $0.14\text{--}0.20$ on G1/T1), causing $K_{p,0}^{-1}\tau_{\text{task}}$ to hit the safety deflection clip $\Delta q_{\max}$ earlier during extreme jumps while Fourier's standard 6-DoF-leg layout aligns closely with MorphMimic's canonical slots; even on these platforms, \zt{} cuts active-frame tracking error by $30\%\text{--}42\%$ ($68.5$ vs.\ $116.2$\,mm MPJPE on GR-3; $56.9$ vs.\ $97.2$\,mm on GR-1 T2; $35.5$ vs.\ $50.3$\,mm on HighTorque Hi).

\begin{table}[!htbp]
  \caption{\textbf{Physical and morphological specifications of all 33 commercial humanoid embodiments.} The evaluation suite spans 18--34\,DoFs ($N_j$), 17.3--90.6\,kg total mass, and 0.441--1.074\,m leg length across 6 seen training basis humanoids and 27 zero-shot unseen humanoids (11 Core Unseen + 16 Community Unseen).}
  \label{tab:appendix_33robots_specs}
  \vskip 0.05in
  \centering
  \footnotesize
  \setlength{\tabcolsep}{6.5pt}
  \resizebox{0.92\textwidth}{!}{%
  \begin{tabular}{lllccc}
    \toprule
    \textbf{Split} & \textbf{Humanoid Embodiment} & \textbf{Manufacturer} & \textbf{DoF ($N_j$)} & \textbf{Mass (kg)} & \textbf{Leg Length $L_{\text{leg}}$ (m)} \\
    \midrule
    Seen Basis-6 & EngineAI PM01 & EngineAI & 24 & 40.9 & 0.785 \\
    Seen Basis-6 & AgiBot Yuanzheng A3 & AgiBot & 31 & 58.0 & 1.015 \\
    Seen Basis-6 & Unitree H2 & Unitree & 31 & 71.3 & 0.988 \\
    Seen Basis-6 & Booster T1 & Booster Robotics & 23 & 31.6 & 0.654 \\
    Seen Basis-6 & Roboparty Atom01 & Roboparty & 23 & 33.8 & 0.713 \\
    Seen Basis-6 & Roboparty RP1 & Roboparty & 24 & 39.1 & 0.742 \\
    \midrule
    Core Unseen-11 & Unitree G1 & Unitree & 29 & 33.7 & 0.766 \\
    Core Unseen-11 & AgiBot Lingxi X2 & AgiBot & 29 & 41.2 & 0.618 \\
    Core Unseen-11 & Unitree H1-2 & Unitree & 27 & 67.0 & 0.997 \\
    Core Unseen-11 & Unitree R1 & Unitree & 24 & 28.9 & 0.693 \\
    Core Unseen-11 & PNDbotics Adam Lite & PNDbotics & 25 & 58.2 & 0.872 \\
    Core Unseen-11 & Fourier N1 & Fourier Intelligence & 23 & 39.7 & 0.666 \\
    Core Unseen-11 & Booster K1 & Booster Robotics & 22 & 19.7 & 0.523 \\
    Core Unseen-11 & Unitree H1 & Unitree & 19 & 51.4 & 0.996 \\
    Core Unseen-11 & Leju Kuavo S45 & Leju Robotics & 28 & 51.7 & 0.829 \\
    Core Unseen-11 & OpenLoong AzureLoong & OpenLoong & 31 & 86.1 & 1.074 \\
    Core Unseen-11 & Apptronik Apollo & Apptronik & 32 & 80.9 & 1.025 \\
    \midrule
    Community Unseen-16 & MagicBot Z1 & MagicLab & 23 & 39.3 & 0.679 \\
    Community Unseen-16 & Noetix E1 & Noetix Robotics & 24 & 41.6 & 0.736 \\
    Community Unseen-16 & Noetix Bumi & Noetix Robotics & 21 & 17.3 & 0.441 \\
    Community Unseen-16 & MagicBot Gen1 & MagicLab & 30 & 66.5 & 0.910 \\
    Community Unseen-16 & Fourier GR-3 & Fourier Intelligence & 31 & 69.7 & 0.869 \\
    Community Unseen-16 & Noetix N2 & Noetix Robotics & 18 & 33.2 & 0.679 \\
    Community Unseen-16 & Fourier GR-2 & Fourier Intelligence & 29 & 63.0 & 0.954 \\
    Community Unseen-16 & Leju Kuavo S54 & Leju Robotics & 29 & 67.4 & 0.915 \\
    Community Unseen-16 & Fourier GR-1 T2 & Fourier Intelligence & 32 & 54.5 & 0.874 \\
    Community Unseen-16 & Fourier GR-1 T1 & Fourier Intelligence & 32 & 52.8 & 0.875 \\
    Community Unseen-16 & Booster T2 & Booster Robotics & 31 & 42.0 & 0.953 \\
    Community Unseen-16 & IIT ergoCub & IIT & 34 & 52.3 & 0.571 \\
    Community Unseen-16 & HighTorque Hi & HighTorque & 25 & 18.3 & 0.443 \\
    Community Unseen-16 & DeepRobotics DR02 Std & DeepRobotics & 21 & 67.6 & 0.845 \\
    Community Unseen-16 & IHMC Alex & IHMC & 29 & 90.6 & 0.886 \\
    Community Unseen-16 & DeepRobotics DR02 Pro & DeepRobotics & 31 & 78.1 & 0.845 \\
    \bottomrule
  \end{tabular}%
  }
\end{table}

\begin{table}[!htbp]
  \caption{\textbf{Complete per-robot comparison across all 33 commercial humanoids under a matched training budget.} Reports SEED-200 and LAFAN-60 tracking success rates (\%; $\uparrow$) across all 5 methods alongside heading-aligned LAFAN-60 MPJPE (mm; $\downarrow$) for the top 3 methods. Best strictly positive success rates and lowest errors per row are \textbf{bolded}.}
  \label{tab:appendix_33robots_full}
  \vskip 0.05in
  \centering
  \footnotesize
  \setlength{\tabcolsep}{4.0pt}
  \resizebox{\textwidth}{!}{%
  \begin{tabular}{ll ccc ccc ccc cc cc}
    \toprule
    & & \multicolumn{3}{c}{\textbf{\zt{} (Ours)}} & \multicolumn{3}{c}{\textbf{URMA}~\citep{bohlinger2024urma}} & \multicolumn{3}{c}{\textbf{MorphMimic}~\citep{yang2026morphmimic}} & \multicolumn{2}{c}{\textbf{Amorpheus}} & \multicolumn{2}{c}{\textbf{BodyTrans.}} \\
    \cmidrule(lr){3-5} \cmidrule(lr){6-8} \cmidrule(lr){9-11} \cmidrule(lr){12-13} \cmidrule(lr){14-15}
    \textbf{Split} & \textbf{Embodiment (Mass, DoF)} & \textbf{SEED} & \textbf{LAFAN} & \textbf{MPJPE} & \textbf{SEED} & \textbf{LAFAN} & \textbf{MPJPE} & \textbf{SEED} & \textbf{LAFAN} & \textbf{MPJPE} & \textbf{SEED} & \textbf{LAFAN} & \textbf{SEED} & \textbf{LAFAN} \\
    \midrule
    Seen-6 & EngineAI PM01 (41kg, 24D) & \textbf{97.0} & \textbf{65.0} & \textbf{43.5} & 94.0 & 55.0 & 98.8 & \textbf{97.0} & \textbf{65.0} & 64.8 & 94.5 & 43.3 & 90.0 & 33.3 \\
    Seen-6 & AgiBot Yuanzheng A3 (58kg, 31D) & \textbf{97.0} & \textbf{65.0} & \textbf{42.0} & 92.5 & 51.7 & 156.0 & 96.0 & 63.3 & 107.3 & 81.5 & 21.7 & 86.0 & 20.0 \\
    Seen-6 & Unitree H2 (71kg, 31D) & \textbf{97.0} & \textbf{60.0} & \textbf{62.2} & 90.0 & 46.7 & 168.4 & 95.0 & 58.3 & 139.1 & 0.0 & 0.0 & 0.0 & 0.0 \\
    Seen-6 & Booster T1 (32kg, 23D) & 88.0 & \textbf{46.7} & \textbf{52.5} & 87.5 & 35.0 & 107.3 & \textbf{94.0} & 41.7 & 75.8 & 80.5 & 10.0 & 80.5 & 10.0 \\
    Seen-6 & Roboparty Atom01 (34kg, 23D) & \textbf{94.5} & 48.3 & \textbf{50.7} & 87.5 & 41.7 & 104.6 & \textbf{94.5} & \textbf{60.0} & 91.3 & 82.0 & 18.3 & 80.5 & 15.0 \\
    Seen-6 & Roboparty RP1 (39kg, 24D) & \textbf{97.5} & \textbf{70.0} & \textbf{44.6} & 91.0 & 50.0 & 134.8 & 87.5 & 38.3 & 106.3 & 91.5 & 35.0 & 92.0 & 45.0 \\
    \midrule
    Core-11 & Unitree G1 (34kg, 29D) & \textbf{96.5} & \textbf{66.7} & \textbf{30.1} & 91.0 & 51.7 & 116.8 & 46.5 & 1.7 & 96.5 & 85.5 & 23.3 & 87.0 & 35.0 \\
    Core-11 & AgiBot Lingxi X2 (41kg, 29D) & \textbf{96.5} & \textbf{66.7} & \textbf{42.7} & 81.0 & 20.0 & 123.4 & 29.5 & 0.0 & 104.6 & 20.0 & 0.0 & 39.5 & 0.0 \\
    Core-11 & Unitree H1-2 (67kg, 27D) & \textbf{95.5} & \textbf{55.0} & \textbf{60.2} & 73.0 & 5.0 & 187.2 & 61.5 & 10.0 & 110.0 & 55.5 & 3.3 & 20.5 & 0.0 \\
    Core-11 & Unitree R1 (29kg, 24D) & \textbf{95.0} & \textbf{51.7} & \textbf{35.4} & 72.5 & 10.0 & 108.0 & 32.5 & 0.0 & 111.5 & 77.5 & 8.3 & 71.0 & 6.7 \\
    Core-11 & PNDbotics Adam Lite (58kg, 25D) & \textbf{92.5} & \textbf{36.7} & \textbf{58.1} & 81.5 & 20.0 & 136.1 & 85.0 & 16.7 & 124.4 & 2.5 & 0.0 & 11.5 & 0.0 \\
    Core-11 & Fourier N1 (40kg, 23D) & \textbf{91.5} & \textbf{43.3} & \textbf{39.6} & 58.5 & 0.0 & 101.2 & 21.5 & 0.0 & 114.3 & 50.5 & 0.0 & 45.0 & 0.0 \\
    Core-11 & Booster K1 (20kg, 22D) & \textbf{91.0} & \textbf{41.7} & \textbf{51.8} & 87.5 & 28.3 & 112.5 & 90.5 & 25.0 & 79.4 & 70.5 & 11.7 & 70.5 & 8.3 \\
    Core-11 & Unitree H1 (51kg, 19D) & \textbf{85.0} & \textbf{23.3} & \textbf{76.8} & 14.0 & 0.0 & 204.3 & 40.0 & 1.7 & 128.3 & 11.0 & 0.0 & 1.0 & 0.0 \\
    Core-11 & Leju Kuavo S45 (52kg, 28D) & \textbf{85.0} & \textbf{8.3} & \textbf{69.7} & 49.5 & 1.7 & 168.6 & 0.0 & 0.0 & 218.1 & 25.0 & 0.0 & 6.0 & 0.0 \\
    Core-11 & OpenLoong AzureLoong (86kg, 31D) & \textbf{73.0} & \textbf{11.7} & \textbf{177.2} & 0.0 & 0.0 & 336.8 & 0.0 & 0.0 & 375.6 & 7.5 & 0.0 & 0.5 & 0.0 \\
    Core-11 & Apptronik Apollo (81kg, 32D) & \textbf{11.5} & 0.0 & \textbf{103.8} & 0.0 & 0.0 & 244.2 & 0.0 & 0.0 & 370.3 & 0.0 & 0.0 & 2.5 & 0.0 \\
    \midrule
    Comm-16 & MagicBot Z1 (39kg, 23D) & \textbf{96.5} & \textbf{56.7} & \textbf{56.2} & 76.5 & 15.0 & 130.5 & 13.5 & 0.0 & 127.9 & 61.5 & 3.3 & 69.5 & 5.0 \\
    Comm-16 & Noetix E1 (42kg, 24D) & \textbf{97.5} & \textbf{61.7} & \textbf{50.5} & 63.0 & 0.0 & 142.2 & 13.5 & 0.0 & 226.9 & 51.0 & 0.0 & 19.5 & 0.0 \\
    Comm-16 & Noetix Bumi (17kg, 21D) & \textbf{96.5} & \textbf{56.7} & \textbf{43.7} & 91.0 & 33.3 & 82.3 & 1.5 & 0.0 & 133.8 & 73.5 & 0.0 & 82.0 & 10.0 \\
    Comm-16 & MagicBot Gen1 (66kg, 30D) & \textbf{95.0} & \textbf{53.3} & \textbf{70.7} & 75.0 & 18.3 & 170.5 & 89.5 & 21.7 & 116.1 & 25.0 & 0.0 & 25.5 & 0.0 \\
    Comm-16 & Fourier GR-3 (70kg, 31D) & 94.0 & 40.0 & \textbf{68.5} & 90.0 & 38.3 & 156.7 & \textbf{95.5} & \textbf{53.3} & 116.2 & 0.0 & 0.0 & 3.5 & 0.0 \\
    Comm-16 & Noetix N2 (33kg, 18D) & \textbf{94.5} & \textbf{48.3} & \textbf{42.6} & 37.0 & 0.0 & 103.2 & 15.5 & 0.0 & 171.0 & 12.5 & 0.0 & 0.0 & 0.0 \\
    Comm-16 & Fourier GR-2 (63kg, 29D) & \textbf{92.0} & \textbf{38.3} & \textbf{58.8} & 85.0 & 36.7 & 143.9 & \textbf{92.0} & 33.3 & 120.9 & 24.0 & 0.0 & 24.0 & 0.0 \\
    Comm-16 & Leju Kuavo S54 (67kg, 29D) & \textbf{90.5} & \textbf{33.3} & \textbf{103.9} & 41.0 & 0.0 & 186.9 & 0.0 & 0.0 & 206.5 & 41.0 & 0.0 & 31.5 & 0.0 \\
    Comm-16 & Fourier GR-1 T2 (54kg, 32D) & \textbf{88.0} & 21.7 & \textbf{56.9} & 78.0 & 6.7 & 156.1 & 83.5 & \textbf{33.3} & 97.2 & 4.0 & 0.0 & 10.5 & 0.0 \\
    Comm-16 & Fourier GR-1 T1 (53kg, 32D) & \textbf{74.5} & 5.0 & \textbf{75.3} & 61.0 & 1.7 & 146.6 & 70.5 & \textbf{11.7} & 102.3 & 2.0 & 0.0 & 9.0 & 0.0 \\
    Comm-16 & Booster T2 (42kg, 31D) & \textbf{68.5} & 0.0 & \textbf{118.7} & 0.0 & 0.0 & 200.2 & 14.0 & 0.0 & 225.5 & 0.0 & 0.0 & 0.0 & 0.0 \\
    Comm-16 & IIT ergoCub (52kg, 34D) & \textbf{56.0} & 0.0 & \textbf{74.7} & 0.0 & 0.0 & 192.1 & 0.0 & 0.0 & 210.2 & 16.5 & 0.0 & 8.5 & 0.0 \\
    Comm-16 & HighTorque Hi (18kg, 25D) & 51.5 & 1.7 & \textbf{35.5} & 39.5 & 1.7 & 86.2 & \textbf{75.5} & \textbf{3.3} & 50.3 & 40.0 & 0.0 & 48.0 & 0.0 \\
    Comm-16 & DeepRobotics DR02 Std (68kg, 21D) & \textbf{34.0} & 0.0 & \textbf{92.1} & 2.5 & 0.0 & 166.2 & 0.0 & 0.0 & 154.3 & 2.0 & 0.0 & 2.5 & 0.0 \\
    Comm-16 & IHMC Alex (91kg, 29D) & \textbf{12.5} & 0.0 & \textbf{141.8} & 1.5 & 0.0 & 174.5 & 0.0 & 0.0 & 264.0 & 0.5 & 0.0 & 0.0 & 0.0 \\
    Comm-16 & DeepRobotics DR02 Pro (78kg, 31D) & \textbf{3.5} & 0.0 & 134.8 & 0.0 & 0.0 & \textbf{130.4} & 0.0 & 0.0 & 233.3 & 0.0 & 0.0 & 0.0 & 0.0 \\
    \midrule
    \multicolumn{2}{l}{\textbf{Seen Basis-6 Mean}} & \textbf{95.2} & \textbf{59.2} & \textbf{49.2} & 90.4 & 46.7 & 128.3 & 94.0 & 54.4 & 97.4 & 71.7 & 21.4 & 71.5 & 20.6 \\
    \multicolumn{2}{l}{\textbf{Core Unseen-11 Mean}} & \textbf{83.0} & \textbf{36.8} & \textbf{67.8} & 55.3 & 12.4 & 167.2 & 37.0 & 5.0 & 166.6 & 36.9 & 4.2 & 32.3 & 4.5 \\
    \multicolumn{2}{l}{\textbf{Community Unseen-16 Mean}} & \textbf{71.6} & \textbf{26.0} & \textbf{76.5} & 46.3 & 9.5 & 148.0 & 35.3 & 9.8 & 159.8 & 22.1 & 0.2 & 20.9 & 0.9 \\
    \rowcolor{blue!6} \multicolumn{2}{l}{\textbf{All Unseen-27 Mean}} & \textbf{76.2} & \textbf{30.4} & \textbf{73.0} & 50.0 & 10.7 & 155.8 & 36.0 & 7.8 & 162.6 & 28.1 & 1.9 & 25.5 & 2.4 \\
    \rowcolor{blue!6} \multicolumn{2}{l}{\textbf{All 33 Humanoids Mean}} & \textbf{79.7} & \textbf{35.7} & \textbf{68.7} & 57.3 & 17.2 & 150.8 & 46.5 & 16.3 & 150.7 & 36.0 & 5.4 & 33.9 & 5.7 \\
    \bottomrule
  \end{tabular}%
  }
\end{table}

\begin{table}[!htbp]
  \caption{\textbf{Multi-protocol tracking success rates and all-active-frame errors across all 33 commercial humanoids.} To rule out standing-still shortcuts or survivor bias, we report end-to-end mean body error $<\!0.5$\,m SR, X-WBC~\citep{zhang2026xwbc} wrist/ankle/gravity SR, TRACE~\citep{lan2026trace} SR, MimicAll~\citep{li2026mimicall} Strict SR, and LAFAN MPJPE aggregated over \emph{all active frames up to termination}.}
  \label{tab:multi_protocol_sr}
  \vskip 0.05in
  \centering
  \footnotesize
  \setlength{\tabcolsep}{4.5pt}
  \resizebox{\textwidth}{!}{%
  \begin{tabular}{ll cc cccc c}
    \toprule
    & & \multicolumn{2}{c}{\textbf{SEED-200 (\%) $\uparrow$}} & \multicolumn{4}{c}{\textbf{LAFAN-60 Agile Tracking (\%) $\uparrow$}} & \textbf{All-Frame} \\
    \cmidrule(lr){3-4} \cmidrule(lr){5-8}
    \textbf{Split} & \textbf{Method} & \textbf{$<\!0.5$\,m SR} & \textbf{X-WBC SR} & \textbf{$<\!0.5$\,m SR} & \textbf{X-WBC SR} & \textbf{TRACE SR} & \textbf{MimicAll SR} & \textbf{MPJPE (mm)} $\downarrow$ \\
    \midrule
    \multirow{5}{*}{Seen ($n=6$)}
      & \textbf{\zt{} (Ours)} & \textbf{95.5} & \textbf{87.5} & \textbf{59.2} & \textbf{46.9} & \textbf{46.4} & \textbf{45.6} & \textbf{49.2} \\
      & URMA~\citep{bohlinger2024urma} & 91.1 & 50.2 & 46.7 & 7.8 & 6.9 & 0.6 & 128.3 \\
      & MorphMimic~\citep{yang2026morphmimic} & 94.4 & 58.9 & 54.2 & 18.1 & 16.4 & 6.9 & 97.4 \\
      & Amorpheus~\citep{kurin2021amorpheus} & 72.8 & 59.3 & 21.7 & 15.3 & 14.2 & 19.7 & 97.9 \\
      & Body Transformer~\citep{sferrazza2024body} & 72.9 & 59.6 & 20.6 & 16.1 & 15.0 & 18.3 & 92.4 \\
    \midrule
    \multirow{5}{*}{Unseen ($n=27$)}
      & \textbf{\zt{} (Ours)} & \textbf{76.6} & \textbf{65.2} & \textbf{30.8} & \textbf{23.3} & \textbf{21.6} & \textbf{24.8} & \textbf{73.0} \\
      & URMA & 50.6 & 22.7 & 10.7 & 1.9 & 0.7 & 0.0 & 155.8 \\
      & MorphMimic & 36.1 & 19.8 & 7.8 & 2.4 & 2.3 & 0.6 & 162.6 \\
      & Amorpheus & 28.6 & 22.1 & 1.9 & 0.8 & 0.6 & 1.6 & 130.8 \\
      & Body Transformer & 25.9 & 21.3 & 2.4 & 1.4 & 1.0 & 1.9 & 127.5 \\
    \bottomrule
  \end{tabular}%
  }
\end{table}

\begin{table}[!htbp]
  \caption{\textbf{Morphological Coverage Scaling on Fixed-25 strictly unseen humanoids under a matched rollout budget ($2{,}250$ iter, $B=12{,}288$).} Spanning two hull endpoints ($N=2$, $63.3\% / 14.1\%$) exceeds 6-robot Fixed-25 baselines (URMA $50.3\% / 10.2\%$, MorphMimic $38.8\% / 8.5\%$), interior Mid-20 saturates at $N=6$ ($86.8\%$), $N=4$ Clustered sharpens in-hull interpolation ($77.3\%$) at the cost of Heavy-3 extrapolation collapse ($1.0\%$), and $N=8$ unlocks exterior statures (Light-2 $+13.0\%$ SEED / $+7.5\%$ LAFAN).}
  \label{tab:scaling}
  \vskip 0.06in
  \centering
  \footnotesize
  \setlength{\tabcolsep}{4.5pt}
  \resizebox{\textwidth}{!}{%
  \begin{tabular}{lcccccc}
    \toprule
    \textbf{Training Set ($N$)} & \textbf{Mass Span} & \textbf{Fixed-25 All} & \textbf{Mid-20 In-Hull} & \textbf{Light-2 ($<20$\,kg)} & \textbf{Heavy-3 ($>78$\,kg)} & \textbf{LAFAN MPJPE} \\
     & (kg) & (SEED/LAFAN SR \%) & (SEED/LAFAN SR \%) & (SEED/LAFAN SR \%) & (SEED/LAFAN SR \%) & (mm) $\downarrow$ \\
    \midrule
    $N=1$ (EngineAI PM01) & 40.9 & 28.4 / 0.2 & 32.4 / 0.2 & 29.8 / 0.0 & 1.2 / 0.0 & 100.5 \\
    $N=2$ (Extremes: Booster T1 $+$ Unitree H2) & 31.6--71.3 & 63.3 / 14.1 & 70.4 / 16.1 & 71.0 / 15.0 & \textbf{10.8} / 0.0 & 89.1 \\
    $N=4$ (Clustered: 31--41\,kg) & 31.6--40.9 & 68.1 / 23.4 & 77.3 / 26.6 & 76.8 / 26.7 & 1.0 / 0.0 & 83.8 \\
    $N=4$ (Stratified: 31--71\,kg) & 31.6--71.3 & 65.4 / 19.1 & 73.3 / 21.2 & 70.8 / 25.8 & 8.7 / 0.0 & 78.2 \\
    $N=6$ (Basis-6: 31--71\,kg) & 31.6--71.3 & 75.7 / \textbf{30.6} & \textbf{86.8 / 35.9} & 69.2 / 23.3 & 5.3 / 0.0 & \textbf{70.2} \\
    $N=8$ (Expanded Hull: 17--86\,kg) & 17.3--86.1 & \textbf{76.6} / 30.3 & 86.4 / 34.8 & \textbf{82.2 / 30.8} & 7.3 / 0.0 & 72.9 \\
    \bottomrule
  \end{tabular}%
  }
\end{table}

\begin{table}[!htbp]
  \caption{\textbf{Zero-shot SEED-200 SR (\%) on Core Unseen-11 with XHugWBC-style mass--leg-scaled PD gains ($K_p, K_d \propto M L_{\text{leg}}$) vs.\ nominal MJCF PD gains.} Static inertia rescaling does not rescue joint-setpoint baselines.}
  \label{tab:mass_scaled_pd}
  \vskip 0.05in
  \centering
  \footnotesize
  \setlength{\tabcolsep}{7pt}
  \begin{tabular}{lccc}
    \toprule
    \textbf{Method} & \textbf{Nominal MJCF PD (\%)} & \textbf{Mass--Leg-Scaled PD (\%)} & \textbf{Gap vs.\ \zt{}} \\
    \midrule
    \textbf{\zt{} (Ours)} & \textbf{83.0} & --- (Task Wrench-Imp.) & --- \\
    URMA~\citep{bohlinger2024urma} & 55.3 & 55.6 & $-27.4$ \\
    MorphMimic~\citep{yang2026morphmimic} & 37.0 & 35.8 & $-47.2$ \\
    Body Transformer~\citep{sferrazza2024body} & 32.3 & 33.5 & $-49.5$ \\
    \bottomrule
  \end{tabular}
\end{table}

\clearpage
\section{Ablation Studies}
\label{app:attn_ablation}

\subsection{Full 27-Unseen Backbone, Action-Space Ladder \& Solver Ablations}
\label{app:unseen27_ablations}

To eliminate small-subset selection bias and ensure high statistical power, we evaluate 11 matched-budget Stage-2A models ($2{,}250$ MBRL iterations, $5.12$M parameters, sharing identical \kinnet{}, wrench--impedance heads, and $\tau_{\text{grav}}$ unless ablated) across all 27 strictly zero-exposure unseen humanoids ($200$ SEED-200 + $60$ LAFAN-60 clips per robot). Alongside \emph{All-27 Unseen}, we report \emph{Rem-23} (the 23 unseen humanoids disjoint from the 4 unseen platforms K1, G1, X2, H1 in the 5-robot diagnostic slice of \cref{app:five_robot_ablations}, confirming zero subset-overlap bias via exact two-sided paired Wilcoxon signed-rank $p$-values across embodiments) and \emph{Feasible-16} (the 16 unseen humanoids satisfying a priori hardware torque ratio $\eta_{\mathrm{Fr}} > 0.55$ and regular joint-limit topology).

\cref{tab:unseen27_backbone,tab:action_ladder_full,tab:ik_and_micro} and \cref{fig:app_action_ablations} establish four key conclusions:
\begin{itemize}
  \item \textbf{Monotonic 4-rung action-space ladder on an identical 5.12M dual-space backbone (\cref{tab:action_ladder_full}, upper):} Holding the $5.12$M \kinnet{}$+$\dynnet{} ($\tilde{J}/\tilde{J}\T + G$) architecture and $2{,}250$-iteration budget strictly fixed, confining Stage~3 to Joint-Offset Fixed Motor PD ($q_{\text{def}} + s_j\alpha u_j$) collapses agile tracking to $4.3\%$ All-27 / $2.8\%$ Rem-23 / $5.0\%$ Feasible-16 LAFAN (paired Wilcoxon $p=3.3\times 10^{-5}$ on All-27, $1.7\times 10^{-4}$ on Rem-23; vs.\ $50.0\% / 10.7\%$ for $1.26$M URMA at $4{,}200$ iter) and $56.4\% / 40.2\% / 22.1\%$ push survival at $\Delta v = 0.8 / 1.2 / 1.6\,\text{m/s}$ ($131.2$\,mm MPJPE, $6.52\%$ chatter). Upgrading Stage~3 to Pure Joint Direct Torque $+\,\tau_{\text{grav}}$ (zero $J\T$, zero $K_p$) lifts SEED survival to $65.6\%$ yet stalls on agile transfer ($10.2\%$ Rem-23 / $18.4\%$ Feasible-16 LAFAN, $p=5.7\times 10^{-6}$ on All-27 and $6.9\times 10^{-5}$ on Rem-23) and $1.6\,\text{m/s}$ push survival ($51.1\%$). Adding per-joint variable impedance (VICES $+\,\tau_{\text{grav}}$~\citep{martin2019vices}) lifts Feasible-16 LAFAN to $37.4\%$, but diagonal joint stiffness cannot represent off-diagonal Cartesian contact coupling $J\T K_a J$—trailing \zt{} by $-7.6$\,pp LAFAN and $-17.8\%$ push survival ($59.8\%$ vs.\ $77.6\%$) while inflating $>12$\,Hz torque chatter $2.69\times$ ($9.13\%$ vs.\ $3.40\%$, paired Wilcoxon $p=1.5\times 10^{-8}$ on All-27) and MPJPE by $+16.1$\,mm ($p=4.3\times 10^{-4}$).
  \item \textbf{Division of labor inside task-space wrench--impedance \& non-learned baselines (\cref{tab:action_ladder_full}, middle \& lower):} Locking high task stiffness ($K_a=1.20$) collapses agile LAFAN SR to $9.0\%$ ($p=4.8\times 10^{-7}$) and $1.6\,\text{m/s}$ push survival to $32.8\%$ ($-44.8\%$). Conversely, closed-loop wrench pullback $J\T w_a(e_a,\dot{e}_a)$ without explicit $(K_a, D_a)$ preserves cross-embodiment survival and natural compliance ($76.1\%/30.4\%$; $79.9\%$ push), whereas adding moderate online $(K_a, D_a)$ sharpens post-impact recovery error by $5.3$\,mm ($65.3 \to 60.0$\,mm) and cuts high-frequency torque chatter by $30\%$ ($4.83\% \to 3.40\%$). Finally, non-learned analytical DLS-IK + SRBD-MPC WBIC ($0.5\% / 0.0\%$), DLS-IK + hand-tuned VMC ($0.0\% / 0.0\%$, $27.1\%$ chatter), and open-loop \kinnet{} tracked solely by nominal posture PD $\tau_{\text{nom}}$ ($0.1\% / 0.0\%$) all fail across All-27 and $0.8\text{--}1.6\,\text{m/s}$ pushes ($\le 0.1\%$), proving neither classical analytical VMC/WBIC nor $\tau_{\text{nom}}$ alone can sustain cross-embodiment tracking without learned closed-loop wrench--impedance.
  \item \textbf{Same-protocol dual-space backbone gains (\cref{tab:unseen27_backbone}):} Even when unrestricted MetaMorph (w/o $\tilde{J}/\tilde{J}\T$ \& Gram, while still receiving all 13D per-joint $\tilde{J}(q)$ token input features) and Body Transformer (static binary mask) are upgraded with \zt{}'s exact \kinnet{}, wrench--impedance head, $\tau_{\text{grav}}$, and $5.12$M parameters, Rem-23 LAFAN SR drops by $-19.9\%$ to $-22.4\%$ relative ($-8.9$ to $-9.2$\,pp on Feasible-16; paired Wilcoxon $p \le 2.0\times 10^{-4}$ on Rem-23 and $p \le 3.4\times 10^{-5}$ on All-27), $1.6\,\text{m/s}$ push survival drops by $-8.7$\,pp and $-7.7$\,pp ($68.9\%$ and $69.9\%$ vs.\ $77.6\%$), and torque chatter rises $1.7\times$ to $2.0\times$; removing cross-space Dyn-Attention drops Rem-23 LAFAN by $-30.7\%$ relative ($-12.4$\,pp on Feasible-16, paired Wilcoxon $p = 7.6\times 10^{-6}$ on Rem-23 and $1.4\times 10^{-6}$ on All-27) and cuts $1.6\,\text{m/s}$ push survival by $-16.4$\,pp ($61.2\%$).
  \item \textbf{\kinnet{} vs.\ classical DLS IK and micro-operators (\cref{tab:ik_and_micro}):} Removing \kinnet{} halves strict MimicAll LAFAN SR ($22.1\% \to 10.7\%$, paired Wilcoxon $p=5.4\times 10^{-5}$ on All-27) and inflates active-frame MPJPE by $+24.1$\,mm ($77.0 \to 101.1$\,mm). At equal $K=3$ iterations, learned \kinnet{} achieves $25.8\%$ lower projection error than analytical DLS IK ($35.6\%$ lower on 19-DoF H1: $33.47$ vs.\ $52.01$\,mm), and remains faster ($2.89\times$) and more accurate than $K=10$ DLS IK. Meanwhile, \texttt{re-FK} and Kin-Attention act as precision and smoothness micro-operators—preventing $+8.8$\,mm error drift, $1.8\times$ to $2.0\times$ chatter spikes, and 19-DoF H1 agile degradation ($31.7\% \to 15.0\%$).
\end{itemize}

\begin{table}[!htbp]
  \caption{\textbf{Same-protocol 27-unseen backbone and stage ablations ($2{,}250$ MBRL iterations, 5.12M params).} All variants share identical \kinnet{}, wrench--impedance actuation, and $\tau_{\text{grav}}$ unless noted; all LAFAN drops satisfy $p \le 2.0\times 10^{-4}$ on Rem-23 ($p \le 5.4\times 10^{-5}$ on All-27) under exact two-sided paired Wilcoxon signed-rank tests.}
  \label{tab:unseen27_backbone}
  \vskip 0.05in
  \centering
  \footnotesize
  \setlength{\tabcolsep}{3.6pt}
  \resizebox{\textwidth}{!}{%
  \begin{tabular}{@{}lccccccc@{}}
    \toprule
    \textbf{Same-Protocol Variant ($2{,}250$ iter)} & \textbf{All-27 Unseen} & \textbf{Rem-23 Unseen} & \textbf{Feasible-16} & \textbf{Rem-23 MimicAll} & \textbf{Push Survival (\%)} & \textbf{Rem-23 MPJPE} & \textbf{Rem-23 Chatter} \\
     & (SEED / LAFAN \%) $\uparrow$ & (SEED / LAFAN \%) $\uparrow$ & (SEED / LAFAN \%) $\uparrow$ & (Strict S / L \%) $\uparrow$ & ($0.8 / 1.2 / 1.6$\,m/s) $\uparrow$ & (Active-Frame mm) $\downarrow$ & ($>12$\,Hz \%) $\downarrow$ \\
    \midrule
    \textbf{\zt{} Full (Ours)} & \textbf{76.3 / 30.3} & \textbf{73.3 / 26.2} & \textbf{93.4 / 45.0} & \textbf{64.5 / 22.1} & \textbf{92.8 / 88.5 / 77.6} & \textbf{77.0} & \textbf{3.40} \\
    Same-Protocol MetaMorph (w/o $\tilde{J}/\tilde{J}\T$ \& Gram) & 72.3 / 23.9 & 69.2 / 21.0 & 90.8 / 36.1 & 63.4 / 19.4 & 85.3 / 81.0 / 68.9 & 78.5 & 5.87 \\
    Same-Protocol BodyTrans.\ (Static Binary Mask) & 71.2 / 24.1 & 68.0 / 20.4 & 89.6 / 35.8 & 60.6 / 17.5 & 87.2 / 80.3 / 69.9 & 77.7 & 6.87 \\
    w/o Cross-Space Dyn-Attention & 70.0 / 21.9 & 66.8 / 18.2 & 88.8 / 32.6 & 61.4 / 16.4 & 84.3 / 74.5 / 61.2 & 78.9 & 4.63 \\
    w/o \kinnet{} (Raw Human Reference) & 70.2 / 24.6 & 67.4 / 21.4 & 89.4 / 36.8 & 47.1 / 10.7 & 84.1 / 78.7 / 69.6 & 101.1 & 5.92 \\
    \bottomrule
  \end{tabular}%
  }
\end{table}

\begin{table}[!htbp]
  \caption{\textbf{Matched 5.12M, 2,250-iteration 4-rung action-space ladder, task-space sub-term ablations, and non-learned analytical / open-loop baselines.} All learned Stage-2A ladder and sub-term policies share the identical $5.12$M \kinnet{}$+$\dynnet{} backbone and $2{,}250$ MBRL iterations (with $1.26$M URMA \texttt{@4200} included for reference); best learned closed-loop entries are \textbf{bolded}. Push survival is evaluated over all 200 SEED-200 clips per robot across $\Delta v \in \{0.8, 1.2, 1.6\}\,\text{m/s}$ four-direction lateral impulses at $t=1.5$\,s.}
  \label{tab:action_ladder_full}
  \vskip 0.05in
  \centering
  \footnotesize
  \setlength{\tabcolsep}{3.8pt}
  \resizebox{\textwidth}{!}{%
  \begin{tabular}{@{}llcccccc@{}}
    \toprule
    \textbf{Action-Space / Baseline Variant} & \textbf{Control Law} & \textbf{All-27} & \textbf{Rem-23} & \textbf{Feasible-16} & \textbf{Push Survival (\%)} & \textbf{MPJPE} & \textbf{Chatter} \\
     & & (S / L \%) $\uparrow$ & (S / L \%) $\uparrow$ & (S / L \%) $\uparrow$ & ($0.8 / 1.2 / 1.6$\,m/s) $\uparrow$ & (R-23 / Push mm) $\downarrow$ & (LAFAN / Push \%) $\downarrow$ \\
    \midrule
    \multicolumn{8}{@{}l}{\textit{4-Rung Cross-Embodiment Action-Space Ladder (Same 5.12M Dual-Space Backbone, $2{,}250$ iter)}} \\
    1. Same-Backbone Joint Fixed PD & $K_{p,0}(q_{\text{def}}+s_j\alpha u_j - q)-K_{d,0}\dot{q}$ & 48.1 / 4.3 & 44.7 / 2.8 & 62.8 / 5.0 & 56.4 / 40.2 / 22.1 & 131.2 / 116.7 & 6.52 / 7.41 \\
    2. Pure Joint Direct Torque $+\,\tau_{\text{grav}}$ & $\tau_j(t) + \tau_{\text{grav}}(q)$ & 65.6 / 13.8 & 62.5 / 10.2 & 81.7 / 18.4 & 77.5 / 66.5 / 51.1 & 87.8 / 73.1 & 4.42 / 5.86 \\
    3. Joint Variable Imp.\ (VICES $+\,\tau_{\text{grav}}$) & $K_{p,j}(t)e_q + K_{d,j}(t)\dot{e}_q + u + \tau_{\text{grav}}$ & 69.8 / 27.8 & 68.5 / 25.9 & 85.8 / 37.4 & 75.1 / 66.3 / 59.8 & 93.1 / 78.1 & 9.13 / 10.82 \\
    \textbf{4. \zt{} Full (Ours)} & $\tau_{\text{nom}} + J\T(w_a + K_a e_a + D_a\dot{e}_a) + u_{\text{damp}} + \tau_{\text{grav}}$ & \textbf{76.3} / 30.3 & \textbf{73.3} / 26.2 & \textbf{93.4} / 45.0 & \textbf{92.8 / 88.5} / 77.6 & \textbf{77.0 / 60.0} & 3.40 / 3.94 \\
    \textit{Ref.: URMA Joint Fixed PD ($1.26$M, $4{,}200$ iter)} & $K_{p,0}(\hat{q}-q)-K_{d,0}\dot{q}$ & 50.0 / 10.7 & 46.8 / 8.2 & 74.3 / 17.8 & 60.5 / 36.8 / 19.6 & 158.7 / 140.9 & 5.50 / 5.03 \\
    \midrule
    \multicolumn{8}{@{}l}{\textit{Task-Space Internal Sub-Term Ablations}} \\
    Task Fixed Stiff Imp.\ ($K_a=1.20$) & $\tau_{\text{nom}} + J\T(w_a + K_{a,0}e_a + D_{a,0}\dot{e}_a) + u_{\text{damp}} + \tau_{\text{grav}}$ & 60.7 / 9.0 & 57.8 / 6.2 & 74.6 / 12.8 & 61.6 / 48.8 / 32.8 & 77.2 / 67.4 & \textbf{3.38 / 3.41} \\
    Task Wrench (w/o Explicit $K_a, D_a$) & $\tau_{\text{nom}} + J\T w_a(e_a,\dot{e}_a) + u_{\text{damp}} + \tau_{\text{grav}}$ & 76.1 / \textbf{30.4} & 72.9 / \textbf{26.5} & 93.2 / \textbf{45.3} & 92.7 / 88.2 / \textbf{79.9} & 79.7 / 65.3 & 4.83 / 4.81 \\
    \midrule
    \multicolumn{8}{@{}l}{\textit{Non-Learned Analytical \& Open-Loop Kinematic Baselines ($0$M Dynamic Policy)}} \\
    Analytical DLS-IK + SRBD-MPC + WBIC & $\text{SRBD-MPC} + \text{PCG-IK} + K_{p,0}(q_{\text{cmd}}-q)$ & 0.5 / 0.0 & 0.5 / 0.0 & 0.5 / 0.0 & 0.0 / 0.0 / 0.1 & 109.1 / 89.1 & 3.94 / 2.22 \\
    Analytical DLS-IK + Task-Space VMC & $\tau_{\text{nom}} + J\T(K_{a,0}e_a + D_{a,0}\dot{e}_a) + \tau_{\text{grav}}$ & 0.0 / 0.0 & 0.0 / 0.0 & 0.0 / 0.0 & 0.0 / 0.0 / 0.0 & 108.4 / 83.1 & 27.06 / 11.79 \\
    Open-Loop \kinnet{} + Nominal Joint PD & $\tau_{\text{nom}} = K_{p,0}(q_{\text{kin}}-q) + K_{d,0}(\dot{q}_{\text{kin}}-\dot{q})$ & 0.1 / 0.0 & 0.1 / 0.0 & 0.1 / 0.0 & 0.0 / 0.0 / 0.1 & 118.4 / 98.6 & 3.17 / 1.12 \\
    \bottomrule
  \end{tabular}%
  }
\end{table}

\begin{table}[!htbp]
  \caption{\textbf{Comparison of \kinnet{} against classical analytical DLS IK and fine-grained geometric micro-ablations.} \textbf{Top:} 5-robot kinematic projection error, 19-DoF H1 error, batched GPU latency ($B=1{,}024$ parallel poses), and 8\,s closed-loop tracking SR. \textbf{Bottom:} Rem-23 unseen and $1.6\,\text{m/s}$ push-recovery evaluation of \texttt{re-FK} and Kin-Attention micro-operators ($2{,}250$ iter).}
  \label{tab:ik_and_micro}
  \vskip 0.05in
  \centering
  \footnotesize
  \setlength{\tabcolsep}{4.6pt}
  \resizebox{\textwidth}{!}{%
  \begin{tabular}{@{}lccccc@{}}
    \toprule
    \textbf{Kinematic Solver (5-Robot Benchmark)} & \textbf{5-Robot Proj.\ Error (mm)} $\downarrow$ & \textbf{19-DoF H1 Error (mm)} $\downarrow$ & \textbf{Batch Solve Time (ms)} $\downarrow$ & \multicolumn{2}{c}{\textbf{Closed-Loop S / L SR (\%)} $\uparrow$} \\
    \midrule
    \textbf{\kinnet{} ($K=3$, Learned Preconditioner)} & \textbf{24.03} & \textbf{33.47} & \textbf{30.33} & \multicolumn{2}{c}{\textbf{95.7 / 91.0}} \\
    Classical DLS IK ($K=3$, Analytical) & 32.38 ($+34.7\%$) & 52.01 ($+55.4\%$) & 32.62 & \multicolumn{2}{c}{95.0 / 90.7} \\
    Classical DLS IK ($K=10$, Analytical) & 25.09 ($+4.4\%$) & 33.77 ($+0.9\%$) & 87.64 ($2.89\times$) & \multicolumn{2}{c}{95.3 / 89.0} \\
    \midrule
    \textbf{Geometric Micro-Operator ($2{,}250$ iter)} & \textbf{Rem-23 MPJPE (Act / Succ mm)} $\downarrow$ & \textbf{19-DoF H1 LAFAN (\%)} $\uparrow$ & \textbf{Feasible-16 LAFAN (\%)} $\uparrow$ & \textbf{Push $1.6$\,m/s (SR / mm)} & \textbf{Rem-23 Chatter (\%)} $\downarrow$ \\
    \midrule
    \textbf{\zt{} Full (Ours)} & 77.0 / 66.6 & \textbf{31.7} & \textbf{45.0} & 77.6\% / \textbf{60.0} & \textbf{3.40} \\
    w/o \texttt{re-FK} (Fixed $J(q_{\text{nom}})$ across $K$ steps) & 85.8 / 80.9 ($+8.8 / +14.3$) & 30.0 & 43.1 & \textbf{77.8\%} / 69.4 & 6.81 ($2.00\times$) \\
    w/o Kin-Attention (Independent $J_j\T e$ steps) & \textbf{76.2 / 66.1} & 15.0 ($-16.7$\,pp) & 41.8 & 72.4\% / 62.3 & 6.12 ($1.80\times$) \\
    \bottomrule
  \end{tabular}%
  }
\end{table}

\subsection{Detailed 5-Robot Per-Embodiment \& Depth Breakdowns}
\label{app:five_robot_ablations}

Complementing the 27-unseen tables above, we also report incremental, leave-one-out retrain, depth/\texttt{re-FK}, and inference-time ablations on a 5-robot cross-embodiment slice spanning 20--71\,kg and 19--31\,DoFs (Booster K1, Unitree G1, AgiBot X2, Unitree H2, and Unitree H1). All multi-variant retrain ablations share an identical 2,250-iteration 8$\times$RTX 4090 MBRL budget, whereas the zero-training inference velocity intervention is evaluated directly on the converged 4,200-iteration policy from \cref{tab:main_33} (accounting for the $94.0\%/54.7\%$ \texttt{@2250} vs.\ $93.2\%/51.7\%$ \texttt{@4200} baseline rows). \cref{tab:ablations} isolates four complementary findings on this slice:
\begin{itemize}
  \item \textbf{\kinnet{} sets geometric accuracy:} Adding \kinnet{} (Step 0$\to$1) cuts LAFAN MPJPE by $-35.9$\,mm ($112.6 \to 76.7$\,mm) and unlocks agile tracking ($0.0\% \to 12.0\%$), whereas removing \kinnet{} from the full model inflates error to $81.5$\,mm and collapses 19-DoF Unitree H1 LAFAN tracking from $30.0\%$ to $0.0\%$.
  \item \textbf{Gram bias, $J$ pushforward \& single-frame $\dot{q}_{\text{kin}}$ suppress chatter:} Removing $J/J\T$ \& Gram drops LAFAN SR by $-12.0\%$ ($54.7\% \to 42.7\%$). Replacing posture-dependent $G(q)$ with a static Binary Skeletal Mask or removing $J$ pushforward nearly doubles LAFAN torque chatter from $3.9\%$ to $7.2\%\text{--}7.5\%$ while dropping 19-DoF H1 LAFAN SR from $30.0\%$ to $6.7\%$ and $11.7\%$. At inference, replacing single-frame tangent-lifted $\dot{q}_{\text{kin}}$ with backward finite-differencing nearly doubles SEED torque chatter from $4.4\%$ to $8.0\%$.
  \item \textbf{Dual-space self-attention complements $J/J\T$:} Replacing cross-token attention with identity shortcuts drops LAFAN SR by $-12.0\%$ ($-9.0\%$ w/o Kin-Attn, $-10.7\%$ w/o Dyn-Attn) and collapses 19-DoF H1 LAFAN SR to $0.0\%$.
  \item \textbf{Adaptive Impedance unlocks agility \& push survival:} Reverting from Adaptive Impedance to Fixed PD (Step 2) drops LAFAN SR by $-33.7\%$ ($54.7\% \to 21.0\%$), collapses Unitree H2 and H1 agile tracking to $0.0\%$, and cuts $1.2\,\text{m/s}$ push survival by $-41.7\%$ ($89.5\% \to 47.8\%$).
\end{itemize}

\begin{table}[!htbp]
  \caption{\textbf{Complete 13-variant incremental, leave-one-out retrain, and inference-time velocity ablations on the 5-robot cross-embodiment slice.} \textnormal{S / L} denotes SEED-200 / LAFAN-60; Step 2 corresponds to Fixed PD without Adaptive Impedance.}
  \label{tab:ablations}
  \vskip 0.06in
  \centering
  \footnotesize
  \setlength{\tabcolsep}{0pt}
  \begin{tabular*}{\textwidth}{@{\extracolsep{\fill}}lcccccc@{}}
    \toprule
    \textbf{Variant} & \textbf{SEED SR} & \textbf{LAFAN SR} & \textbf{Survival} & \textbf{LAFAN MPJPE} & \textbf{Torque Chatter} & \textbf{Joint Jerk} \\
     & (\%) $\uparrow$ & (\%) $\uparrow$ & (S / L \%) $\uparrow$ & (mm) $\downarrow$ & (S / L \%) $\downarrow$ & (S / L, rad/s$^3$) $\downarrow$ \\
    \midrule
    \multicolumn{7}{@{}l}{\textit{4-Step Incremental Build}} \\
    Step 0: Base Transformer + Fixed PD & 31.6 & 0.0 & 32.8 / 0.0 & 112.6 & 2.9 / 1.7 & 1104 / 745 \\
    Step 1: $+$\,\kinnet{} & 46.3 & 12.0 & 47.3 / 12.0 & 76.7 & 3.8 / 3.4 & 1358 / 1011 \\
    Step 2: $+$\,$J/J\T$ \& Gram (Fixed PD) & 76.8 & 21.0 & 79.1 / 21.7 & 57.1 & 3.2 / 3.1 & 1245 / 1412 \\
    Step 3: $+$\,Adaptive Impedance (\textbf{\zt{}}) & \textbf{94.0} & \textbf{54.7} & \textbf{95.0 / 55.0} & 49.7 & \textbf{3.9 / 3.9} & 1243 / 1526 \\
    \midrule
    \multicolumn{7}{@{}l}{\textit{Leave-One-Out Retrain Ablations (Dual-Space Transport \& Attention Negotiation)}} \\
    w/o \kinnet{} & 88.4 & 44.7 & 89.1 / 44.7 & 81.5 & 6.3 / 5.9 & 1291 / 1409 \\
    w/o $J/J\T$ \& Gram & 90.3 & 42.7 & 91.4 / 43.3 & 47.7 & 6.8 / 6.7 & 1580 / 1784 \\
    Static Binary Mask (vs.\ Gram) & 90.6 & 47.3 & 92.0 / 48.0 & \textbf{46.0} & 6.8 / 7.2 & 1486 / 1775 \\
    w/o $J$ Pushforward (one-way $J\T$) & 91.7 & 47.3 & 92.5 / 48.3 & 46.9 & 7.9 / 7.5 & 1480 / 1729 \\
    w/o Kin-Attention (ID) & 93.1 & 45.7 & 94.1 / 46.3 & 47.3 & 6.2 / 6.3 & 1260 / 1507 \\
    w/o Dyn-Attention (ID) & 89.9 & 44.0 & 91.1 / 45.0 & 48.5 & 5.3 / 5.6 & 1308 / 1579 \\
    w/o Both Kin \& Dyn Attn (ID) & 87.2 & 42.7 & 88.1 / 43.3 & 53.3 & 4.6 / 5.0 & \textbf{1207 / 1378} \\
    \midrule
    \multicolumn{7}{@{}l}{\textit{Inference-Time Tangent Velocity Intervention}} \\
    \textbf{\zt{}} (Tangent-Lift $\dot{q}_{\text{kin}}$) & \textbf{93.2} & \textbf{51.7} & 94.0 / 52.0 & 48.0 & \textbf{4.4 / 4.4} & \textbf{1247} / 1538 \\
    w/o Tangent Lift (Finite-Diff $\dot{q}_{\text{kin}}$) & 92.3 & 50.0 & 93.1 / 50.3 & 44.0 & 8.0 / 5.0 & 1363 / 1462 \\
    \bottomrule
  \end{tabular*}
\end{table}

To isolate cross-token negotiation from point-wise nonlinear capacity and structural transport, we further inspect the three attention-removal ablations across individual embodiments by replacing attention blocks with identity connections while retaining all shared per-token MLPs/FFNs and $(\mathrm{FK}, J, J\T)$ operators:
\begin{itemize}
  \item \textbf{w/o Kin-Attention (ID):} Replaces Anchor Self-Attention and Gram-Preconditioned Joint Self-Attention inside \kinnet{} in \cref{eq:kin_anc,eq:kin_update} with point-wise MLPs, reducing \kinnet{} to un-preconditioned per-anchor $J(q)\T$ gradient steps.
  \item \textbf{w/o Dyn-Attention (ID):} Retains full \kinnet{}, $J(q)\T$ pullback, and $J(q)$ pushforward, but replaces Task Self-Attention and Gram-Biased Joint Self-Attention across the $L=3$ \dynnet{} layers with identity shortcuts.
  \item \textbf{w/o Both Kin \& Dyn Attn (ID):} Removes cross-token self-attention in both \kinnet{} and \dynnet{}, leaving purely point-wise token transformations coupled solely through linear $J(q)\T / J(q)$ projections.
\end{itemize}

\begin{table}[!htbp]
  \caption{\textbf{Cross-token attention negotiation ablations under a matched training budget.} \textnormal{S / L} denotes SEED-200 / LAFAN-60. Both \kinnet{} and \dynnet{} self-attention are critical for agile LAFAN tracking and low-DoF morphological adaptation on 19-DoF Unitree H1, proving that structural Jacobian transport $J, J\T$ and learned cross-token Transformer negotiation are strictly complementary.}
  \label{tab:attn_ablation}
  \vskip 0.06in
  \centering
  \footnotesize
  \setlength{\tabcolsep}{4.2pt}
  \resizebox{\textwidth}{!}{%
  \begin{tabular}{@{}lcccccc|ccccc@{}}
    \toprule
    & \multicolumn{6}{c|}{\textbf{5-Robot Aggregate Summary}} & \multicolumn{5}{c}{\textbf{Per-Robot SEED / LAFAN SR (\%) $\uparrow$}} \\
    \textbf{Variant} & \textbf{SEED SR} & \textbf{LAFAN SR} & \textbf{Survival} & \textbf{LAFAN MPJPE} & \textbf{Torque Chatter} & \textbf{Joint Jerk} & \textbf{Booster K1} & \textbf{Unitree G1} & \textbf{AgiBot X2} & \textbf{Unitree H2} & \textbf{Unitree H1} \\
     & (\%) $\uparrow$ & (\%) $\uparrow$ & (S / L \%) $\uparrow$ & (mm) $\downarrow$ & (S / L \%) $\downarrow$ & (S / L, rad/s$^3$) $\downarrow$ & (20kg, 22D) & (34kg, 29D) & (41kg, 29D) & (71kg, 31D) & (51kg, 19D) \\
    \midrule
    \textbf{\zt{} Full} & \textbf{94.0} & \textbf{54.7} & \textbf{95.0 / 55.0} & 49.7 & \textbf{3.9 / 3.9} & 1243 / 1526 & 92.0 / \textbf{51.7} & \textbf{97.5 / 70.0} & 96.5 / \textbf{66.7} & \textbf{96.5 / 55.0} & \textbf{87.5 / 30.0} \\
    w/o Kin-Attention (ID) & 93.1 & 45.7 & 94.1 / 46.3 & \textbf{47.3} & 6.2 / 6.3 & 1260 / 1507 & 93.0 / 46.7 & \textbf{97.5} / 68.3 & 96.0 / 58.3 & 95.5 / 45.0 & 83.5 / 10.0 \\
    w/o Dyn-Attention (ID) & 89.9 & 44.0 & 91.1 / 45.0 & 48.5 & 5.3 / 5.6 & 1308 / 1579 & 90.5 / 36.7 & \textbf{97.5} / 68.3 & \textbf{97.0} / 63.3 & 96.0 / 45.0 & 68.5 / 6.7 \\
    w/o Both Kin \& Dyn Attn (ID) & 87.2 & 42.7 & 88.1 / 43.3 & 53.3 & 4.6 / 5.0 & \textbf{1207 / 1378} & \textbf{94.5} / 46.7 & \textbf{97.5} / 63.3 & 96.5 / 60.0 & 96.0 / 43.3 & 51.5 / \textbf{0.0} \\
    \bottomrule
  \end{tabular}%
  }
\end{table}

\needspace{4\baselineskip}
\noindent\textbf{Key Mechanism Findings from \cref{tab:attn_ablation}.}
\begin{enumerate}
  \item \textbf{\kinnet{} attention performs multi-anchor trade-off and Hessian preconditioning:} In Stage-1 kinematic projection diagnostics, removing \kinnet{} self-attention increases 9-anchor projection error from $5.66 \to 9.32$\,mm on 29-DoF Unitree G1 and from $38.91 \to 45.42$\,mm on 19-DoF Unitree H1 ($33.33 \to 36.61$\,mm end-effector error), because uncoupled $J\T$ steps cannot arbitrate competing anchor targets on DoF-constrained limbs. Consequently, w/o Kin-Attention (ID) drops end-to-end LAFAN SR by $-9.0\%$ ($54.7\% \to 45.7\%$; Unitree H1 plunges $30.0\% \to 10.0\%$) while elevating high-frequency torque chatter ($3.9\% \to 6.2\% / 6.3\%$).
  \item \textbf{\dynnet{} attention coordinates whole-body balance and coupled load sharing:} Removing \dynnet{} attention (w/o Dyn-Attention (ID)) drops LAFAN SR by $-10.7\%$ ($54.7\% \to 44.0\%$), degrading lightweight Booster K1 ($51.7\% \to 36.7\%$ LAFAN, torque chatter $7.6\% \to 10.1\%$), heavy Unitree H2 ($55.0\% \to 45.0\%$), and 19-DoF Unitree H1 ($30.0\% \to 6.7\%$). Removing both (w/o Both Kin \& Dyn Attn) reduces LAFAN SR by $-12.0\%$ and completely collapses Unitree H1 LAFAN tracking to $0.0\%$ ($82.0$\,mm MPJPE). Thus, $J(q)$ and $J(q)\T$ supply exact embodiment geometry, while dual-space self-attention supplies the global coordination required under morphological constraints.
\end{enumerate}

\cref{tab:per_robot_loo} further provides the complete per-embodiment breakdown of all core leave-one-out retrain ablations and inference-time velocity interventions corresponding to \cref{tab:ablations}.

\begin{table}[!htbp]
  \caption{\textbf{Per-robot breakdown of core leave-one-out retrain ablations and inference-time velocity intervention.} Reports SEED / LAFAN Success Rate (\%) and SEED / LAFAN Torque Chatter ($>12$\,Hz, \%) across all 5 benchmark embodiments, exposing embodiment-specific failure modes such as 19-DoF Unitree H1 kinematic collapse, 71\,kg Unitree H2 fixed-PD collapse, and 20\,kg Booster K1 chatter spikes.}
  \label{tab:per_robot_loo}
  \vskip 0.06in
  \centering
  \footnotesize
  \setlength{\tabcolsep}{4.2pt}
  \resizebox{\textwidth}{!}{%
  \begin{tabular}{@{}lccccc|ccccc@{}}
    \toprule
    & \multicolumn{5}{c|}{\textbf{Per-Robot SEED / LAFAN SR (\%) $\uparrow$}} & \multicolumn{5}{c}{\textbf{Per-Robot SEED / LAFAN Torque Chatter (\%) $\downarrow$}} \\
    \textbf{Variant} & \textbf{Booster K1} & \textbf{Unitree G1} & \textbf{AgiBot X2} & \textbf{Unitree H2} & \textbf{Unitree H1} & \textbf{Booster K1} & \textbf{Unitree G1} & \textbf{AgiBot X2} & \textbf{Unitree H2} & \textbf{Unitree H1} \\
    \midrule
    \multicolumn{11}{@{}l}{\textit{Matched-Budget Leave-One-Out Retrain Ablations}} \\
    \textbf{\zt{} Full} & \textbf{92.0 / 51.7} & \textbf{97.5 / 70.0} & 96.5 / \textbf{66.7} & 96.5 / \textbf{55.0} & \textbf{87.5 / 30.0} & 7.3 / 7.6 & \textbf{3.1 / 2.9} & \textbf{2.3 / 2.5} & 3.2 / 2.3 & 3.5 / 4.0 \\
    w/o \kinnet{} & 90.5 / 43.3 & 95.5 / 61.7 & \textbf{97.5} / 63.3 & 96.0 / \textbf{55.0} & 62.5 / 0.0 & 9.0 / 8.7 & 6.8 / 6.1 & 5.5 / 5.7 & 4.2 / 4.0 & 6.2 / 5.1 \\
    w/o $J/J\T$ \& Gram & \textbf{92.5} / 40.0 & 97.0 / 58.3 & 97.0 / 60.0 & \textbf{97.0} / 51.7 & 68.0 / 3.3 & 11.9 / 10.4 & 6.4 / 6.2 & 5.5 / 6.0 & 5.0 / 5.5 & 5.2 / 5.6 \\
    Binary Skeletal Mask & 90.0 / 50.0 & 97.0 / 66.7 & 95.5 / 60.0 & 95.5 / 53.3 & 75.0 / 6.7 & 12.1 / 11.6 & 5.4 / 6.0 & 6.3 / 7.3 & 4.7 / 4.9 & 5.3 / 6.2 \\
    w/o $J$ Pushforward & 90.5 / 50.0 & \textbf{97.5} / 65.0 & \textbf{97.5} / 58.3 & 96.0 / 51.7 & 77.0 / 11.7 & 14.6 / 12.2 & 6.6 / 6.9 & 6.5 / 6.3 & 6.4 / 6.2 & 5.3 / 5.7 \\
    Fixed PD (w/o Adapt Imp) & 86.0 / 18.3 & 90.0 / 43.3 & 94.5 / 43.3 & 71.0 / 0.0 & 42.5 / 0.0 & \textbf{4.6 / 4.4} & 3.2 / 3.4 & 3.6 / 3.3 & \textbf{2.1 / 1.6} & \textbf{2.5 / 2.5} \\
    \midrule
    \multicolumn{11}{@{}l}{\textit{Inference-Time Tangent Velocity Intervention (Evaluated on 4,200-Iter Policy)}} \\
    \textbf{\zt{}} (\texttt{@4200}, Tangent-Lift $\dot{q}_{\text{kin}}$) & 91.0 / 41.7 & 96.5 / 66.7 & 96.5 / \textbf{66.7} & \textbf{97.0 / 60.0} & \textbf{85.0 / 23.3} & \textbf{8.2} / 8.1 & \textbf{3.7 / 3.5} & \textbf{3.0 / 3.1} & \textbf{2.6 / 2.5} & \textbf{4.3 / 4.8} \\
    w/o Tangent Lift (Finite-Diff) & \textbf{93.0 / 51.7} & \textbf{97.0 / 70.0} & \textbf{97.5} / 56.7 & 95.5 / 56.7 & 78.5 / 15.0 & 13.2 / \textbf{7.6} & 8.1 / 4.8 & 8.1 / 4.1 & 4.8 / 3.1 & 5.9 / 5.3 \\
    \bottomrule
  \end{tabular}%
  }
\end{table}

\begin{figure}[!htbp]
  \centering
  \includegraphics[width=0.92\textwidth]{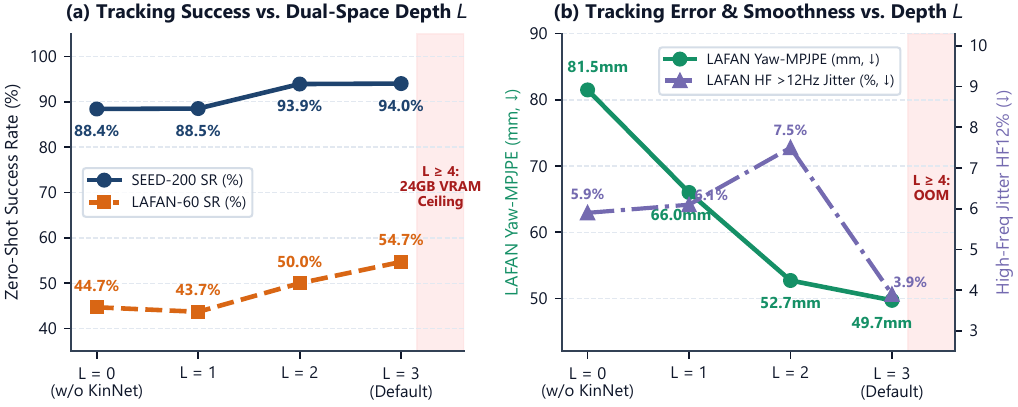}
  \caption{\textbf{Tracking success, geometric error, and torque smoothness across dual-space depth $L \in \{0, 1, 2, 3\}$.} Depth $L=3$ simultaneously maximizes agile LAFAN tracking ($54.7\%$) and minimizes both MPJPE ($49.7$\,mm) and $>12$\,Hz chatter ($3.9\%$) within the 24\,GB single-GPU CUDAGraph envelope.}
  \label{fig:ablation_depth}
\end{figure}

\cref{tab:depth_refk,fig:ablation_depth} further evaluate coupled dual-space depth $K=L \in \{0, 1, 2, 3\}$ and intermediate \texttt{re-FK} updates (2,250 iterations under the unified 24\,GB RTX 4090 CUDAGraph training envelope, where $L \ge 4$ exceeds 24\,GB VRAM). Increasing depth from $L=1$ to $L=3$ improves LAFAN SR from $43.7\%$ to $54.7\%$, cuts MPJPE from $66.0$ to $49.7$\,mm, and suppresses $>12$\,Hz torque chatter from $7.5\%$ at $L=2$ down to $3.9\%$. Disabling intermediate \texttt{re-FK} updates (\texttt{w/o re-FK}, reusing $J(q_{\text{nom}})$ across \kinnet{} steps) inflates retrain LAFAN MPJPE by $+12.7$\,mm ($49.7 \to 62.4$\,mm) with $+59\%$ higher chatter ($3.9\% \to 6.2\%$), and collapses the frozen 4,200-iteration policy from $51.7\%$ to $9.3\%$ LAFAN SR.

\begin{table}[!htbp]
  \caption{\textbf{Dual-space depth $K=L \in \{0,1,2,3\}$ and iterative \texttt{re-FK} ablations on the 5-robot cross-embodiment slice.} Under the unified 24\,GB RTX 4090 CUDAGraph budget, $L=3$ achieves the best accuracy--smoothness trade-off while running at $245$\,Hz ($4.08$\,ms).}
  \label{tab:depth_refk}
  \vskip 0.05in
  \centering
  \footnotesize
  \setlength{\tabcolsep}{5.5pt}
  \resizebox{\textwidth}{!}{%
  \begin{tabular}{@{}lccccc@{}}
    \toprule
    \textbf{Variant} & \textbf{Params} & \textbf{SEED SR (\%)} $\uparrow$ & \textbf{LAFAN SR (\%)} $\uparrow$ & \textbf{LAFAN MPJPE (mm)} $\downarrow$ & \textbf{Torque Chatter (S / L \%)} $\downarrow$ \\
    \midrule
    $L=0$ (w/o \kinnet{}, \texttt{@2250}) & 4.81M & 88.4 & 44.7 & 81.5 & 6.3 / 5.9 \\
    $L=1$ ($K=1, L=1$, \texttt{@2250}) & 2.28M & 88.5 & 43.7 & 66.0 & 5.8 / 6.1 \\
    $L=2$ ($K=2, L=2$, \texttt{@2250}) & 3.70M & 93.9 & 50.0 & 52.7 & 7.1 / 7.5 \\
    \textbf{$L=3$ (Default \zt{}, \texttt{@2250})} & \textbf{5.12M} & 94.0 & \textbf{54.7} & \textbf{49.7} & \textbf{3.9 / 3.9} \\
    \midrule
    w/o \texttt{re-FK} (\texttt{@2250} retrain) & 5.12M & \textbf{95.0} & 50.7 & 62.4 & 5.8 / 6.2 \\
    w/o \texttt{re-FK} (\texttt{@4200} 0-train) & 5.12M & 84.4 & 9.3 & 114.1 & 4.6 / 5.9 \\
    \bottomrule
  \end{tabular}%
  }
\end{table}

\needspace{7\baselineskip}
\section{Attention Alignment Controls, Adaptive Impedance \& Froude Specialization}
\label{app:deep_diagnostics}

Complementing \cref{sec:analysis}, we evaluate (i) per-frame de-biased task-space attention alignment against null baselines alongside multi-scale baseline and impact-driven impedance adaptation, (ii) zero-shot scale invariance across a $10\times$ Froude mass range, and (iii) rapid single-GPU foundation adaptation on heavy non-Froude hardware.

\subsection{Mean-Centered Attention Correlation Controls \& Multi-Scale Adaptive Impedance}
\label{app:mech_interp}

\begin{figure}[!htbp]
  \centering
  \includegraphics[width=0.96\textwidth]{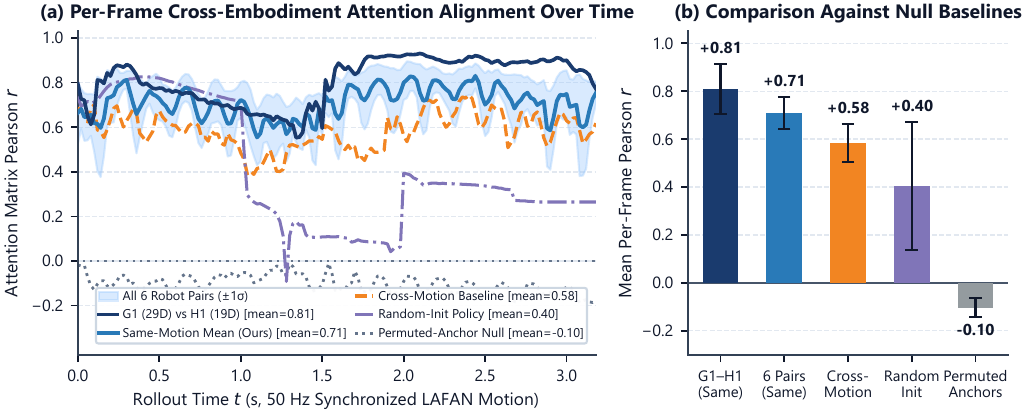}
  \caption{\textbf{Per-frame mean-centered task-space attention correlation (Pearson $r$) over time and against null baselines.} Evaluating mean-centered Pearson $r$ rather than raw non-negative cosine similarity separates synchronized cross-embodiment coordination ($+0.81$ G1--H1; $+0.71$ all-6-pair mean) from out-of-phase cross-motion ($+0.58$), random-init ($+0.40$), and permuted-anchor null ($-0.10$) controls.}
  \label{fig:attn_time}
\end{figure}

Because raw cosine similarity between non-negative row-stochastic $10\times 10$ softmax matrices is artificially inflated by their uniform $\frac{1}{10}$ entry mean (yielding $0.973$ even on random-initialized networks), \cref{fig:attn_time} evaluates the \emph{per-frame mean-centered Pearson correlation $r$} across flattened $10\times 10$ attention maps over $160$ synchronized 50\,Hz steps ($3.2$\,s LAFAN walking). \zt{} maintains $r = +0.81 \pm 0.10$ between 29-DoF Unitree G1 and 19-DoF Unitree H1 ($\approx +0.90$ during steady gait), $+0.80$ between G1 and 21-DoF Bumi, and $+0.71 \pm 0.07$ across all 6 cross-embodiment pairs—clearly exceeding out-of-phase cross-motion ($+0.58 \pm 0.08$, confirming phase-responsive rather than static attention), random-initialized networks ($+0.40 \pm 0.27$, collapsing after falling at $t \approx 1$\,s), and permuted-anchor null controls ($-0.10 \pm 0.04$).

Simultaneously, Stage~3 of \zt{} in \cref{sec:impedance} predicts dimensionless task stiffness/damping $(K_a, D_a)$ and joint damping $D_q$ at every 50\,Hz step without per-embodiment PD tables. \cref{fig:app_impedance} evaluates both static cross-embodiment scaling and dynamic disturbance response:
\begin{itemize}
  \item \textbf{Mass-adaptive baseline softening:} As shown in \cref{fig:app_impedance}a, rolling out the frozen policy on an identical LAFAN walking clip across Noetix Bumi (17.3\,kg), Unitree G1 (33.7\,kg), Unitree H1 (51.4\,kg), and OpenLoong (86.1\,kg) shows that predicted dimensionless ankle stiffness $K_a$ ($1.09 \to 0.90 \to 1.02 \to 0.57$), ankle damping $D_a$ ($0.24 \to 0.21 \to 0.21 \to 0.15$), and 9-anchor mean stiffness ($0.67 \to 0.64 \to 0.63 \to 0.34$) decrease on heavier embodiments, preventing high-inertia ground-impact rebound.
  \item \textbf{Online compliant yielding \& 200-clip push survival:} As shown in \cref{fig:app_impedance}b, applying a $1.2\,\text{m/s}$ lateral pelvis velocity impulse at $t=1.5\,\text{s}$ (trajectories averaged over 16 representative rollouts per robot) reveals rapid online stiffness softening—dropping mean $K_a$ from $0.349 \to 0.210$ on Unitree G1, $0.270 \to 0.145$ on 71\,kg Unitree H2, and $0.231 \to 0.091$ on 20\,kg Booster K1—before recovering tracking stiffness after momentum dissipation. Evaluated across all 200 SEED-200 clips per robot ($1{,}000$ perturbed rollouts per method) in \cref{fig:app_impedance}c, compliant yielding raises mean push survival from $47.8\%$ under Fixed PD to $89.5\%$.
\end{itemize}

\needspace{6\baselineskip}
\subsection{Continuous Froude Scale Generalization ($10\times$ Mass, $47\times$ Inertia)}
\label{app:froude_scale}

To disentangle pure physical scale generalization from hardware-specific actuator deficits on ${>}78$\,kg platforms in \cref{fig:scaling}, we apply exact geometric and Froude dynamic similarity scaling \citep{alexander1983dynamic} to held-out Unitree G1 with $0\%$ training exposure in MuJoCo across seven continuous scale factors $s \in [0.65, 1.40]$ ($L \propto s$, $M \propto s^3$, $I \propto s^5$, $\tau_{\max}, k_p \propto s^4$, $k_d \propto s^{4.5}$), spanning $84.5$\,cm / $9.3$\,kg to $182.0$\,cm / $92.5$\,kg ($10\times$ mass, $47\times$ rotational inertia). We evaluate all five frozen 6-robot policies zero-shot on 40 SEED-200 clips in \cref{fig:froude_scale,tab:froude_scale}.

\zt{} achieves $100.0\%$ SR on six of seven scales and $97.5\%$ at the $92.5$\,kg extreme ($s=1.40$), yielding a $99.6\%$ mean SR and $27.1$\,mm mean MPJPE—$3.4\times\text{--}4.4\times$ more accurate than all baselines, while MorphMimic plunges to $27.5\%$ on small scales ($s \le 0.75$) because its FiLM layers condition directly on dimensional morphology tags (mass, height, link lengths) that shift out of the $31.6\text{--}71.3$\,kg training distribution at $9.3\text{--}14.2$\,kg. To directly verify this actuation-margin diagnosis on real ${>}78$\,kg commercial URDFs, \cref{tab:counterfactual_torque} and \cref{fig:sim2real_froude}a measure each heavy robot's Froude torque ratio $\eta_{\mathrm{Fr}}$ relative to Unitree G1 and relax $\tau_{\max}$ counterfactually at inference: restoring Froude-matched torque ($\eta_{\mathrm{Fr}}=1$) lifts zero-shot SEED / LAFAN SR from $14.0\%/0.0\%$ to $79.0\%/40.0\%$ on $90.6$\,kg IHMC Alex ($\eta_{\mathrm{Fr}}=0.398$) and from $3.0\%/5.0\%$ to $54.0\%/55.0\%$ ($65.0\%/58.3\%$ at $2.0\times \tau_{\max}$) on $78.1$\,kg DR02-Pro ($\eta_{\mathrm{Fr}}=0.540$), while $86.1$\,kg OpenLoong rises to $83.0\%/50.0\%$. By contrast, $80.9$\,kg Apptronik Apollo ($\eta_{\mathrm{Fr}}=0.763$) remains at $12.0\%\text{--}14.0\%$, cleanly isolating a secondary failure mode due to non-standard kinematic joint-limit geometry.

\begin{table}[!htbp]
  \caption{\textbf{Counterfactual Froude torque restoration on heavy (${>}78$\,kg) unseen humanoids.} Restoring $\tau_{\max}$ to match G1's Froude torque-to-weight ratio ($\eta_{\mathrm{Fr}}=1$, evaluated on 8\,s random-phase SEED / LAFAN diagnostic windows, which differ from the full-horizon clip averages in \cref{tab:appendix_33robots_full}) rescues IHMC Alex and DR02-Pro zero-shot, whereas Apollo reflects a kinematic/joint-limit outlier.}
  \label{tab:counterfactual_torque}
  \vskip 0.05in
  \centering
  \footnotesize
  \setlength{\tabcolsep}{5.2pt}
  \resizebox{\textwidth}{!}{%
  \begin{tabular}{@{}lccccc@{}}
    \toprule
    \textbf{Heavy Humanoid (Mass, $L_{\text{leg}}$)} & \textbf{Measured $\eta_{\mathrm{Fr}}$} & \textbf{Vendor $1.0\times$ $\tau_{\max}$} & \textbf{$1.5\times$ $\tau_{\max}$} & \textbf{$2.0\times$ $\tau_{\max}$} & \textbf{Froude-Matched ($\eta_{\mathrm{Fr}}=1$)} \\
     & (vs.\ Unitree G1) & (SEED / LAFAN \%) & (SEED / LAFAN \%) & (SEED / LAFAN \%) & (SEED / LAFAN \%) \\
    \midrule
    IHMC Alex ($90.6$\,kg, $0.89$\,m) & 0.398 & 14.0 / 0.0 & 43.0 / 5.0 & 63.0 / 33.3 & \textbf{79.0 / 40.0} ($+65.0\%$ SEED) \\
    DeepRobotics DR02 Pro ($78.1$\,kg, $0.85$\,m) & 0.540 & 3.0 / 5.0 & 40.0 / 40.0 & \textbf{65.0 / 58.3} & 54.0 / 55.0 ($+51.0\%$ SEED) \\
    OpenLoong AzureLoong ($86.1$\,kg, $1.07$\,m) & 0.724 & 74.0 / 46.7 & \textbf{83.0} / 48.3 & 78.0 / \textbf{50.0} & \textbf{83.0 / 50.0} ($+9.0\%$ SEED) \\
    Apptronik Apollo ($80.9$\,kg, $1.03$\,m) & 0.763 & 13.0 / \textbf{1.7} & 13.0 / 0.0 & \textbf{14.0} / 0.0 & 12.0 / 0.0 (Kinematic outlier) \\
    \bottomrule
  \end{tabular}%
  }
\end{table}

\begin{table}[!htbp]
  \caption{\textbf{Zero-shot SEED-200 SR (\%) and mean MPJPE across continuous Froude scales $s \in [0.65, 1.40]$ on unseen Unitree G1.}}
  \label{tab:froude_scale}
  \vskip 0.05in
  \centering
  \footnotesize
  \setlength{\tabcolsep}{4.0pt}
  \resizebox{\textwidth}{!}{%
  \begin{tabular}{@{}lccccccc|cc@{}}
    \toprule
    \textbf{Method} & $s=0.65$ & $s=0.75$ & $s=0.85$ & $s=1.00$ & $s=1.15$ & $s=1.30$ & $s=1.40$ & \textbf{Mean SR} & \textbf{Mean MPJPE} \\
     & (85cm, 9.3kg) & (98cm, 14.2kg) & (111cm, 20.7kg) & (130cm, 33.7kg) & (150cm, 51.3kg) & (169cm, 74.0kg) & (182cm, 92.5kg) & (\%) $\uparrow$ & (mm) $\downarrow$ \\
    \midrule
    \textbf{\zt{} (Ours)} & \textbf{100.0} & \textbf{100.0} & \textbf{100.0} & \textbf{100.0} & \textbf{100.0} & \textbf{100.0} & \textbf{97.5} & \textbf{99.6} & \textbf{27.1} \\
    URMA~\citep{bohlinger2024urma} & 87.5 & 87.5 & 92.5 & 90.0 & 92.5 & 90.0 & 90.0 & 90.0 & 120.3 \\
    Body Transformer~\citep{sferrazza2024body} & 85.0 & 95.0 & 87.5 & 90.0 & 87.5 & 85.0 & 85.0 & 87.9 & 95.3 \\
    Amorpheus~\citep{kurin2021amorpheus} & 82.5 & 85.0 & 85.0 & 87.5 & 82.5 & 87.5 & 87.5 & 85.4 & 92.1 \\
    MorphMimic~\citep{yang2026morphmimic} & 27.5 & 27.5 & 30.0 & 47.5 & 70.0 & 82.5 & \textbf{97.5} & 54.6 & 109.2 \\
    \bottomrule
  \end{tabular}%
  }
\end{table}

\subsection{Foundation Prior Convergence on Heavy Non-Froude Hardware}
\label{app:fewshot}

When deploying onto a torque-limited heavy humanoid that violates Froude scaling—such as unseen OpenLoong (86.1\,kg, 31\,DoFs, 185\,cm, where baselines score $0.0\%\text{--}7.5\%$ zero-shot)—\zt{} serves as a strong foundation prior that both accelerates adaptation and raises the asymptotic agility ceiling. On a single RTX 4090 GPU, we train continuously from $0$ to $1{,}200$ steps ($\approx 24$\,min) comparing \emph{\zt{} Warmstart} (freezing the policy for 120 steps to warm up the value critic on the new hardware's torque saturation boundary, then fine-tuning at $\text{lr}=5\times 10^{-5}$) against \emph{From Scratch} (identical \kinnet{} initialization, 50-step critic warmup, $\text{lr}=3\times 10^{-4}$).

\begin{figure}[!htbp]
  \centering
  \includegraphics[width=0.91\textwidth]{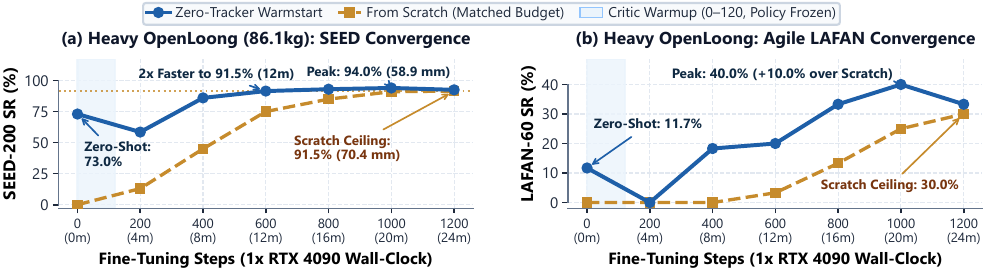}
  \caption{\textbf{Full single-GPU convergence ($0 \to 1{,}200$ steps, $\approx 24$\,min) on heavy unseen OpenLoong (86.1\,kg, 31\,DoFs).} \textbf{(a)} \zt{} Warmstart reaches From Scratch's $91.5\%$ SEED ceiling $2\times$ faster ($12$\,min vs.\ $24$\,min) and peaks at $94.0\%$ ($58.9$\,mm vs.\ $70.4$\,mm converged MPJPE). \textbf{(b)} Agile LAFAN-60 SR reaches $40.0\%$, surpassing From Scratch's $30.0\%$ ceiling by $+10.0\%$.}
  \label{fig:fewshot_prior}
\end{figure}

As shown in \cref{fig:fewshot_prior,tab:fewshot}, \zt{} Warmstart reaches $91.5\%$ SEED SR in just 600 steps ($\approx 12$\,min)—matching From Scratch's full 1,200-step ($24$\,min) convergence ceiling $2\times$ faster—and continues climbing to $94.0\%$ SEED and $40.0\%$ LAFAN ($3.4\times$ zero-shot, exceeding From Scratch's $30.0\%$ converged ceiling by $+10.0\%$), while reducing converged SEED MPJPE by $16\%$ ($58.9$\,mm vs.\ $70.4$\,mm).

\begin{table}[!htbp]
  \caption{\textbf{Full single-GPU ($1\times$RTX 4090) convergence on heavy unseen OpenLoong (86.1\,kg, 31D): \zt{} Warmstart vs.\ From Scratch} (reporting SEED SR \% / LAFAN SR \% / SEED MPJPE mm).}
  \label{tab:fewshot}
  \centering
  \footnotesize
  \setlength{\tabcolsep}{4.2pt}
  \resizebox{\textwidth}{!}{%
  \begin{tabular}{@{}lccccccc@{}}
    \toprule
    \textbf{Initialization} & \textbf{Step 0 (0m)} & \textbf{Step 200 (4m)} & \textbf{Step 400 (8m)} & \textbf{Step 600 (12m)} & \textbf{Step 800 (16m)} & \textbf{Step 1000 (20m)} & \textbf{Step 1200 (24m)} \\
    \midrule
    \textbf{\zt{} Warmstart} & \textbf{73.0 / 11.7} / --- & \textbf{58.5} / 0.0 / \textbf{87.7} & \textbf{86.0 / 18.3 / 71.9} & \textbf{91.5 / 20.0 / 64.5} & \textbf{93.0 / 33.3 / 59.4} & \textbf{94.0 / 40.0 / 59.5} & \textbf{92.5 / 33.3 / 58.9} \\
    From Scratch & 0.0 / 0.0 / --- & 13.0 / 0.0 / 123.7 & 45.0 / 0.0 / 103.6 & 75.0 / 3.3 / 80.4 & 85.0 / 13.3 / 77.2 & 91.0 / 25.0 / 70.2 & 91.5 / 30.0 / 70.4 \\
    \bottomrule
  \end{tabular}%
  }
\end{table}

\subsection{Sim-to-Real Physical Mismatch \& Actuation Latency Robustness}
\label{app:sim2real}

\begin{figure}[!htbp]
  \centering
  \includegraphics[width=0.98\textwidth]{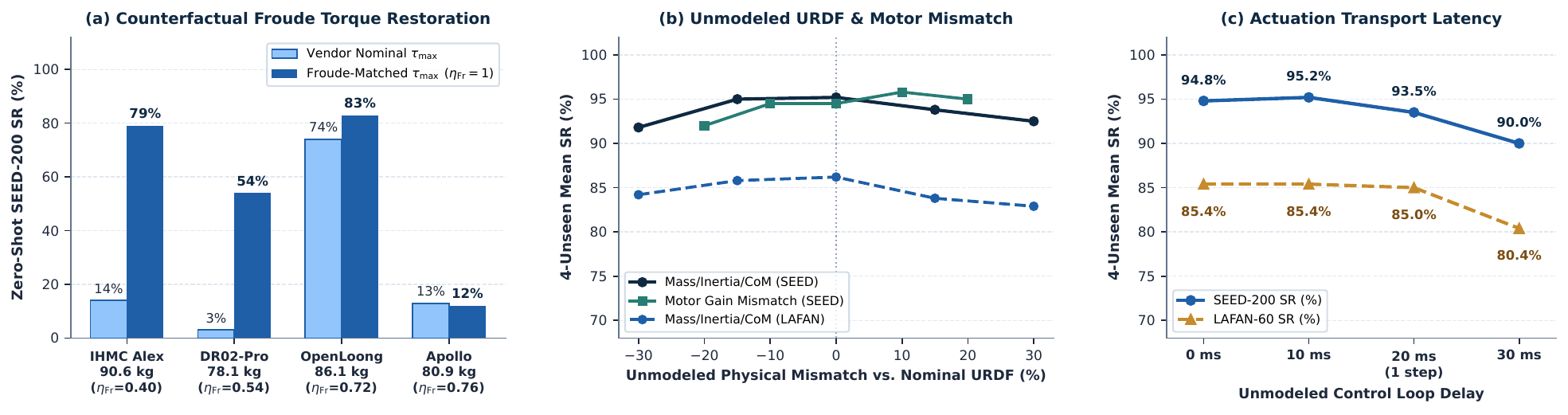}
  \caption{\textbf{Counterfactual Froude torque restoration and zero-shot Sim-to-Real perturbation sweeps.} \textbf{(a)} Restoring Froude-matched $\tau_{\max}$ ($\eta_{\mathrm{Fr}}=1$) rescues heavy Alex and DR02-Pro zero-shot. \textbf{(b)} Zero-shot tracking across $\pm 30\%$ unmodeled URDF mass/inertia/CoM and $\pm 20\%$ motor gain mismatch while the controller reads nominal URDF parameters. \textbf{(c)} Zero-shot robustness under $0\text{--}30$\,ms unmodeled control-loop transport latency.}
  \label{fig:sim2real_froude}
\end{figure}

Because \zt{} queries $\mathrm{FK}_{\mathcal{E}}(q)$, $\tilde{J}(q)$, nominal weight support $\tau_{\text{grav}}(q)$, and admittance gains $K_{p,0}$ from the embodiment's URDF/MJCF, we evaluate both inverse-stiffness admittance causality and zero-shot sensitivity to unmodeled physical reality gaps across four unseen humanoids (Booster K1, Unitree G1 [0\% exposure], AgiBot X2, and 19-DoF Unitree H1; 8\,s SEED-200 and LAFAN-60 diagnostic windows). As summarized in \cref{tab:sim2real_robust,fig:sim2real_froude}b,c:
\begin{itemize}
  \item \textbf{Inverse-stiffness admittance cancellation ($0.5\times\text{--}2.0\times$ $K_{p,0}$ vs.\ w/o $K_{p,0}^{-1}$):} Removing $K_{p,0}^{-1}$ admittance scaling (assuming a fixed constant $100\,\mathrm{N\cdot m/rad}$ across embodiments) collapses 4-robot LAFAN SR by $-23.8$\,pp ($87.1\% \to 63.3\%$; K1 $88.3\% \to 36.7\%$, H1 $81.7\% \to 43.3\%$) and SEED SR by $-15.5$\,pp ($94.5\% \to 79.0\%$). Conversely, retaining $K_{p,0}^{-1}$ admittance across a $4\times$ firmware stiffness span ($0.50\times, 0.75\times, 1.00\times, 1.50\times, 2.00\times$ nominal $K_{p,0}$) preserves $92.2\%\text{--}95.0\%$ SEED SR and $80.8\%\text{--}87.1\%$ LAFAN SR.
  \item \textbf{Unmodeled mass, inertia, CoM ($\pm 30\%$) \& motor gain mismatch ($\pm 20\%$):} Scaling true MuJoCo link masses/inertias across $0.70\times\text{--}1.30\times$ with CoM offsets keeps SEED / LAFAN SR within $3.4$\,pp ($95.2\%/86.2\%$ nominal vs.\ $91.8\%/84.2\%$ at $-30\%$ and $92.5\%/82.9\%$ at $+30\%$), while $\pm 20\%$ unmodeled actuator gain/torque mismatch retains $92.0\%\text{--}95.8\%$ SEED and $80.4\%\text{--}87.5\%$ LAFAN SR.
  \item \textbf{Unmodeled ground friction ($0.4\times\text{--}1.3\times$), sensor noise ($0\times\text{--}3\times$) \& loop delay ($0\text{--}30$\,ms):} Scaling ground friction down to $0.40\times$ (slippery floor) through $1.30\times$ retains $93.0\%\text{--}95.0\%$ SEED and $81.2\%\text{--}86.7\%$ LAFAN SR. Amplifying joint $(q, \dot{q})$ and IMU $(\text{ori}, \omega)$ noise up to $3\times$ training levels ($\sigma_q = 0.018$\,rad, $\sigma_{\dot{q}} = 0.30$\,rad/s, $\sigma_\omega = 0.15$\,rad/s) alters SEED / LAFAN SR by $<0.8$\,pp ($94.2\% / 85.8\%$, while predictably raising high-frequency motor chatter from $4.9\%$ to $18.3\%$), and $10\text{--}30$\,ms loop delays retain $90.0\%\text{--}95.2\%$ SEED and $80.4\%\text{--}85.4\%$ LAFAN SR.
\end{itemize}

\begin{table}[!htbp]
  \caption{\textbf{Inverse-stiffness admittance verification and zero-shot Sim-to-Real robustness sweeps across 4 unseen humanoids} (Booster K1, Unitree G1, AgiBot X2, Unitree H1; reporting 4-robot mean SEED-200 / LAFAN-60 SR \% on independently sampled 8\,s random-phase diagnostic windows).}
  \label{tab:sim2real_robust}
  \vskip 0.05in
  \centering
  \footnotesize
  \setlength{\tabcolsep}{4.6pt}
  \resizebox{\textwidth}{!}{%
  \begin{tabular}{@{}lccccc@{}}
    \toprule
    \textbf{Diagnostic / Perturbation Family} & \multicolumn{5}{c}{\textbf{Condition \& 4-Unseen Mean (SEED / LAFAN SR \%)}} \\
    \midrule
    Admittance $K_{p,0}$ Scaling ($4\times$ Span) & w/o $K_{p,0}^{-1}$: 79.0 / 63.3 & $0.5\times$: 93.8 / 82.1 & $1.0\times$: 94.5 / \textbf{87.1} & $1.5\times$: \textbf{95.0} / 85.4 & $2.0\times$: 92.2 / 80.8 \\
    Unmodeled Mass / Inertia / CoM & $-30\%$: 91.8 / 84.2 & $-15\%$: 95.0 / 85.8 & Nominal: \textbf{95.2 / 86.2} & $+15\%$: 93.8 / 83.8 & $+30\%$: 92.5 / 82.9 \\
    Unmodeled Motor Gain / Torque & $-20\%$: 92.0 / 80.4 & $-10\%$: 94.5 / 82.5 & Nominal: 94.5 / 84.6 & $+10\%$: \textbf{95.8} / 86.7 & $+20\%$: 95.0 / \textbf{87.5} \\
    Unmodeled Ground Friction & $0.4\times$: 93.0 / 81.2 & $0.6\times$: \textbf{95.0} / 85.0 & $0.8\times$: 93.8 / \textbf{86.7} & $1.0\times$: \textbf{95.0} / 85.4 & $1.3\times$: 94.2 / 84.6 \\
    Sensor Noise ($q, \dot{q}, \text{IMU}$) & $0\times$: \textbf{95.0} / 85.8 & $1\times$ (train): 94.8 / \textbf{86.2} & $2\times$: 94.8 / 85.4 & $3\times$: 94.2 / 85.8 & Max $\Delta$: $-0.8 / -0.4$\,pp \\
    Control Loop Transport Delay & $0$\,ms: 94.8 / \textbf{85.4} & $10$\,ms: \textbf{95.2 / 85.4} & $20$\,ms (1 step): 93.5 / 85.0 & $30$\,ms: 90.0 / 80.4 & Max $\Delta$: $-4.8 / -5.0$\,pp \\
    \bottomrule
  \end{tabular}%
  }
\end{table}

\noindent\textbf{Real-World Physical Unitree G1 Deployment Protocol.}
To bridge our simulation robustness sweeps to physical hardware without violating zero-shot morphology separation, we evaluate a single deployment checkpoint trained exclusively on the same 6 non-G1 basis robots ($0\%$ Unitree G1 training exposure), augmenting training with $22$\,ms actuation-delay and rubber-mat contact-friction randomization. The frozen ONNX policy executes closed-loop at $50$\,Hz directly on Unitree G1's onboard compute unit, outputting admittance-compensated joint targets to the robot's stock motor PD controllers with zero target-robot fine-tuning or per-joint gain retuning. Across $10$ untethered physical trials on rubber matting (overhead safety gantry left slack/unused) covering neutral walking, slow walking, walking with $180^\circ$ turns, Latin Salsa, Retro Disco, and Lock-Step dances (\cref{fig:real_sim2real}), all $10/10$ ($100\%$) trials completed cleanly without falling or human intervention.

\end{document}